%% file: Manuscript.tex
\documentclass[11pt]{article}

\usepackage[utf8]{inputenc}
\usepackage[T1]{fontenc}
\usepackage[margin=1in]{geometry}
\usepackage{amsmath,amssymb}
\usepackage{graphicx}
\graphicspath{{Figures/}{figures/}}
\usepackage{booktabs}
\usepackage{array}
\usepackage{tabularx}
\usepackage{longtable} 
\usepackage{calc} 
\usepackage{xcolor}
\usepackage{xurl} 
\usepackage{textcomp} 
\usepackage[hidelinks]{hyperref}
\usepackage{cleveref}
\usepackage{float} 
\usepackage{caption} 
\usepackage{needspace} 
\usepackage{placeins} 
\usepackage[natbib=true, style=ieee, backend=biber]{biblatex}
\usepackage{authblk}

\providecommand{\ME}[1]{}

\title{An Agentic Artificial Intelligence Workflow for Traceable Engineering Simulation Planning and Preparation}

\author[1]{Theodosios Stergiou}
\author[2]{Adrian Humphry}
\author[2]{Mehran Ebrahimi}
\author[2]{Nigel Morris}

\affil[1]{Manufacturing Industry Futures, Autodesk Research, London, United Kingdom}
\affil[2]{Science, Autodesk Research, Toronto, Canada}

\date{\today}

\begin{document}

\maketitle

\input{Manuscript-Sections/Manuscript-Abstract}

\paragraph{Keywords:}
agentic artificial intelligence; engineering simulation planning; retrieval-augmented generation; requirements engineering; semantic variability; architectural ablation

\clearpage
\input{Manuscript-Sections/Manuscript-Terminology}

\clearpage
\input{Manuscript-Sections/Manuscript-Abbreviations}

\clearpage

\input{Manuscript-Sections/Manuscript-Section-1}

\clearpage
\input{Manuscript-Sections/Manuscript-Section-2}

\FloatBarrier
\clearpage
\input{Manuscript-Sections/Manuscript-Section-3}

\clearpage
\input{Manuscript-Sections/Manuscript-Section-4}

\clearpage
\input{Manuscript-Sections/Manuscript-Section-5}

\clearpage
\input{Manuscript-Sections/Manuscript-Section-6}


\clearpage
\input{Manuscript-Sections/Manuscript-Declarations}

\clearpage

\clearpage
\printbibliography[heading=bibintoc, title={References}]

\clearpage
\input{Manuscript-Sections/Manuscript-Appendices}

\end{document}

%% file: Manuscript-Sections/Manuscript-Abstract.tex
\section*{Abstract}
\label{sec:abstract}

Engineering simulation requires decisions about what to assess before numerical models can be built. This study presents an agentic artificial intelligence workflow that converts mechanical-assembly context into reviewable simulation-planning records. Its contribution is an integrated architecture combining task-conditioned retrieval, linked scenario and requirement records, and separate decisions about simulation eligibility and available-solver support. Eligible requirements lacking tool support can be passed to an Alternative Analysis Planner stage. A prototype implements the workflow as an Autodesk Fusion add-in. 

We studied a citrus juicer and a robotic gripper (50 trials per product and model). Fixing scenarios reduced reviewed requirement-family counts by 27.3--60.0\%. On the gripper, GPT-4o's coverage rose from 1.42 to 9.04 of 16 reference requirements per trial (other models with fixed scenarios: 11.02--11.16). A model with lower end-to-end coverage may therefore suit a well-defined task, such as drafting requirements after an engineer confirms the scenarios. In a separate paired assessment, mean normalised rubric scores were 91.8\% for single-call and 93.7\% for workflow outputs.

In the juicer ablation without requirement-stage retrieval, full technical-validity ratings were 90.9\% under per-scenario generation and 85.6\% under joint generation with retrieval effects on reference coverage depended on the chosen inventory. Full requirement simulatability ratings remained at 57.3–58.3\% across configurations. This persistent gap highlights the relevance of simulation classification and alternative planning on deployed simulation planning workflows, while motivating future evaluation of clarification, classification and alternative planning, with independent engineering review of routing decisions and the validity of proposed alternatives. 

%% file: Manuscript-Sections/Manuscript-Terminology.tex

\section*{Terminology}
\label{sec:terminology}

The terms below distinguish generated records, frozen comparison references, automatic clusters and reviewed families.

\noindent\textit{Operational terminology used in the manuscript.}

\begingroup
\small
\setlength{\LTleft}{0pt}
\setlength{\LTright}{0pt}
\renewcommand{\arraystretch}{1.12}
\edef\SimAgentSavedTableCounter{\number\value{table}}
\ifcsname theHtable\endcsname
\renewcommand{\theHtable}{simagent-terminology-\arabic{table}}
\fi
\begin{longtable}{@{}>{\raggedright\arraybackslash}p{\dimexpr 0.25\linewidth-\tabcolsep\relax} >{\raggedright\arraybackslash}p{\dimexpr 0.75\linewidth-\tabcolsep\relax}@{}}
\toprule
\textbf{Term} & \textbf{Operational definition in this study} \\
\midrule
\endfirsthead
\toprule
\textbf{Term} & \textbf{Operational definition in this study} \\
\midrule
\endhead
\midrule
\endfoot
\bottomrule
\endlastfoot
Admissible match & A generated–reference pair with a compatible reference and cosine similarity at or above the locked threshold. \\
\addlinespace[0.35em]
Automatic cluster & A group produced by a numerical clustering rule. Baseline partitions use average-linkage HAC and cosine distance; these groups differ from reviewed families. \\
\addlinespace[0.35em]
Chunk & A bounded corpus passage with source metadata. Chunk overlap is shared text across adjacent boundaries. \\
\addlinespace[0.35em]
Call structure & The ablation factor contrasting four per-scenario requirement calls with one joint call, both requesting sixteen requirements per trial. This differs from HITL review and iterative refinement. \\
\addlinespace[0.35em]
Compatibility & Eligibility of a generated–reference pair before similarity thresholding. A scenario's lifecycle category selects the matching frozen lifecycle reference. Requirements inherit their parent scenario’s lifecycle category and are compared only with that category’s four frozen requirements. Their own category field does not select the pool. In the reported end-to-end results, a few scenarios were instead assigned to their nearest reference scenario (Appendix D.2.1). \\
\addlinespace[0.35em]
Cosine similarity & The normalised dot product of nonzero embeddings. Retrieval, reference alignment and clustering use it with different thresholds and purposes. \\
\addlinespace[0.35em]
Embedding & A fixed-dimensional representation under a specified model. Comparisons require the same embedding space; vector similarity does not establish correctness. \\
\addlinespace[0.35em]
End-to-end requirement generation & Requirement generation from each trial’s generated scenarios, retaining upstream scenario variation. \\
\addlinespace[0.35em]
Engineering accuracy & Assessment against engineering criteria. Ordinal rubric scores and their normalised summaries are not probabilities of correctness. \\
\addlinespace[0.35em]
Entity & One generated scenario or requirement record. Repeated text in separate records remains separate entities. \\
\addlinespace[0.35em]
Entity alignment & The fraction of entities with at least one admissible reference match. Multiple entities can match the same reference. \\
\addlinespace[0.35em]
HITL review & Engineer review at stage boundaries, disabled in the controlled model-comparison, isolated-generation and factorial experiments. \\
\addlinespace[0.35em]
Input perturbation & A registered wording or presentation change intended to preserve engineering meaning. Inputs and evidence are fixed within each paired comparison. \\
\addlinespace[0.35em]
Isolated requirement generation & Requirement generation with fixed parent-reference scenarios and perturbed requirement-stage wording. Comparison with end-to-end generation is descriptive because parent content and perturbation families can differ. \\
\addlinespace[0.35em]
Lifecycle category & One of four scenario groups, coded M01–M04: normal operation, foreseeable misuse, accidental events and environmental exposure. A requirement takes the category of its parent scenario or fixed reference scenario, which selects its four-reference comparison pool. Categories differ from the reviewed-family codebook. \\
\addlinespace[0.35em]
Lifecycle scenario & An account of product use, foreseeable misuse, an accidental event or environmental exposure. \\
\addlinespace[0.35em]
Nearest-medoid occupancy & Distinct references selected as entities’ highest-similarity compatible matches meeting the threshold, reported as a count or reference-normalised fraction. \\
\addlinespace[0.35em]
Off-reference fraction & The fraction of entities without an admissible reference match: one minus entity alignment. It does not by itself establish engineering error or novelty. \\
\addlinespace[0.35em]
One-to-one reference coverage & The maximum number of admissible pairs without entity or reference reuse, reported as a count or reference-normalised fraction. \\
\addlinespace[0.35em]
PCA projection & Coordinates from centred raw cached embeddings. Scenario plots fit two components separately per product; these coordinates do not define matching or family assignments. \\
\addlinespace[0.35em]
Qualitative requirement & What the product must withstand, resist, maintain or prevent under a scenario. Numerical simulation values are resolved later. \\
\addlinespace[0.35em]
Reference medoid & A pilot entity selected for mean cosine similarity within a category or cluster. Frozen medoids are comparison anchors, not exhaustive ground truth. \\
\addlinespace[0.35em]
Retrieval query & A search request based on upstream output, the next task and database description. The evaluated configuration uses GPT-4o and five queries per database. \\
\addlinespace[0.35em]
Retrieval similarity bands & Evaluated passage buckets: high (0.6, 1.0] and medium [0.4, 0.6]. These bands organise retrieval passages and differ from the calibrated alignment and clustering thresholds. \\
\addlinespace[0.35em]
Reviewed family & A group of records expressing the same event or engineering demand under the descriptive codebook. Each record has one primary family, its dominant event or obligation; secondary tags record additional content. Requirement-family IDs retain the product and lifecycle-category codes. \\
\addlinespace[0.35em]
Richness & The number of groups observed in a stated trial or corpus. Automatic-cluster and reviewed-family richness use different grouping rules; neither measures completeness. \\
\addlinespace[0.35em]
Secondary tag & An additional explicit event or obligation in a composite record, excluded from primary-family richness. \\
\addlinespace[0.35em]
Simulatability & Assessor judgement of whether a qualitative requirement can be translated into an analysis output or acceptance check. Partial satisfaction is distinct from a solver-support decision or a complete numerical specification. \\
\addlinespace[0.35em]
Simulation eligibility & The Simulation Classifier's label for a requirement: direct (simulatable directly), indirect (representable with assumptions) or not simulatable in its current form, independently of solver support (Section~\ref{subsubsec:workflow-classification}). \\
\addlinespace[0.35em]
Solver support & Available solver or toolkit capabilities for the identified analysis types. Unsupported eligible requirements can require an alternative analysis. \\
\addlinespace[0.35em]
Threshold-graph reach & References with at least one admissible entity connection, reported as a count or reference-normalised fraction. One entity can reach multiple references. \\
\addlinespace[0.35em]
Traceability & The ability to follow an artifact to parent identifiers and evidence locations, assessed separately from passage support. \\
\addlinespace[0.35em]
Trial & A registered input instance for a stated product, model and scope. Pairing follows the study design; entities within a trial are not independent trials. \\
\end{longtable}
\setcounter{table}{\SimAgentSavedTableCounter}
\endgroup

%% file: Manuscript-Sections/Manuscript-Abbreviations.tex

\section*{Abbreviations}
\label{sec:abbreviations}

\begingroup
\small
\setlength{\LTleft}{0pt}
\setlength{\LTright}{0pt}
\renewcommand{\arraystretch}{1.12}
\edef\SimAgentSavedTableCounter{\number\value{table}}
\ifcsname theHtable\endcsname
\renewcommand{\theHtable}{simagent-abbreviations-\arabic{table}}
\fi
\begin{longtable}{@{}>{\raggedright\arraybackslash}p{\dimexpr 0.20\linewidth-\tabcolsep\relax} >{\raggedright\arraybackslash}p{\dimexpr 0.80\linewidth-\tabcolsep\relax}@{}}
\toprule
\textbf{Abbreviation} & \textbf{Expansion} \\
\midrule
\endfirsthead
\toprule
\textbf{Abbreviation} & \textbf{Expansion} \\
\midrule
\endhead
\midrule
\endfoot
\bottomrule
\endlastfoot
AI & Artificial intelligence \\
\addlinespace[0.35em]
API & Application programming interface \\
\addlinespace[0.35em]
CAD & Computer-aided design \\
\addlinespace[0.35em]
CAE & Computer-aided engineering \\
\addlinespace[0.35em]
CI & Confidence interval \\
\addlinespace[0.35em]
HAC & Hierarchical agglomerative clustering \\
\addlinespace[0.35em]
HITL & Human-in-the-loop \\
\addlinespace[0.35em]
HVAC & Heating, ventilation and air conditioning \\
\addlinespace[0.35em]
ID & Identifier \\
\addlinespace[0.35em]
JSONL & JavaScript Object Notation Lines \\
\addlinespace[0.35em]
LLM & Large language model \\
\addlinespace[0.35em]
MAE & Mean absolute error \\
\addlinespace[0.35em]
NASA & National Aeronautics and Space Administration \\
\addlinespace[0.35em]
PCA & Principal component analysis \\
\addlinespace[0.35em]
RAG & Retrieval-augmented generation \\
\addlinespace[0.35em]
SME & Subject-matter expert \\
\end{longtable}
\setcounter{table}{\SimAgentSavedTableCounter}
\endgroup

Mathematical notation and formulations are given in Appendix D.

%% file: Manuscript-Sections/Manuscript-Section-1.tex

\section{Introduction}
\label{sec:intro}
\subsection{Motivation and contributions}
\label{subsec:motivation}

Before a mechanical assembly can be simulated, an engineer must first decide what needs to be simulated. This requires translating information about the product, its intended use, and its operating environment into a sequence of engineering decisions: which real-world situations are relevant; what the product must withstand, maintain, or prevent in those situations; which physical phenomena and analyses are needed to assess those requirements; and what loading, environmental, and material conditions must be represented. For example, analysing a manual citrus juicer does not begin simply with its geometry. An engineer may first need to consider a normal-use or misuse scenario, determine the resulting structural requirement, identify an analysis capable of assessing that requirement, and specify the corresponding loads and material behaviour. These decisions are both technically demanding and interdependent, with choices made at one stage constraining those that follow. As a result, substantial specialist knowledge and engineering effort may be required before numerical model construction begins.

Recent advances in large language models (LLMs) and agentic workflows offer a way to assist this early simulation-planning process by combining natural-language reasoning with structured product information and access to engineering knowledge. In this work, we investigate how LLMs and agentic workflows can support this task for mechanical assemblies. We focus on the upstream stages that connect product and application context to use-case scenarios, qualitative simulation requirements, analysis choices, simulation conditions, and material modelling choices. Detailed numerical-model construction, mesh generation, solver-deck generation, solver execution, and interpretation of simulation results are outside the present scope. Our objective is therefore to support the engineering decisions that define the simulation problem, rather than to automate numerical simulation end to end.

To this end, we present the \emph{Simulation Preparation Workflow}, a multi-agent system (MAS) for planning and preparation of mechanical-assembly simulations. The multi-agent formulation decomposes the planning problem into a sequence of specialised agents, each responsible for a distinct engineering task. This decomposition allows the instructions, engineering knowledge, and input context to be tailored to each decision, rather than relying on a single LLM to generate the complete simulation plan in one step. The workflow begins with an assembly graph that describes the product components and their relationships, together with a product description and application context. It first identifies relevant use-case scenarios and derives qualitative simulation requirements for each scenario. These requirements are then classified according to whether they can be addressed through simulation, the physical phenomena involved, and the candidate analysis types required. When a requirement is suitable for simulation but calls for an analysis that is unavailable within the confirmed solver or tool capabilities, an alternative-analysis planner proposes substitute analysis procedures together with their assumptions, limitations, and validation requirements. Subsequent stages identify the simulation conditions needed to assess each requirement, resolve corresponding parameter values or ranges, and determine appropriate constitutive-model assumptions and material-data needs. As a result, later modelling decisions remain tied to the specific requirement they are intended to address.

The success of this staged formulation depends not only on how the tasks are divided, but also on what information each agent receives. A key design choice is therefore to provide each agent with engineering knowledge relevant to its task without exposing every agent to all available information. To support this, we supply engineering ontologies within task-specific agent instructions, and retrieve passages from a store of industry standards through retrieval-augmented generation (RAG). During retrieval, queries are formed using both the information available from the preceding stage and the engineering task to be performed next. For example, when requirements are generated for a particular use-case scenario, retrieval is conditioned on that scenario and on the requirement-generation task rather than on the product description alone. At stages that process multiple scenarios, requirements, or parameters, each item can also be handled separately with its corresponding context and retrieved information. Retrieved passages retain source and location information, allowing an engineer to inspect the documentary material supplied to an agent during generation. Retaining this information is consistent with established simulation guidance that emphasises documenting model applicability, uncertainty, and supporting evidence \parencite{nasa2024std7009b}. This source traceability makes the basis for a generated decision inspectable, but it does not establish that the decision itself is technically correct.

This distinction between traceability and technical correctness also motivates the evaluation strategy used in this work. Because the workflow generates use-case scenarios and simulation requirements as open-ended engineering outputs, their quality cannot be characterised by semantic similarity alone. Two outputs may express the same concept yet both be technically inadequate, while different outputs may represent distinct but defensible engineering considerations. We therefore assess engineering quality separately from semantic variability and coverage of reference concepts. The quantitative study considers two mechanical assemblies: a manual citrus juicer and a motorised robotic gripper. Engineering quality is assessed with an LLM-based rubric, checked against blinded subject-matter expert (SME) ratings for a subset of requirements, while complementary semantic analyses examine alignment with reference concepts and variation across input perturbations and model configurations. A $2\times2$ factorial ablation study further examines the effects of per-scenario versus joint requirement generation and of requirement-stage retrieval, separately and in combination.

The paper makes four principal contributions:
\begin{enumerate}
    \item We develop an assembly-centred, staged agentic workflow that connects product and application context to a sequence of simulation-planning decisions, from use-case scenarios and qualitative simulation requirements through analysis selection, simulation conditions, and material modelling choices.
    \item We develop a task-aware information and retrieval architecture built around a retrievable engineering knowledge base of industry standards, together with structured engineering vocabularies supplied to specific agents. Specialised agents receive task-specific context, and retrieval queries are conditioned on both the preceding workflow information and the engineering task to be performed next.
    \item We develop a capability-aware alternative-analysis planner for requirements whose requested analyses are unavailable within the confirmed solver or tool capabilities. The planner proposes substitute analysis procedures while making their assumptions, limitations, and validation requirements explicit.
    \item We provide an evaluation methodology that separates engineering correctness from semantic variability and coverage of reference concepts, and use it to assess upstream workflow behaviour and selected architectural mechanisms, including item-level processing and RAG, across two mechanical-assembly cases.
\end{enumerate}

Accordingly, the empirical conclusions are limited to the products, workflow stages, model configurations, and evidence examined in the present study.

The remainder of the manuscript is organised as follows. Section 2 describes the workflow, its retrieval architecture and alternative-analysis planning. Section 3 defines the evaluation questions, study designs and assessment methods. Section 4 presents the semantic-variability, reference-coverage, architectural-ablation, accuracy and retrieval-audit results. Section 5 discusses their engineering implications and limitations, and Section 6 states the conclusions. Appendices A–G provide supplementary figures, frozen evidence and reference medoids, mathematical formulations, calibration matrices, the prototype interface and the structure of each agent's outputs.

\subsection{Related work}
\label{subsec:background}
\subsubsection{Knowledge-based and agentic engineering workflows}

The use of computational methods to capture and reuse specialist engineering knowledge predates LLMs by several decades. Knowledge-based engineering systems formalised product and process knowledge so that it could be reused within design workflows \parencite{larocca2012kbe}. In simulation, the consultative expert system developed by \textcite{chen1988femod} encoded rules for finite-element modelling decisions, including element selection, meshing, and refinement. This early work illustrates an important point that remains relevant here: simulation preparation depends on engineering knowledge that is not contained in geometry alone. Because the knowledge bases and inference rules were encoded explicitly, such systems were typically tied to particular software or modelling tasks.

LLM-based agents offer a more flexible way to organise such knowledge-intensive workflows. A recent survey documents rapidly growing use of LLMs across mechanics, product design, and manufacturing, while also identifying limitations of general-purpose models for specialised engineering tasks \parencite{mustapha2025survey}. In adjacent engineering domains, multi-agent approaches have been used to divide complex processes into specialised tasks and to pass intermediate outputs between them. The Multi-Agents Collaboration Framework for Requirements Engineering (MARE) separates software requirements engineering into elicitation, modelling, verification, and specification tasks and provides a shared workspace for intermediate requirements artefacts \parencite{jin2024mare}. The Knowledge-Driven Multi-Agent Framework for Intelligent Requirements Development (iReDev) similarly coordinates knowledge-driven agents through a shared artefact pool and incorporates human review into requirements development \parencite{jin2025iredev}. In conceptual systems engineering, \textcite{massoudi2026agentic} use a design-state graph to maintain requirements, physical embodiments, and executable modelling information across a staged multi-agent workflow. These studies are relevant to the present work because they show how task decomposition and structured intermediate information can support continuity across engineering decisions. Their target outputs, however, are software requirements or conceptual system designs rather than simulation plans derived from mechanical-assembly and application context.

\subsubsection{Agentic automation of numerical simulation}

A rapidly growing body of work applies LLM agents directly to computer-aided engineering (CAE) and numerical simulation. Within finite element analysis (FEA), MechAgents organises agents around planning, formulation, coding, execution, and critique for mechanics problems and demonstrates the approach on elasticity problems \parencite{ni2024mechagents}. AutoFEA combines stepwise planning, retrieval of relevant simulation examples, code generation, and CalculiX execution to generate FEA input files from problem descriptions \parencite{hou2025autofea}. MooseAgent similarly decomposes user-specified simulation requirements into tasks, retrieves examples and documentation from a vector database, and iteratively generates and checks input files for the Multiphysics Object-Oriented Simulation Environment (MOOSE) \parencite{zhang2025mooseagent}. More recently, Agentic Large Language Models Fine-Tuned for Finite Element Methods (ALL-FEM) combines domain-specific fine-tuning with specialised agents that formulate problems, generate and debug FEniCS code, check consistency, and visualise results across a range of solid, fluid, and multiphysics problems \parencite{deotale2026allfem}. An end-to-end multi-agent FEA framework for solid mechanics has also been proposed with the aim of automating the progression from natural-language problem descriptions to simulation results \parencite{sarker2026multiaiagentfea}.

Comparable developments are occurring in computational fluid dynamics. \textcite{dong2025finetuningcfd} fine-tune a domain-specific model and embed it in a multi-agent workflow that generates, executes, verifies, and corrects OpenFOAM simulations. Foam-Agent extends this direction with specialised agents for the end-to-end OpenFOAM workflow and a multi-index retrieval scheme whose index selection depends on the workflow stage \parencite{yue2026foamagent}. At a broader CAE level, \textcite{guo2026llmcae} formulate LLM-powered agents as systems that can plan, execute, and adapt engineering workflows, and demonstrate this idea for automated model order reduction solver development.

These studies establish that agentic systems can automate substantial parts of numerical-model formulation, software configuration, code generation, execution, and checking. The present work addresses a different point in the engineering process. Rather than beginning with an already posed mechanics problem or simulation requirement, the workflow begins with information about a mechanical assembly and its application and first determines the scenarios, qualitative requirements, and analysis needs that define the simulation problem. Solver execution is deliberately outside the present scope. A related question arises when the analysis implied by an engineering requirement is not available within the confirmed tool set. The studies above mainly plan, generate, or adapt tasks within an existing numerical workflow; they do not directly address requirement-specific replanning around an unavailable analysis capability while explicitly recording the assumptions, validity limits, and verification needs of the substitute procedure. This distinction motivates the alternative-analysis planning component considered in this work.

\subsubsection{Engineering knowledge grounding and task-aware retrieval}

A further strand of related work concerns how external engineering knowledge is selected and supplied to LLMs. RAG provides a general mechanism for combining model generation with information retrieved from an external knowledge source \parencite{lewis2020rag}. Engineering-specific work has adapted this idea to technical knowledge and engineering data. \textcite{siddharth2024engineeringrag} extract explicit engineering-design relations from patent descriptions and use the resulting knowledge base to ground LLM responses. MechRAG targets heterogeneous mechanical-engineering information and integrates representations associated with computer-aided design (CAD) and CAE data into a multimodal retrieval architecture \parencite{li2025mechrag}. ManuRAG develops multimodal retrieval for manufacturing question answering over text, images, formulas, and tables \parencite{li2026manurag}. These systems demonstrate the value of bringing external engineering information into the generation process rather than relying only on knowledge encoded in model parameters.

Retrieval can also be conditioned on the task to be performed. Outside engineering, \textcite{asai2023taskaware} show that explicit instructions describing retrieval intent can be used to guide document selection across different tasks. Within engineering, \textcite{khan2026taskawarerag} dynamically select retrieval strategies according to query intent for natural-language interaction with underground digital twins. Foam-Agent likewise selects among several engineering knowledge indexes according to the current simulation-workflow stage \parencite{yue2026foamagent}. The retrieval mechanism in the present workflow builds on this broader task-aware principle but applies it within a sequential simulation-planning process. A query is generated from both the particular item being processed, such as a use-case scenario, and a description of the engineering decision required at the next stage. Retrieval can then be repeated separately for different scenarios or parameters. The relevant distinction is therefore not RAG itself, nor task-aware retrieval in general, but the use of task-specific retrieval within the staged information flow of the proposed simulation-planning workflow. Its effect on generated outputs is assessed experimentally rather than inferred from the architecture.

\subsubsection{Evaluation of generative engineering workflows}

Evaluation is a recurring challenge in LLM-based engineering because different metrics capture different failure modes. Prior simulation-oriented studies distinguish between whether a generated artefact can be constructed or executed and whether it is physically, numerically, or functionally correct. For example, FEABench evaluates both software interaction and quantitative correctness, while other recent frameworks assess combinations of model validity, execution success, code compatibility, workflow completion, or agreement with expert-created references \parencite{mudur2025feabench, moeltner2026creation, deotale2026allfem, hou2025autofea, massoudi2026agentic}. These studies motivate treating engineering quality as multidimensional rather than relying on a single success criterion.

The evaluation of open-ended language outputs introduces additional concerns. Small, meaning-preserving changes in prompt formatting can produce large differences in LLM performance, which motivates testing sensitivity rather than relying on a single prompt realisation \parencite{sclar2024spuriouspromptformatting}. LLM-based judges provide a scalable way to evaluate open-ended outputs, but they can exhibit position, verbosity, self-enhancement, and reasoning biases; comparison with human judgements therefore remains important \parencite{zheng2023mtbench}. Requirements-engineering systems have consequently combined automated metrics with human assessment \parencite{jin2024mare}, while iReDev evaluates generated artefacts using both conventional measures and an LLM-as-judge metric \parencite{jin2025iredev}.

Taken together, the literature establishes the individual foundations used in this work: reuse of specialist engineering knowledge, staged multi-agent reasoning, retrieval-grounded generation, and substantial automation of numerical simulation. The distinction of the present study lies in where these mechanisms are applied and how they are evaluated. The workflow targets the upstream transition from assembly and application context to scenarios, qualitative simulation requirements, analysis choices, and simulation inputs; it conditions knowledge retrieval on both the current workflow item and the next engineering task; and it considers alternative analysis procedures when the requested capability is unavailable. Consistent with the limitations identified in prior evaluation studies, the empirical assessment separates technical correctness from source traceability, semantic variability, and coverage of reference concepts rather than treating any one of these as a surrogate for overall engineering quality.

%% file: Manuscript-Sections/Manuscript-Section-2.tex
\section{Simulation Preparation Workflow}
\label{sec:workflow}

The Simulation Preparation Workflow converts product and application context into a structured set of decisions that can be used to define a numerical simulation. Its purpose is not to build or run the numerical model. Instead, it establishes what should be simulated, why it should be simulated, which analyses are appropriate, and which simulation inputs still need to be specified. The workflow is organised as a sequence of specialised agents so that each decision can be made using the information relevant to that task rather than an undifferentiated history of the entire process.

\begin{figure}[t]
    \centering
    \includegraphics[width=\linewidth]{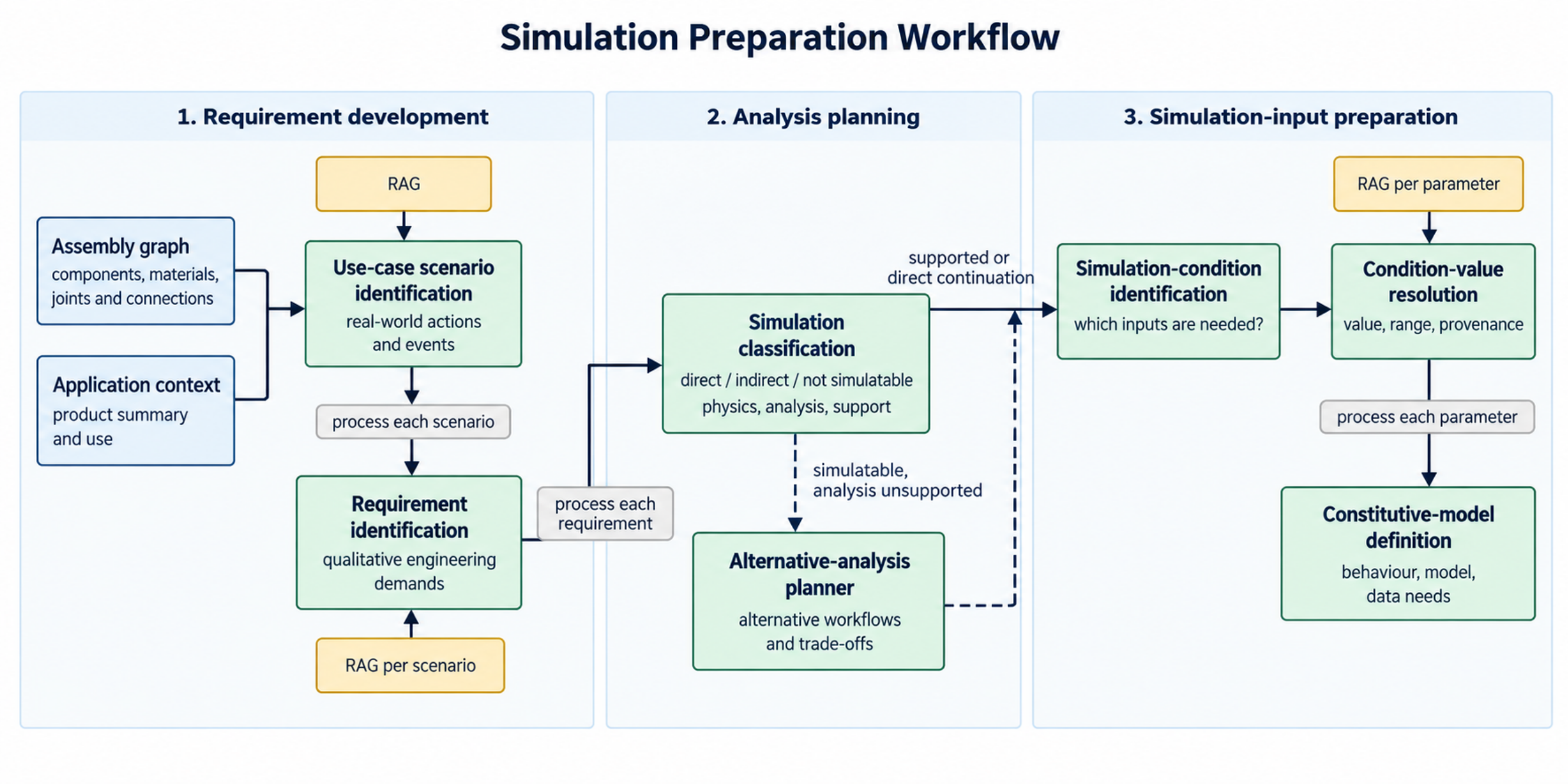}
    \caption{\ME{The above flowchart needs visual improvements} Overview of the Simulation Preparation Workflow. Product and application context is translated into use-case scenarios and qualitative simulation requirements. Each requirement is then assessed for simulation eligibility, relevant physics, analysis type, and compatibility with the available simulation capabilities. Requirements that proceed to simulation are subsequently translated into the conditions, parameter values, and material-model information required to formulate the analysis. Alternative analysis strategies can be considered when the preferred analysis is not supported by the available capabilities.}
    \label{fig:workflow-overview}
\end{figure}

Figure~\ref{fig:workflow-overview} summarises the information flow through the proposed workflow. At a high level, the workflow is organised into three conceptual phases:

\begin{enumerate}
    \item \textbf{Requirement development.}
    Product and application information is first translated into real-world use-case scenarios and then into qualitative simulation requirements associated with those scenarios. For example, for a manual citrus juicer, the workflow may consider a scenario in which a user applies force during normal operation and derive a requirement related to deformation, structural integrity, or another relevant product response.

    \item \textbf{Analysis planning.}
    Each requirement is then examined to determine whether it can be assessed through simulation, which physical phenomena are relevant, and which analysis types are appropriate. The workflow also considers whether the required analysis is supported by the available simulation capabilities. If the preferred analysis is unavailable, an alternative analysis strategy can be considered. For example, assessing whether a manual citrus press survives a drop calls for dynamic analysis. If only static analyses are available, a justified equivalent load could provide an approximate simulation of the impact response.

    \item \textbf{Simulation-input preparation.}
    For requirements that proceed to simulation, the workflow identifies the conditions and material information needed to formulate the corresponding analysis. These may include loading or environmental parameters, their values or ranges, and the material behaviour that must be represented. For the citrus-juicer example, this stage could identify the applied load required for the structural analysis together with the constitutive representation and material data needed for the relevant components.
\end{enumerate}

These phases are sequentially connected rather than independent. The use-case scenario provides the context for a requirement, the requirement determines which analysis is needed, and the selected analysis determines which simulation inputs must be specified. The workflow preserves these relationships so that each downstream decision remains connected to the engineering requirement that motivated it.

Table~\ref{tab:workflow-stages} (Appendix~G) summarises the engineering question addressed by each stage and its principal output. The separation between stages is deliberate. In particular, the workflow distinguishes \emph{what the product must withstand, maintain, or prevent} from \emph{how that requirement should be analysed}. It also distinguishes \emph{which simulation inputs are required} from \emph{what values or ranges should be assigned to them}. In this way, each stage addresses a focused engineering decision while passing on the information required by the stages that follow.

The remainder of this section explains how these decisions are produced and connected. We first describe how product context is converted into use-case scenarios, requirements, and analysis decisions, and then how requirements that proceed to simulation are translated into simulation conditions and material-model information. We subsequently describe the mechanisms that operate across these stages, including item-level processing and task-conditioned retrieval, before discussing capability-aware alternative analysis planning, the scope and traceability of the resulting outputs, and human review between stages.

\subsection{Extracting simulation requirements from product context}
\label{subsec:workflow-requirements}
\subsubsection{Input representation and use-case scenario identification}
\label{subsubsec:workflow-scenarios}

The workflow takes as input an assembly graph and an optional short description of the product and its intended application. The graph represents the product’s structure through component names, materials, hierarchy, joints, and connections, giving the agents structured product information without requiring them to reason directly from raw geometry. Together, these inputs inform scenario identification and retrieval of relevant documentary information.

The first stage identifies \emph{use-case scenarios}. It begins with a product-classification step that uses these inputs to identify the product and its industry and to write targeted instructions for scenario identification. (Appendix~G records these two steps separately as Stages~1 and~2.) A use-case scenario is defined here as a real-world action or event involving the product, rather than as a numerical test condition or an analysis label. For example, ``a user presses the lever during normal operation'' is a use-case scenario, whereas ``a 250~N static load'' is a simulation condition. The distinction is important because the scenario supplies the physical and operational context from which requirements are subsequently derived. The generation instructions therefore encourage coverage of normal operation and relevant special cases, such as foreseeable misuse, accidental events, cleaning or maintenance, transport or storage, and environmental exposure.

Each scenario is recorded with a category, description, and source information where available. Its role is to capture the operating context from which simulation requirements will be derived, rather than to define the numerical simulation itself. A scenario may therefore contain contextual quantities, such as an approximate force, temperature, or duration, when they are supported by the available information, but these values are not treated as final simulation inputs. The required simulation conditions and their numerical values are identified and resolved later, after a specific requirement and analysis have been established.

\subsubsection{Qualitative requirement identification}
\label{subsubsec:workflow-requirements}

The Requirement Identifier processes one use-case scenario at a time and translates it into a small set of qualitative simulation requirements. In the current configuration, four requirements are generated for each scenario. Each requirement describes the engineering demand---for example, that a component must resist excessive deformation, maintain contact, or tolerate an environmental exposure---without yet assigning the numerical force, temperature, duration, or other magnitude needed to assess it.

This separation prevents a numerical value associated with the scenario from being mistaken for the requirement itself. Returning to the citrus-juicer example, a scenario in which a user applies force to the handle may lead to a requirement that the lever and joints maintain structural integrity during operation. The magnitude and direction of the applied force are separate simulation conditions and are determined downstream.

Each requirement remains linked to its parent scenario and is recorded with an engineering category, priority, potential failure modes, and source information where available. The requirement-generation agent also receives structured engineering vocabularies covering functional and design concerns, environmental quantities, and relevant standards. These vocabularies guide the terminology and range of considerations available to the agent; the presence of a concept in a vocabulary does not imply that it is applicable to the product or scenario being analysed.

\subsubsection{Simulation classification and solver support}
\label{subsubsec:workflow-classification}

The Simulation Classifier processes each requirement independently and determines whether, and how, it can be addressed through computational simulation. Each requirement is assigned to one of three categories:

\begin{itemize}
    \item \textbf{Direct.}
    The requirement can be assessed by modelling the relevant physical phenomenon itself. For example, if the citrus-juicer lever must resist excessive deformation under a user's applied force, the structural response can be represented directly in a mechanical analysis.

    \item \textbf{Indirect.}
    The requirement cannot be represented directly with the available analysis capability, but its effect can be approximated through an explicit modelling assumption. For example, if long-term joint wear is relevant but wear evolution is not modelled explicitly, its effect could instead be represented by an assumed increase in joint clearance, a reduction in stiffness and/or strength, an introduction of stress concentration regions, and so on. The resulting simulation therefore evaluates the consequence of the assumed degradation rather than the degradation process itself.

    \item \textbf{Not simulatable.}
    No defensible direct or indirect representation is identified within the current simulation framing. For example, a requirement concerning how comfortable the juicer handle feels to a user would normally require human-factors evidence rather than the physical simulation capabilities considered here.
\end{itemize}

This stage's output structure is provided in Appendix~G, Stage~4. The distinction is therefore not simply between requirements that can or cannot be simulated. It also records whether the relevant phenomenon is represented directly or only through an explicit surrogate assumption. A requirement classified as \emph{not simulatable} is not necessarily impossible to study computationally; rather, no suitable representation has been identified within the scope and capabilities considered by the workflow.

For requirements classified as direct or indirect, the classifier identifies the relevant physics and candidate analysis types. It then compares those analysis needs with the capabilities available to the workflow. Simulation relevance and solver support are therefore treated as separate questions: a requirement may be suitable for simulation even when the available tools do not support the analysis that would normally be used to assess it. Direct and indirect requirements whose preferred analysis is supported continue to simulation-input preparation. When the preferred analysis is unsupported, the requirement is first passed to the capability-aware planning component described in Section~\ref{subsec:workflow-alternative-planning}, and the selected alternative then proceeds to simulation-input preparation.

\subsection{Generating simulation inputs from requirements}
\label{subsec:workflow-inputs}

Once a requirement has been classified as direct or indirect, the workflow determines the information needed to formulate the corresponding numerical simulation. This preparation is separated into three decisions: (i) identify the relevant simulation conditions, (ii) resolve their numerical values or ranges, and (iii) determine an appropriate constitutive representation for the relevant materials, which, depending on the analysis type, may account for the identified simulation conditions. These decisions are made in this order because the appropriate material representation can depend on the conditions under which the product is analysed. For example, temperature, loading rate, or repeated loading may affect whether a simple linearly-elastic representation is sufficient or whether additional material behaviour description would be appropriate, e.g. temperature- and rate-dependent elasticity or complete departure from linear elasticity.

\subsubsection{Simulation-condition identification and value resolution}
\label{subsubsec:workflow-conditions}

The simulation-condition stage separates two questions: which quantities are needed to assess the requirement, and what numerical values or ranges should be assigned to those quantities. The first question is handled by the Simulation Condition Identifier. Here, the term \emph{simulation condition} is used broadly to include applied loads, environmental quantities, boundary-condition inputs, and other parameters required by the selected analysis. The identifier selects relevant quantities from a structured parameter taxonomy using the requirement, its associated physics and analysis type, any modelling assumptions, and the assembly context. For each selected quantity, it records the expected unit and the component or external entity to which the condition applies, while deliberately leaving the numerical value unresolved. The identifier also considers a predefined baseline set of environmental variables for each requirement so that common ambient conditions can be represented alongside requirement-specific quantities.

The numerical value or range of each identified condition is then resolved separately. The resolver first searches the retrieved information for evidence relevant to that specific parameter and records how the resulting value was obtained. Three provenance categories are used:

\begin{itemize}
    \item \textbf{Exact.}
    The numerical value is stated explicitly in the retrieved material. For example, if a product specification or test document states that an applied load is 250~N, the value can be carried forward directly from that source.

    \item \textbf{Inferred.}
    The value is not stated directly, but it can be derived from information contained in the retrieved material. For example, if a source provides the quantities needed to calculate an equivalent force or pressure, the resolver may derive the required simulation input and record the reasoning used to obtain it.

    \item \textbf{LLM knowledge.}
    No suitable numerical value can be obtained from the retrieved material, so the LLM provides an engineering estimate based on its internal knowledge. For example, it may propose a plausible range for an operating or environmental quantity that is required by the analysis but is absent from the available sources.
\end{itemize}

These labels describe the \emph{origin} of a value rather than its accuracy or confidence. In particular, an inferred value depends on the assumptions used in the derivation, while a value based on LLM knowledge is not supported by retrieved documentary evidence. The resolver therefore records a rationale for inferred and LLM-derived values so that these assumptions and estimates can be reviewed before they are used in a numerical model setting. This stage's output structure is provided in Appendix~G, Stage~7.

\subsubsection{Constitutive-model definition}
\label{subsubsec:workflow-constitutive}

The constitutive stage uses the classified requirement, assembly materials, identified simulation conditions, and resolved condition values to select a material-behaviour class and corresponding constitutive model. The selection is constrained by predefined lists of material behaviours, constitutive models, and model parameters. The decision considers the material family together with the selected analysis and the conditions under which the material is expected to operate. For example, a metallic component that is expected to remain within its elastic range under a linear static analysis may be represented by a linear-elastic model. By contrast, requirements involving post-yield deformation, significant rate dependence, or temperature-dependent behaviour may require a more complex constitutive representation.

The workflow produces a constitutive-model entry for each non-root component in the assembly graph. For the selected model, it identifies the material parameters that would be required but deliberately leaves their numerical values unresolved. The output should therefore be interpreted as a \emph{constitutive-model specification and material-data requirement}, rather than as a fully calibrated material model. Numerical material properties must still be obtained or validated before the corresponding numerical simulation can be constructed; this could be supported by adding material-specific retrieval sources.

\subsection{Item-level execution and task-conditioned retrieval}
\label{subsec:workflow-rag}

The preceding subsections describe the engineering decisions made at various stages of the workflow. A separate question is how the information supplied to each agent is controlled as the workflow progresses. Two mechanisms are used for this purpose: \emph{item-level execution}, which processes individual scenarios, requirements, or parameters separately, and \emph{task-conditioned retrieval}, which retrieves information for the particular item and engineering decision being considered.

\subsubsection{Item-level execution}

Once a stage produces multiple outputs, the workflow generally processes those outputs individually in the stages that follow. Each use-case scenario is passed separately to requirement identification; each requirement is classified and prepared for simulation separately; and each identified simulation condition is passed separately to value resolution. The context supplied to an agent therefore remains focused on the item currently being considered.

For example, a citrus juicer may have one scenario describing normal operation and another describing cleaning or environmental exposure. Processing these scenarios separately allows requirement identification to consider the structural demands associated with normal use without simultaneously reasoning over the unrelated environmental concerns associated with cleaning. The same principle applies downstream: a structural requirement and a thermal requirement can each be classified and prepared using the information relevant to that particular requirement.

This organisation also preserves the relationship between successive workflow outputs. Requirements remain associated with the scenario from which they were derived, simulation conditions remain associated with the requirement they are intended to assess, and resolved values remain associated with the corresponding condition. Item-level execution therefore provides both focused context for generation and a natural structure for retaining item-specific evidence.

\subsubsection{Task-conditioned retrieval}

\begin{figure}[H]
\centering
    \includegraphics[width=0.96\linewidth]{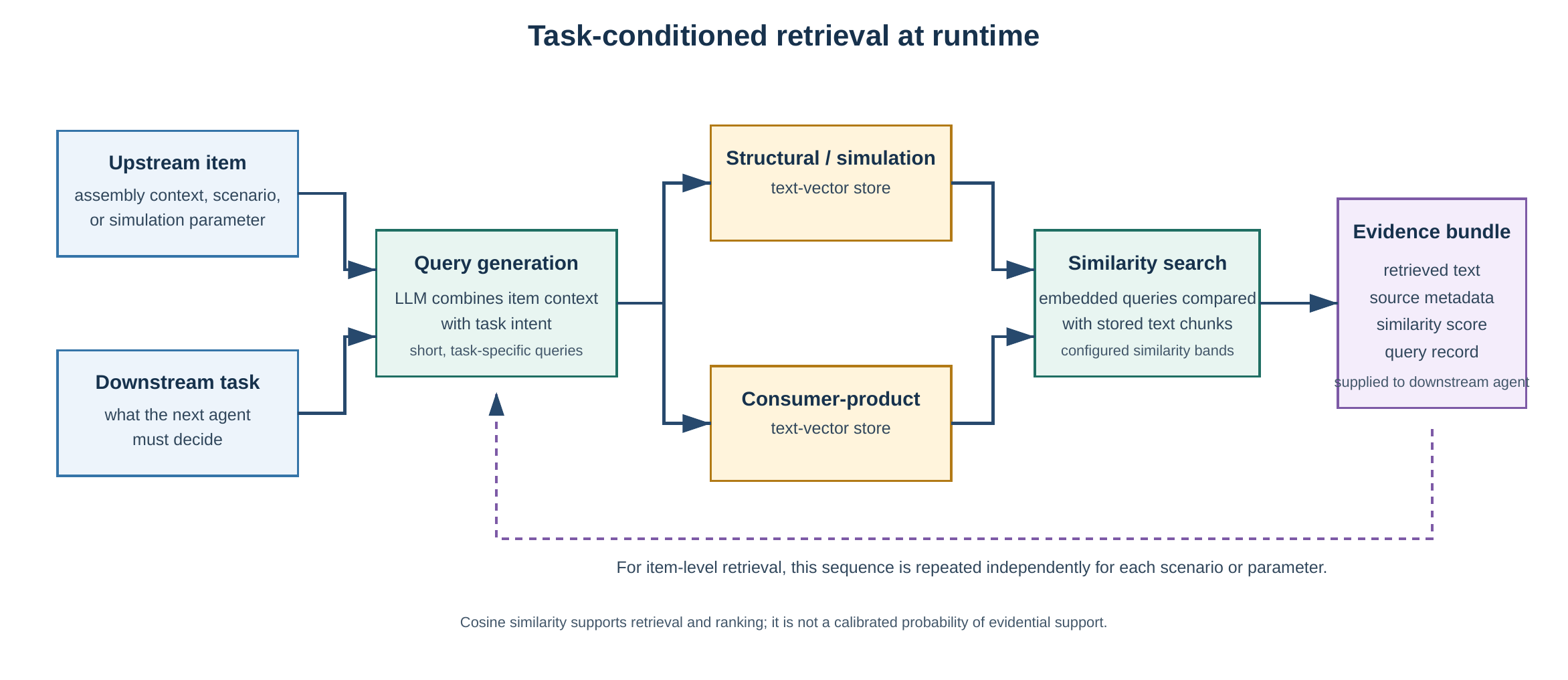}
    \caption{\ME{The above flowchart needs visual improvements} Task-conditioned retrieval in the Simulation Preparation Workflow. Search queries are generated from the upstream context together with a description of the downstream engineering task. The queries are used to retrieve relevant documentary passages, which are then supplied to the corresponding agent together with their source metadata.}
    \label{fig:task-conditioned-rag}
\end{figure}

When external information is required, retrieval is conditioned on both the current workflow context and the decision that the next agent must make. Figure~\ref{fig:task-conditioned-rag} illustrates this mechanism. Rather than issuing the same product-level search at every stage, the retrieval module generates queries from two inputs: the \emph{upstream context} available at that point in the workflow and a description of the \emph{downstream task} to be performed.

For example, when requirements are generated for a citrus-juicer scenario describing force applied to the handle, retrieval can focus on information relevant to structural loading, joints, and expected mechanical behaviour. A different scenario involving cleaning or environmental exposure can instead lead to queries concerning temperature, moisture, chemical exposure, or material compatibility. Although both searches concern the same product, the retrieved information differs because the scenario and the downstream engineering question are different.

Before use-case scenarios have been generated, the same principle is applied at the product level: retrieval is conditioned on the assembly and application context together with the scenario-identification task. After the workflow branches into individual items, retrieval can be performed separately for the relevant scenario, requirement, or parameter. In the current workflow, item-specific retrieval is used when scenarios are passed to requirement identification and when individual simulation conditions are passed to value resolution.

Retrieved passages retain source information and retrieval metadata so that the documentary context supplied to a retrieval-enabled stage can be inspected later. Similarity scores are used to identify and rank candidate passages; they are not interpreted as probabilities that a passage is correct or applicable to the engineering decision. Likewise, retrieval of a passage does not by itself establish that a generated output is technically correct. The retained evidence instead makes the informational basis of the decision more transparent and available for subsequent review.

In the evaluated configuration, the corpus consists of industry-standard documents divided into overlapping text passages (chunks), each retaining its source document and location. GPT-4o generates five queries per database, which are embedded with \texttt{text-embedding-3-large} and compared with the stored passages by cosine similarity; retrieved passages are supplied to the agent in a high-similarity band, $(0.6, 1.0]$, and a medium-similarity band, $[0.4, 0.6]$.

\subsection{Capability-aware alternative analysis planning}
\label{subsec:workflow-alternative-planning}

A requirement can be suitable for simulation even when the analysis normally used to assess it is not supported by the available solver or tool capabilities. The Alternative Analysis Planner addresses this situation by asking whether the engineering question can still be answered through a defensible alternative analysis strategy. The capabilities supplied to the workflow are treated as authoritative: an analysis is considered available only when the required capability is explicitly provided, rather than inferred from the solver name or from general knowledge of what the software might support.

The planner first identifies the engineering quantity or behaviour that the requirement is intended to assess and determines which capabilities required by the preferred analysis are unavailable. It then considers alternative routes that preserve as much of the relevant physics as possible. These may include a supported analysis that provides an equivalent engineering measure, sequential use of multiple supported analyses, a reduced-physics representation, substitution of an equivalent load or field, external post-processing, or a conservative screening calculation. The planner is instructed to reject an alternative if the simplification removes a physical mechanism that is necessary to answer the requirement. For example, a static analysis would not by itself be an adequate substitute for a resonance-controlled requirement, because the dynamic response is central to the engineering question. Such a substitution would require additional information or assumptions that account for the missing dynamic effects.

For each admissible alternative, the planner records the required inputs, modelling assumptions, expected loss of fidelity, conditions under which the approximation is valid, and any additional validation or escalation that would be required. The purpose is therefore not to declare an approximate analysis equivalent to the unsupported preferred analysis. Instead, the planner identifies possible ways to address the original engineering requirement while making the consequences of each approximation explicit. The final decision on whether an alternative provides sufficient fidelity remains an engineering judgement. Appendix~G, Stage~5, outlines the structure of the stage's outputs.

\subsection{Human-in-the-loop review}
\label{subsec:workflow-hitl}

The workflow provides human-in-the-loop (HITL) review at each stage boundary, where an engineer can review a stage's outputs and provide feedback before they are passed downstream. Because each stage builds on the outputs of the stage before it, a scenario that misrepresents the intended use or a requirement that misstates the engineering demand would otherwise propagate into every later decision. Review is also where the judgements that the workflow deliberately leaves to the engineer are made, such as whether a value estimated from LLM knowledge is acceptable (Section~\ref{subsubsec:workflow-conditions}) or whether a proposed alternative analysis provides sufficient fidelity (Section~\ref{subsec:workflow-alternative-planning}). HITL review was disabled in the controlled experiments reported here (Section~\ref{sec:evaluation-methods}), so its benefit is not quantified in this study.

\subsection{Structured outputs, method boundaries, and traceability}
\label{subsec:workflow-traceability}
The output of the workflow is a structured simulation-preparation specification rather than a completed numerical model. The workflow does not generate a verified solver deck, construct a mesh, execute a solver, or validate the resulting numerical solution. Likewise, the constitutive stage identifies the required material parameters but does not calibrate their numerical values. These boundaries define the scope of the present work. The workflow supports the engineering decisions needed to formulate a simulation problem and is intended to augment, not replace, the engineer; numerical-model construction, execution, and validation remain outside its scope.

These outputs support two related but distinct forms of traceability. First, identifiers maintain the relationship between successive engineering decisions. Scenario identifiers link requirements to the use-case scenario from which they were derived, while requirement identifiers allow downstream classification and simulation-input records to remain associated with the requirement they address. This provides a structured lineage from the originating scenario to the later decisions made for that requirement.

Second, documentary provenance is retained where it is available. Scenario, requirement, and value-resolution outputs contain explicit source information, while the retrieval records described in Section~\ref{subsec:workflow-rag} preserve the documentary context supplied to retrieval-enabled agents (see fields \texttt{source\_nature}, \texttt{sources}, and \texttt{source\_location} in the output of Appendix~G, Stage~7). Provenance is therefore stage-specific rather than uniform across the entire workflow. The retained information makes the basis of selected decisions inspectable, but it should not be interpreted as complete end-to-end provenance or as evidence that the resulting engineering decision is correct.

%% file: Manuscript-Sections/Manuscript-Section-3.tex

\section{Evaluation methodology}
\label{sec:evaluation-methods}

The evaluation examines whether the workflow produces useful starting points for engineering simulation planning. We consider the engineering concerns it identifies, how these change across trials, and how the generated scenarios influence the requirements that follow. We also examine whether processing scenarios separately and supplying retrieved information change the outputs. Engineering quality is assessed separately, since a requirement can resemble a reference or appear repeatedly without being technically appropriate.

The analysis therefore combines three views of the outputs. Reference comparisons show which selected concepts are represented. Reviewed families describe the wider range of events and requirements generated, including those outside the references. An engineering assessment examines whether the outputs satisfy explicit quality criteria. The mathematical definitions and detailed procedures are provided in Appendix~D.

\subsection{Evaluation design and controlled generation}
\label{sec:assessment-questions-study-design}

The main study compares three LLM configurations on a manual citrus juicer and a motorised robotic gripper. Each model is evaluated in 50 trials for each assembly. A trial uses one registered version of the input, from which the model generates four lifecycle scenarios and four requirements for each scenario. Each product--model combination therefore produces 200 scenarios and 800 requirements. Requesting the same number of outputs makes the comparisons consistent and easier to interpret. Table~\ref{tab:model-settings-semantic-variability} gives the model settings.

The registered inputs include changes in wording or presentation intended to preserve the engineering meaning. These changes test whether apparently minor differences in the input lead to different engineering concerns. When models are compared on the same trial, the product information and frozen retrieval evidence are held constant, although each model generates its own scenarios and requirements. A separate retrieval experiment deliberately changes the evidence supplied during requirement generation, as described in Section~\ref{sec:upstream-variation-architectural-choices}.

\begin{table}[htbp]
    \centering
    \caption{Model settings used in the semantic comparison study.}
    \label{tab:model-settings-semantic-variability}
    \begingroup
    \small
    \setlength{\tabcolsep}{4pt}
    \begin{tabularx}{\linewidth}{@{}l>{\raggedright\arraybackslash}X>{\raggedright\arraybackslash}Xr@{}}
        \toprule
        Model & Model identifier & Inference setting & Token cap \\
        \midrule
        GPT-4o & \texttt{gpt-4o-2024-11-20} & Temperature 0 & 16{,}384 \\
        GPT-5.5 & \texttt{gpt-5.5-2026-04-23} & Reasoning effort \texttt{xhigh} & 128{,}000 \\
        GPT-5.6 Sol & N/A & Reasoning effort \texttt{xhigh} & 128{,}000 \\
        \bottomrule
    \end{tabularx}
    \endgroup
\end{table}

\subsection{Comparing engineering concepts}
\label{sec:semantic-consistency-reference-correspondence}

\subsubsection{Reference concepts and the matching rule}

Each assembly has a fixed set of four reference scenarios and sixteen reference requirements. The scenarios four lifecycle categories: normal operation (M01), foreseeable misuse (M02), accidental events (M03) and environmental exposure (M04). Four reference requirements are associated with each scenario context. These representative texts were selected from separate pilot outputs before the main evaluation. They provide common comparison points, rather than a complete list of the engineering concerns that the workflow should discover. Appendix~C lists the texts, and Appendix~D.1 describes their selection.

We compare meaning rather than exact wording: each generated scenario and requirement is embedded with \texttt{text-embedding-3-large} as a numerical vector, and cosine similarity measures how closely two embeddings resemble one another \parencite{reimers2019sbert, openai2024embeddings}. A similarity threshold determines which pairs are counted as matches. Separate thresholds are set for scenarios and requirements for each assembly, using pairs labelled by subject-matter experts (SMEs). Table~\ref{tab:locked-semantic-thresholds} reports these thresholds and the F1 scores obtained on the calibration pairs. F1 summarises how well the matching rule identifies pairs that the SMEs judged to express the same concept. The references and thresholds remain fixed during evaluation.

Matching also respects the lifecycle category. A scenario is compared only with the reference scenario of its lifecycle category, and a requirement only with the four reference requirements of its parent scenario's assigned category. This prevents a close wording match from linking a requirement to an unrelated use case. A pair counts as a match only if it satisfies both the category rule and the similarity threshold. Appendix~D.2.1 explains how  parent scenarios were assigned to lifecycle categories in the reported results.

\begin{table}[htbp]
    \centering
    \caption{Fixed similarity thresholds and F1 scores on the pilot calibration pairs. These scores describe calibration performance.}
    \label{tab:locked-semantic-thresholds}
    \begingroup
    \small
    \setlength{\tabcolsep}{4pt}
    \begin{tabularx}{\linewidth}{@{}>{\raggedright\arraybackslash}Xrrr@{}}
        \toprule
        Product and text type & Pairs & Threshold & $F_1$ \\
        \midrule
        Juicer scenario & 66 & 0.877 & 0.870 \\
        Juicer requirement & 60 & 0.875 & 0.894 \\
        Gripper scenario & 116 & 0.850 & 0.877 \\
        Gripper requirement & 120 & 0.879 & 0.939 \\
        \bottomrule
    \end{tabularx}
    \endgroup
\end{table}

For both products, two SMEs independently assessed the pairs before resolving disagreements. Inter-rater agreement was quantified for the gripper pilot, as a representative check on this labelling task: 91.38\% for scenario pairs and 99.17\% for requirement pairs, with Cohen's kappa values of 0.796 and 0.975 \parencite{cohen1960kappa}. This check concerns agreement about meaning. Calibration details and confusion matrices are provided in Appendices~D.1 and E.

\subsubsection{Coverage and off-reference outputs}

The main reference measure is \emph{one-to-one reference coverage}: how many reference concepts can be represented at the same time by separate generated requirements. We find the largest set of matches in which neither a generated requirement nor a reference is reused. The maximum is sixteen matched reference requirements per trial. Coverage is calculated for each trial and then averaged across trials; it can also be expressed as a percentage of sixteen.

This rule prevents repeated formulations of one demand from being counted as several covered concepts. For example, four requirements about essentially the same handle-deformation concern may all match one reference. They would cover one reference concept, even though all four requirements have a reference match. Conversely, four separate requirements matching four different references would cover all four concepts.

As a secondary check, we report the \emph{off-reference fraction}: the proportion of generated requirements with no match under the same rules. Its complement is \emph{entity alignment}, the proportion with at least one match. This check asks whether outputs resemble any selected reference, while one-to-one coverage asks whether different references are represented by separate outputs (Table~\ref{tab:reference-based-metrics}). Note that off-reference outputs are not automatically errors, as they may express valid concerns absent from the pilot references.

\begin{table}[htbp]
    \centering
    \caption{Main reference measure and secondary output check. Both use the same lifecycle-category restrictions and fixed similarity thresholds.}
    \label{tab:reference-based-metrics}
    \begingroup
    \small
    \begin{tabularx}{\linewidth}{@{}p{0.23\linewidth}>{\raggedright\arraybackslash}X>{\raggedright\arraybackslash}X@{}}
        \toprule
        Measure & Engineering question & Summary \\
        \midrule
        One-to-one reference coverage & How many selected concepts are represented by separate requirements? & Mean matched references per trial, out of sixteen; also reported as a percentage. \\
        Off-reference fraction & How often does a generated requirement fall outside the selected references? & Requirements with no match divided by all generated requirements. \\
        \bottomrule
    \end{tabularx}
    \endgroup
\end{table}

The requirement off-reference fraction uses the 800 records in each product–model combination and generation scope. For scenarios, we record whether each trial contains at least one off-reference scenario. This gives a yes-or-no outcome for the paired model tests. We also record whether all four scenario references are represented, assigning each generated scenario to its closest valid reference.

\subsubsection{Reviewed families and variation beyond the references}

Reference coverage alone cannot describe all the engineering concerns generated. We therefore review the outputs and group those expressing the same event or engineering demand into \emph{reviewed families}. Equivalent wording is consolidated, while different events or demands remain separate. Each record receives one primary family, and additional explicit concerns are retained as secondary tags. Requirement families remain linked to the lifecycle category of their parent scenario. The same review rules are applied to the end-to-end, isolated and architectural comparisons.

Family counts describe the range of concerns observed under this review scheme. Family membership counts show how much attention each concern receives. These summaries allow us to examine, for example, whether a configuration emphasises retained function or injury prevention.

We also group the texts automatically according to their embedding similarity. These numerical groups provide an additional check and are kept separate from the reviewed families. The clustering method, exploratory Chao1 \parencite{chao1984nonparametric} and Good--Turing \parencite{good1953populationfrequencies} estimates, and checks using alternative grouping settings are described in Appendices~D.3 and D.6. Scenario embeddings are also displayed using two-dimensional PCA, fitted separately for each product for the purpose of visualisation.

\subsection{Experiments on scenarios and workflow design}
\label{sec:upstream-variation-architectural-choices}

\subsubsection{Holding the parent scenarios fixed}

This comparison examines whether requirements still vary when their parent scenarios are held fixed. It contrasts two generation scopes. In end-to-end generation, each trial first generates scenarios and then derives requirements from them. In isolated (fixed-scenario) generation, all trials instead receive the same four frozen reference scenarios, with registered wording changes applied at the requirement stage. Both scopes request sixteen requirements and use the same reference measures and family definitions.

This comparison helps distinguish changes associated with the scenarios supplied to the requirement generator from variation that remains within requirement generation. It informs where engineer review might be useful before further planning effort is invested.

\subsubsection{Call structure and retrieved evidence}
\label{sec:juicer-factorial-design}

The juicer architectural experiment examines two choices: generating requirements separately for each scenario or jointly for all four, and supplying or omitting retrieved evidence during requirement generation. Crossing these choices produces four configurations (Table~\ref{tab:juicer-factorial-protocol}). Per-scenario generation uses four calls, one per scenario, each requesting four requirements (L1Rx); joint generation uses one call requesting all sixteen (L0Rx). All conditions use GPT-5.6 Sol at \texttt{xhigh} effort, with 50 matched trials and 800 requirements per configuration.

Within each trial, the four configurations share the same parent scenarios. The retrieval comparison therefore concerns evidence supplied during requirement generation, rather than evidence used earlier to generate those scenarios. Under RAG, each scenario's requirements receive the frozen evidence bundle for that scenario's lifecycle category (Appendix~B).

\begin{table}[htbp]
    \centering
    \caption{Juicer requirement-generation configurations. Each configuration contains fifty complete trials and 800 requirements. Call counts cover requirement generation only.}
    \label{tab:juicer-factorial-protocol}
    \begingroup
    \small
    \begin{tabularx}{\linewidth}{@{}l>{\raggedright\arraybackslash}Xlr@{}}
        \toprule
        Configuration & Call structure & Requirement-stage retrieval & Calls across 50 trials \\
        \midrule
        L1R1 & Per-scenario: four calls per trial & RAG (category bundle) & 200 \\
        L1R0 & Per-scenario: four calls per trial & No RAG & 200 \\
        L0R1 & Joint: one call per trial & RAG (category bundle) & 50 \\
        L0R0 & Joint: one call per trial & No RAG & 50 \\
        \bottomrule
    \end{tabularx}
    \endgroup
\end{table}

We compare per-scenario with joint generation, and RAG (LxR1) with no RAG (LxR0) at the requirement stage. We also ask whether adding retrieval changes the outcome differently under the two call structures; this is the interaction between the two choices. Reference-coverage differences are calculated within matched trials before being averaged. Pooled family counts and membership distributions describe the concerns observed across each configuration. Appendix~D.4 gives the reference contrasts.

A fifth configuration, combined-query RAG, keeps joint generation but forms retrieval queries from all four scenarios together. It adds 800 requirements from fifty trials. This combined-query alternative is assessed separately and is not included in the four-configuration factorial contrasts.

\subsection{Engineering quality and supplied evidence}
\label{sec:accuracy-evidence-statistical-comparison}

GPT-6-ASTRA-max assesses the outputs against an engineering rubric. We picked the most advanced model that was currently available to do this assessment. Each criterion receives a score of 0 when it is not satisfied, 1 when partly satisfied, and 2 when fully satisfied. The ratings provide a separate view of engineering quality; semantic similarity and reference coverage are not used as substitutes for this assessment.

The first assessment compares single-call generation with the agentic workflow over fifty paired trials. Scenarios are rated for plausibility, product specificity, absence of invented or unsupported content, and clarity of the use-case context. Requirements are rated for technical validity, relevance to the parent scenario, category correctness, failure-mode plausibility, priority and simulatability. Trial  scores are normalised to a 0--1 scale, also presented as percentages of the maximum score.

The second assessment covers requirements generation for the four factorial configurations and the combined-query configuration. For each criterion, it reports the percentage receiving the full score of 2 among 800 requirements. Its pooled summary combines six criteria, giving 4{,}800 requirement--criterion ratings per configuration. The two studies are interpreted separately (Appendix~D.5).

\emph{Simulatability} asks whether a qualitative requirement can be translated into an analysis output or acceptance check. For example, a handle-stiffness requirement could be connected to a displacement response. The criterion does not require every numerical load or material value to be known at this stage. It is also separate from whether an available solver supports the analysis. A partial rating therefore does not, by itself, identify a need for the Alternative Analysis Planner.

The automated assessor is checked against blinded SME ratings for 53 requirements on five of the six requirement criteria (all except priority; Table~D2). We report exact agreement, agreement within one score category, and the size and direction of scoring differences. Rating distributions are reported so that frequent partial-versus-full disagreements are not hidden by high within-one-category agreement. This check describes agreement with the available SME judgements, with Table~D2 providing the results.

The retrieval audit separately inspects the passages supplied to the workflow, including their similarity scores, sources and subject scope (Appendix~B). It establishes what information was available during generation. 

\subsection{Statistical analysis and sensitivity checks}
\label{subsec:evaluation-statistics}

Statistical comparisons are made separately for each product and compare outcomes from the same trial. For scenarios, the tests ask whether models differ in how often a trial contains an off-reference scenario. We use Cochran's $Q$ and exact two-sided McNemar tests, with Holm adjustment for the three model-pair comparisons within each product \parencite{cochran1950matched, mcnemar1947sampling, holm1979sequential}.

For reference coverage, 95\% confidence intervals describe uncertainty in the mean across trials. They are estimated by repeatedly resampling whole matched trials, keeping each trial's generated records together. The separate assessor comparison retains its stored bootstrap intervals and paired Wilcoxon signed-rank results \parencite{wilcoxon1945ranking}. Pooled reviewed-family counts are reported descriptively.

We also check whether the juicer factorial study conclusions change when the same outputs are compared with three alternative sets of sixteen reference requirements, keeping the similarity threshold fixed. This tests dependence on the selected references. Appendix~D.6 gives the detailed tests and resampling settings, reference construction, and automatic-clustering sensitivity checks. Limits of the assessor uncertainty estimates are discussed in Section~\ref{sec:discussion-5-4}.

%% file: Manuscript-Sections/Manuscript-Section-4.tex
\section{Analysis Results}\label{sec:4}

We evaluated the workflow as a source of reviewable engineering-planning records, whether it captures relevant concerns, how those concerns vary with the inputs and execution configuration, and where engineering judgement remains necessary. Four findings emerge:
\begin{itemize}
    \item scenario generation retains repeated lifecycle themes, but the consistency with which it recalls the reference scenarios depends on the product;
    \item given the same scenarios, all three models generated fewer requirement families but covered more of the reference requirements. GPT-4o showed the largest gain on the gripper, showing how its end-to-end score can understate its coverage when the event is already specified;
    \item call structure and retrieval alter the emphasis of the available events for downstream planning; and
    \item finally, a separate assessor study rates workflow outputs more highly than single-call outputs.
\end{itemize}
The requirement evaluation also identifies a recurring gap: specifying what analysis is needed and how its results would demonstrate that a qualitative requirement has been met. The workflow is implemented as a prototype Autodesk Fusion add-in that synchronises the assembly from the open design and presents the workflow outputs to the engineer (Appendix~F). The controlled experiments below use serialised assembly graphs and fixed product summaries rather than the live add-in. The following subsections connect these findings to the workflow, using the numerical results as supporting evidence when appropriate.

\subsection{Recurring engineering concerns overlap with product-dependent scenario variation}\label{sec:4-1}

\begin{figure}[H]
\centering
\includegraphics[width=\linewidth,height=0.64\textheight,keepaspectratio]{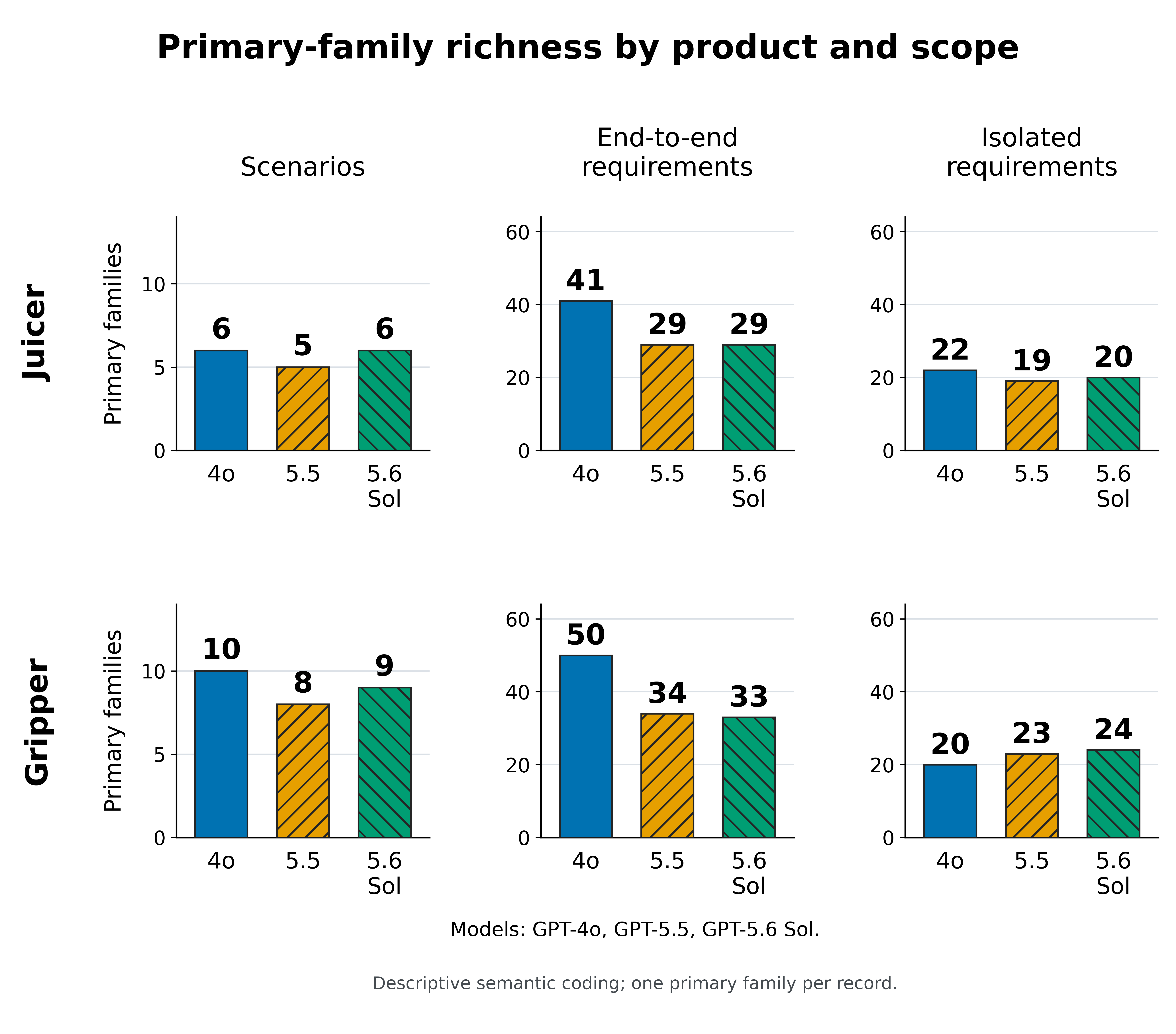}
\caption{Reviewed-family counts by product, model and generation scope. Each scenario bar uses 200 records from 50 trials; each requirement bar uses 800 records. Scenario bars count model-specific subsets of the eight pooled juicer and fifteen pooled gripper families in Figs.~\ref{fig:Fig4} and \ref{fig:Fig5}.}
\label{fig:Fig3}
\end{figure}

\begin{figure}[H]
\centering
\includegraphics[width=\linewidth,height=0.64\textheight,keepaspectratio]{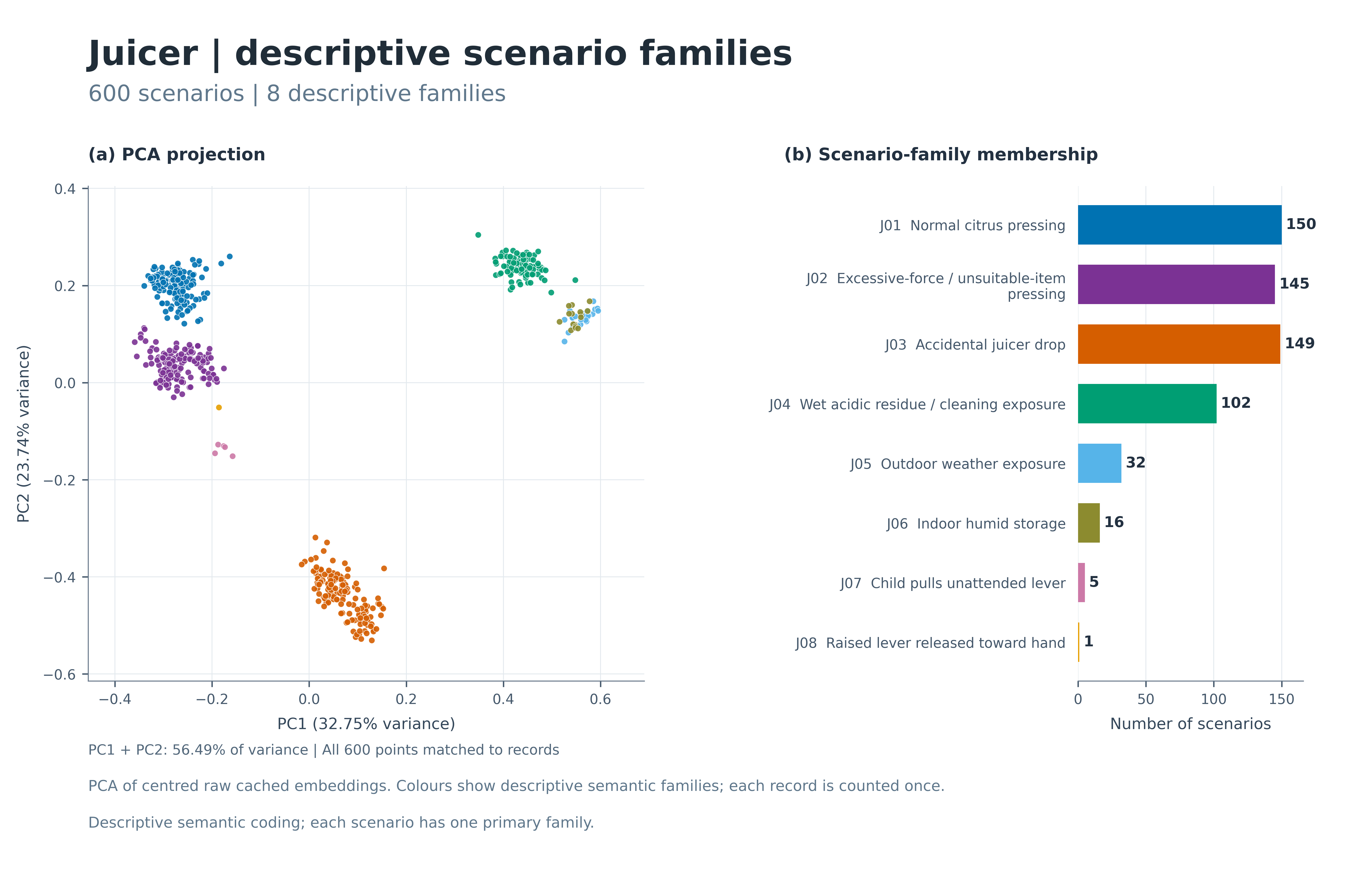}
\caption{Reviewed families for 600 juicer scenario records, pooled across three models (200 per model). (a) The first two principal components of centred raw cached embeddings explain 56.49\% of total variance. (b) Record counts within eight reviewed scenario families, the union of the model-specific inventories in Fig.~\ref{fig:Fig3}. All points are linked to source records.}
\label{fig:Fig4}
\end{figure}

\begin{figure}[H]
\centering
\includegraphics[width=\linewidth,height=0.64\textheight,keepaspectratio]{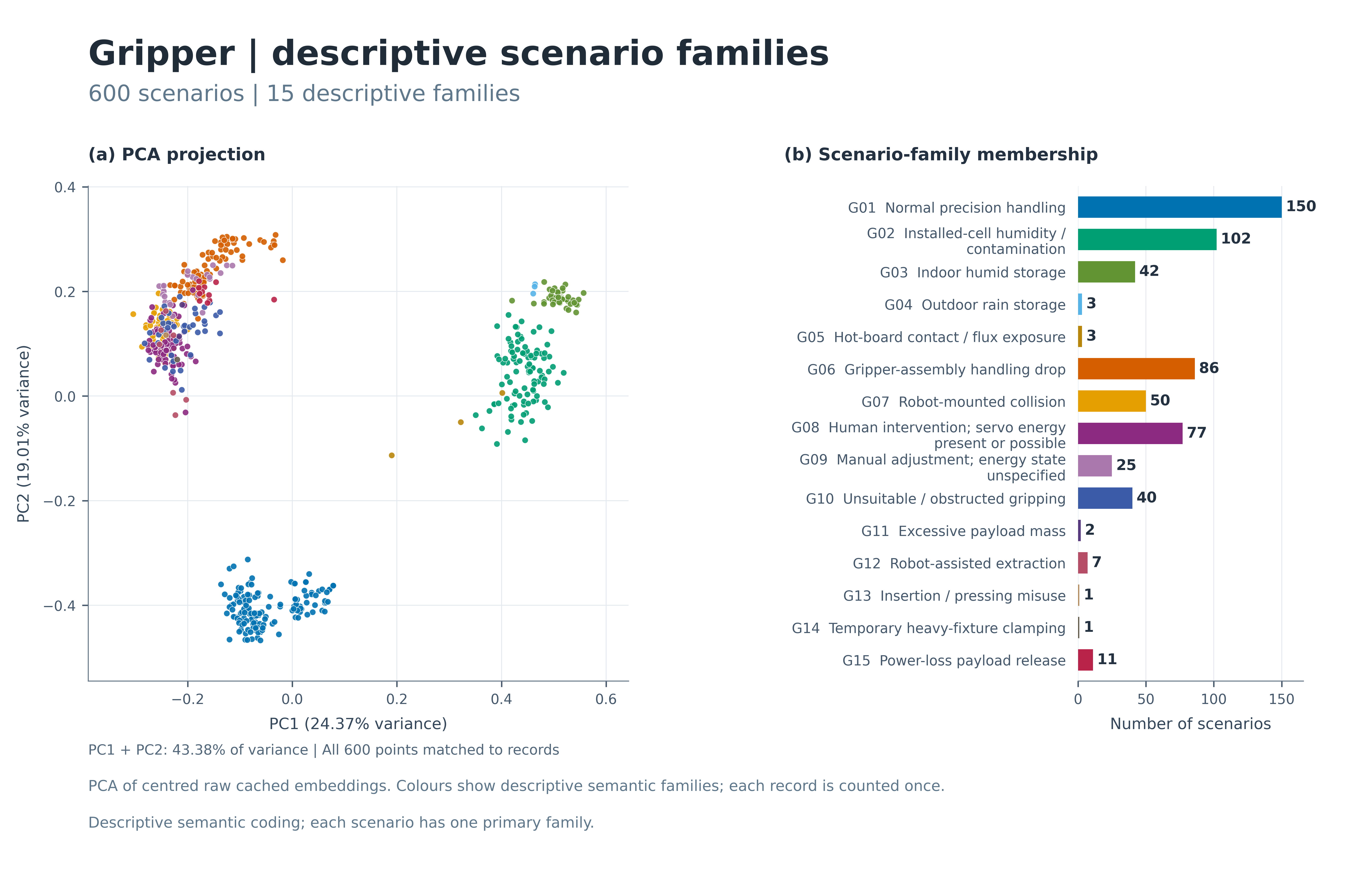}
\caption{Reviewed families for 600 gripper scenario records, pooled across three models (200 per model). (a) The first two principal components explain 43.38\% of total variance. (b) Record counts within fifteen reviewed scenario families, the union of the model-specific inventories in Fig.~\ref{fig:Fig3}. All points are linked to source records. The three resolved primary assignments give G08 = 77 and G10 = 40, with no unassigned record.}
\label{fig:Fig5}
\end{figure}

The first question was whether changes in input wording alter only the expression of a scenario or also the event that the workflow asks an engineer to assess. The generated records repeatedly returned recognizable product-specific events, but the event inventories extended beyond one representative scenario per requested lifecycle category (pooled reviewed inventories: eight juicer and fifteen gripper families from 600 scenarios per product; Figs.~\ref{fig:Fig3}--\ref{fig:Fig5}). These families cluster outputs based on contextual similarity and are related to the preselected lifecycle categories.

Reference consistency was assessed separately from the number of observed families by examining how often a trial contained at least one scenario outside the selected reference concepts. For the juicer, these off-reference trials occurred much less frequently with GPT-5.5 and GPT-5.6 Sol than with GPT-4o (8\% and 4\%, respectively, versus 98\%). Both comparisons with GPT-4o were statistically significant, however, no statistically significant difference was detected between GPT-5.5 and GPT-5.6 Sol .
For the gripper, the differences extended to all three model pairs. GPT-5.5 produced fewer off-reference trials than GPT-5.6 Sol (42\% versus 84\%). Both models also produced fewer off-reference trials than GPT-4o, whose rate was 98\%. All reported p-values account for the three pairwise model comparisons within each product using the Holm correction. For every product and model, trials without an off-reference scenario also represented all four references (Tables A1-A2).
These findings support assessing reference consistency separately for each product: the juicer comparison did not distinguish GPT-5.5 from GPT-5.6 Sol statistically, whereas the gripper comparison favoured GPT-5.5 on this measure.

Assessing the family content makes the practical difference clearer; juicer normal-use, misuse and accident scenarios repeatedly concerned pressing, excessive or unsuitable pressing, and accidental drops, while environmental scenarios distinguished wet residue or cleaning from outdoor exposure and humid storage (150, 145 and 149 pressing/misuse/drop records; 102, 32 and 16 in the three environmental families; Fig.~\ref{fig:Fig4}). These environmental formulations imply different questions about interfaces, degradation and continued operation even when all are labelled environmental exposure. The scenario review gate (Section~\ref{subsec:workflow-hitl}) is the point at which an engineer can decide which exposure represents the intended product use.

The gripper introduced a different set of distinctions: intervention with servo energy present or possible, a handling drop, and a robot-mounted collision describe different load paths and human interactions (77, 86 and 50 records, respectively; Fig.~\ref{fig:Fig5}). Preserving that event identity before requirements are elaborated is important because a handling accident and an installed-cell collision should not be treated as interchangeable analysis contexts. The PCA views help locate the reviewed records; proximity in those plots indicates only semantic similarity, not that two events require the same engineering assessment.

The generated scenarios for the gripper covered a broader range of planning contexts than those of the juicer (15 versus 8 reviewed scenario families; Figs.~\ref{fig:Fig4}--\ref{fig:Fig5}). Powered intervention, handling drops and robot-mounted collisions introduce different assumptions about installation, loading and human interaction, whereas the juicer scenarios were concentrated more strongly around pressing and its associated misuse and accidental events. A plausible explanation is that the gripper admits a wider range of application contexts.

\subsection{Fixing parent scenarios narrows requirement variation and improves reference correspondence}\label{sec:4-2}

We next examined whether downstream requirement variation remained when the event descriptions were held fixed. It did, but the observed requirement inventories became smaller in every product--model combination (reviewed-family reductions of 27.27--60.00\%; 800 requirements per combination; Fig.~\ref{fig:Fig3}). The contraction was most pronounced for GPT-4o on the gripper (50 end-to-end versus 20 isolated families). This identifies scenario formation and generation as a practical control point: review the event and its failure mechanism before investing effort in a more detailed requirement set.

The automatic cluster assignments tell a compatible story about infrequent outputs. End-to-end generation retained a larger estimated tail of unobserved automatic classes than isolated generation (Chao1 estimated additional classes: approximately 15--61 versus 0--8, for end-to-end and isolated generation, respectively; end-to-end Good--Turing unseen mass: 2.60--6.40\%; Table~\ref{tab:Table6} and Appendix~A.2). Repeated generation may therefore continue to produce uncommon output demands under this grouping rule.

The cross-product comparison also indicates a larger tail of infrequently generated requirement classes for the gripper under end-to-end generation. For every model, its estimated additional automatic classes and unseen probability mass exceeded those of the juicer (Chao1 additional classes: 41.63--60.71 versus 15.00--35.77; Good--Turing unseen mass: approximately 4.60--6.40\% versus 2.60--3.90\%; Table~\ref{tab:Table6}; Appendix~A.2).

\begingroup
\small
\setlength{\tabcolsep}{3pt}
\setlength{\LTcapwidth}{\textwidth}
\renewcommand{\arraystretch}{1.15}
\begin{longtable}[]{@{}>{\raggedright\arraybackslash}p{(\columnwidth - 10\tabcolsep) * \real{0.1030}}>{\raggedright\arraybackslash}p{(\columnwidth - 10\tabcolsep) * \real{0.1163}}>{\raggedright\arraybackslash}p{(\columnwidth - 10\tabcolsep) * \real{0.1681}}>{\raggedright\arraybackslash}p{(\columnwidth - 10\tabcolsep) * \real{0.1972}}>{\raggedright\arraybackslash}p{(\columnwidth - 10\tabcolsep) * \real{0.1868}}>{\raggedright\arraybackslash}p{(\columnwidth - 10\tabcolsep) * \real{0.2286}}@{}}
\caption{Observed automatic HAC clusters and exploratory sampling estimates for requirement generation. Each row summarises 800 requirement records.}\label{tab:Table6}\\
\toprule\noalign{}
\begin{minipage}[b]{\linewidth}\raggedright
Product
\end{minipage} & \begin{minipage}[b]{\linewidth}\raggedright
Model
\end{minipage} & \begin{minipage}[b]{\linewidth}\raggedright
Generation scope
\end{minipage} & \begin{minipage}[b]{\linewidth}\raggedright
Observed HAC clusters
\end{minipage} & \begin{minipage}[b]{\linewidth}\raggedright
Chao1 estimated total
\end{minipage} & \begin{minipage}[b]{\linewidth}\raggedright
Estimated additional classes\textsuperscript{1}
\end{minipage} \\
\midrule\noalign{}
\endhead
\bottomrule\noalign{}
\endlastfoot
Juicer & GPT-4o & End-to-end & 84 & 119.77 & 35.77 \\
Juicer & GPT-4o & Isolated & 30 & 30.00 & 0.00 \\
Juicer & GPT-5.5 & End-to-end & 73 & 88.00 & 15.00 \\
Juicer & GPT-5.5 & Isolated & 27 & 34.50 & 7.50 \\
Juicer & GPT-5.6-Sol & End-to-end & 80 & 105.00 & 25.00 \\
Juicer & GPT-5.6-Sol & Isolated & 23 & 26.00 & 3.00 \\
Gripper & GPT-4o & End-to-end & 129 & 189.71 & 60.71 \\
Gripper & GPT-4o & Isolated & 32 & 32.60 & 0.60 \\
Gripper & GPT-5.5 & End-to-end & 95 & 136.63 & 41.63 \\
Gripper & GPT-5.5 & Isolated & 27 & 28.00 & 1.00 \\
Gripper & GPT-5.6-Sol & End-to-end & 90 & 144.08 & 54.08 \\
Gripper & GPT-5.6-Sol & Isolated & 31 & 32.50 & 1.50 \\
\end{longtable}
\endgroup

\textsuperscript{1} Estimated additional classes = Chao1 estimated total $-$ observed HAC clusters. Fractional values are statistical estimates.

The gripper showed most clearly how model choice depends on the task (Table~\ref{tab:Table7}; Fig.~\ref{fig:Fig7}c,d). When GPT-4o generated both the scenarios and their requirements, it covered an average of only 1.42 of the 16 reference requirements per trial. Given the same four scenarios as the other models, it covered 9.04. GPT-5.5 and GPT-5.6 Sol still covered more (11.16 and 11.02, respectively), but GPT-4o's gap to the leading model narrowed from 6.42 to 2.12 references per trial. On the juicer, GPT-4o also gained coverage (6.80 to 10.70), and all three models finished within 0.70 references of one another.

The distinction is important: the end-to-end result reflects both the event a model chooses and the requirements it drafts for that event. For a gripper, an accidental drop during handling and a collision while mounted on a robot raise different engineering questions. A model can describe a useful requirement for one event without matching a reference derived from the other. The reference requirements came from separate pilot runs using the same fixed scenarios (Appendix~D.1). The higher coverage therefore shows how well the models recovered the selected concerns once the events were specified.

\begin{table}[htbp]
\centering
\caption{Reference coverage and off-reference requirements.
Mean one-to-one coverage is the number of reference requirements
represented by separate generated requirements per trial, out of
sixteen, averaged across fifty trials. The off-reference percentage
is the proportion of the 800 generated requirements in each row
without a match to any compatible reference.}
\label{tab:Table7}

\begingroup
\small
\setlength{\tabcolsep}{3pt}
\renewcommand{\arraystretch}{1.15}

\begin{tabularx}{\linewidth}{
    @{}lll
    >{\raggedleft\arraybackslash}X
    >{\raggedleft\arraybackslash}X@{}
}
\toprule
\textbf{Product} &
\textbf{Generation scope} &
\textbf{Model} &
\shortstack[r]{\textbf{Mean one-to-one}\\
               \textbf{coverage (out of 16)}} &
\shortstack[r]{\textbf{Off-reference}\\
               \textbf{requirements (\%)}} \\
\midrule

Juicer & End-to-end & GPT-4o      &  6.80 & 57.38 \\
Juicer & End-to-end & GPT-5.5     &  9.12 & 43.00 \\
Juicer & End-to-end & GPT-5.6 Sol &  7.06 & 55.50 \\

\addlinespace
Juicer & Isolated & GPT-4o      & 10.70 & 32.75 \\
Juicer & Isolated & GPT-5.5     & 11.08 & 30.50 \\
Juicer & Isolated & GPT-5.6 Sol & 11.40 & 25.88 \\

\addlinespace
Gripper & End-to-end & GPT-4o      & 1.42 & 91.13 \\
Gripper & End-to-end & GPT-5.5     & 7.84 & 50.50 \\
Gripper & End-to-end & GPT-5.6 Sol & 7.62 & 51.63 \\

\addlinespace
Gripper & Isolated & GPT-4o      &  9.04 & 41.75 \\
Gripper & Isolated & GPT-5.5     & 11.16 & 27.88 \\
Gripper & Isolated & GPT-5.6 Sol & 11.02 & 30.50 \\

\bottomrule
\end{tabularx}

\par\smallskip
\begin{minipage}{\linewidth}
\footnotesize
End-to-end generation uses generated parent scenarios; isolated
generation uses fixed reference scenarios. Off-reference requirements
may express valid concerns absent from the selected reference inventory.
\end{minipage}

\endgroup
\end{table}

The complementary coverage measures defined in Appendix~D.2.2 (Table~D1) show small differences that indicate the summaries usually agree, with limited opportunities for reassignment (isolated gripper GPT-4o: nearest-medoid occupancy 8.96 versus one-to-one coverage 9.04). Entity alignment asks whether a requirement resembles at least one reference; one-to-one reference coverage asks whether different requirements can represent different reference concepts simultaneously. Threshold-graph reach can identify several potential correspondences from one broad requirement, while nearest-medoid occupancy retains only its closest admissible assignment.

The model with the highest reference alignment did not always produce the smallest requirement-family inventory. Matching the selected reference concepts and generating a consistent set of engineering concerns are therefore different assessment questions. Model selection should consider the purpose of each workflow stage, with engineering quality assessed separately (Section~\ref{sec:4-4}).

\begin{figure}[H]
\centering
\includegraphics[width=\linewidth,height=0.64\textheight,keepaspectratio]{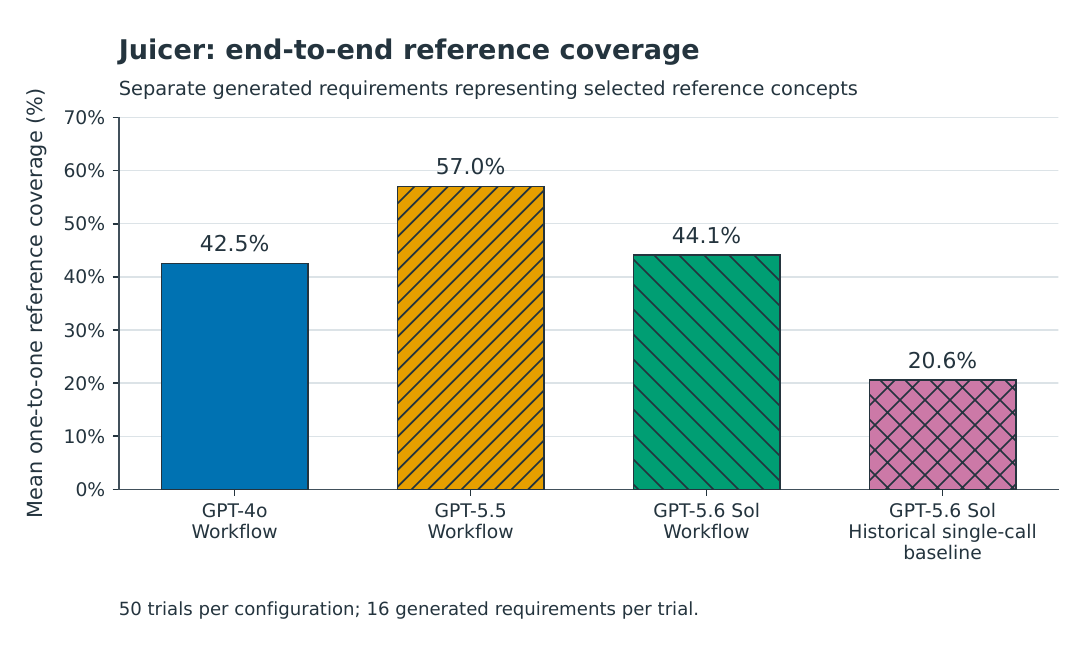}
\caption{End-to-end juicer reference measures. One-to-one coverage uses 16 references per trial.}
\label{fig:Fig6}
\end{figure}

\begin{figure}[H]
\centering
\includegraphics[width=\linewidth,height=0.64\textheight,keepaspectratio]{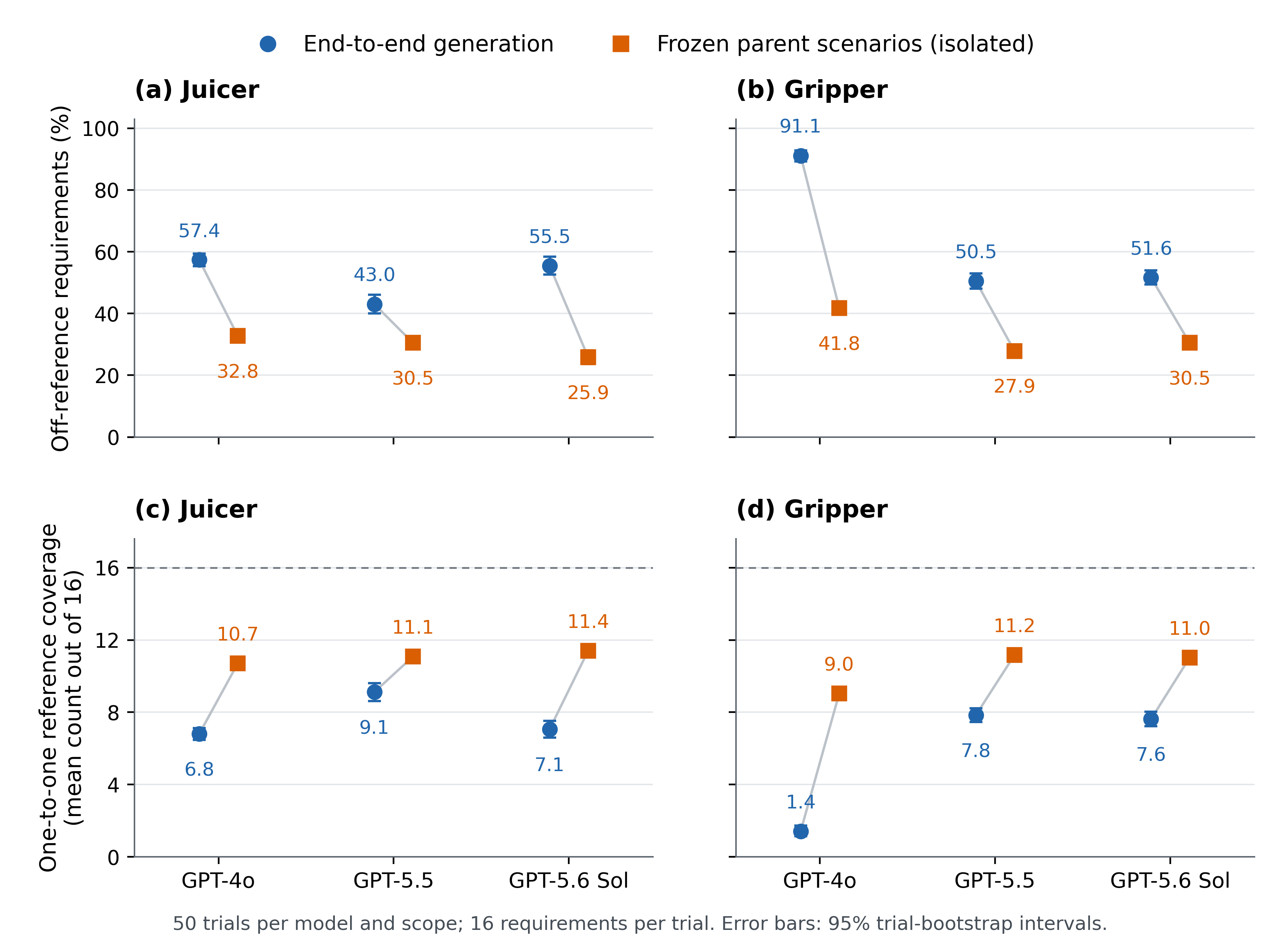}
\caption{Frozen-reference outcomes for end-to-end and isolated requirement generation. (a, b) Off-reference fractions: requirements without a connection meeting the threshold to a compatible reference. (c, d) Maximum admissible one-to-one pairs, out of sixteen references per trial. Dashed lines show the maximum reference coverage of sixteen. Requirement thresholds are 0.875 for the juicer and 0.879 for the gripper. Isolated generation fixes the parent scenarios; end-to-end generation uses generated scenarios.}
\label{fig:Fig7}
\end{figure}

\begin{figure}[H]
\centering
\includegraphics[width=\linewidth,height=0.64\textheight,keepaspectratio]{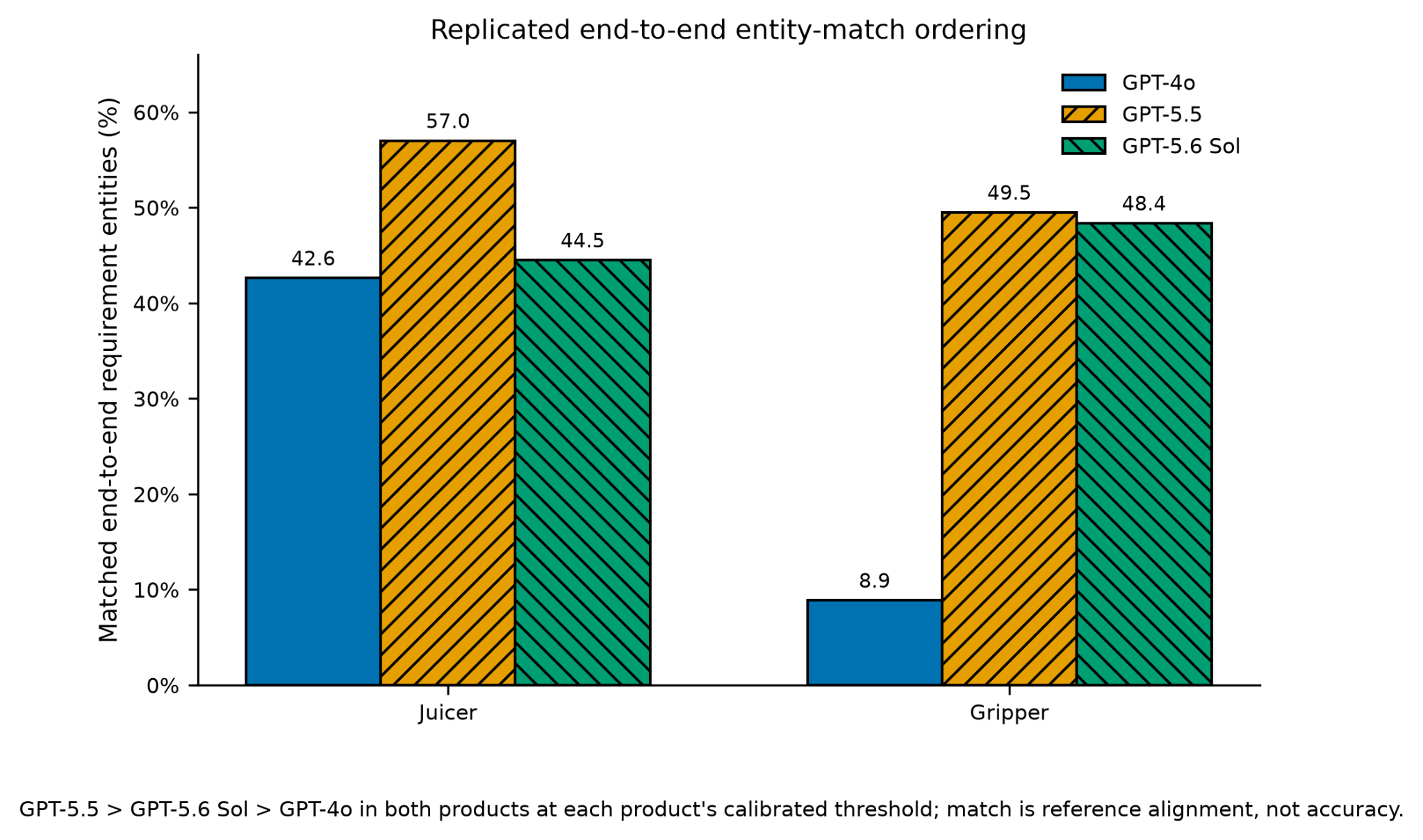}
\caption{End-to-end requirement alignment by product, using 800 requirements per model and separately calibrated thresholds. The common ranking describes these two products and this reference metric; it does not rank engineering accuracy.}
\label{fig:Fig8}
\end{figure}

\begin{figure}[H]
\centering
\includegraphics[width=\linewidth,height=0.64\textheight,keepaspectratio]{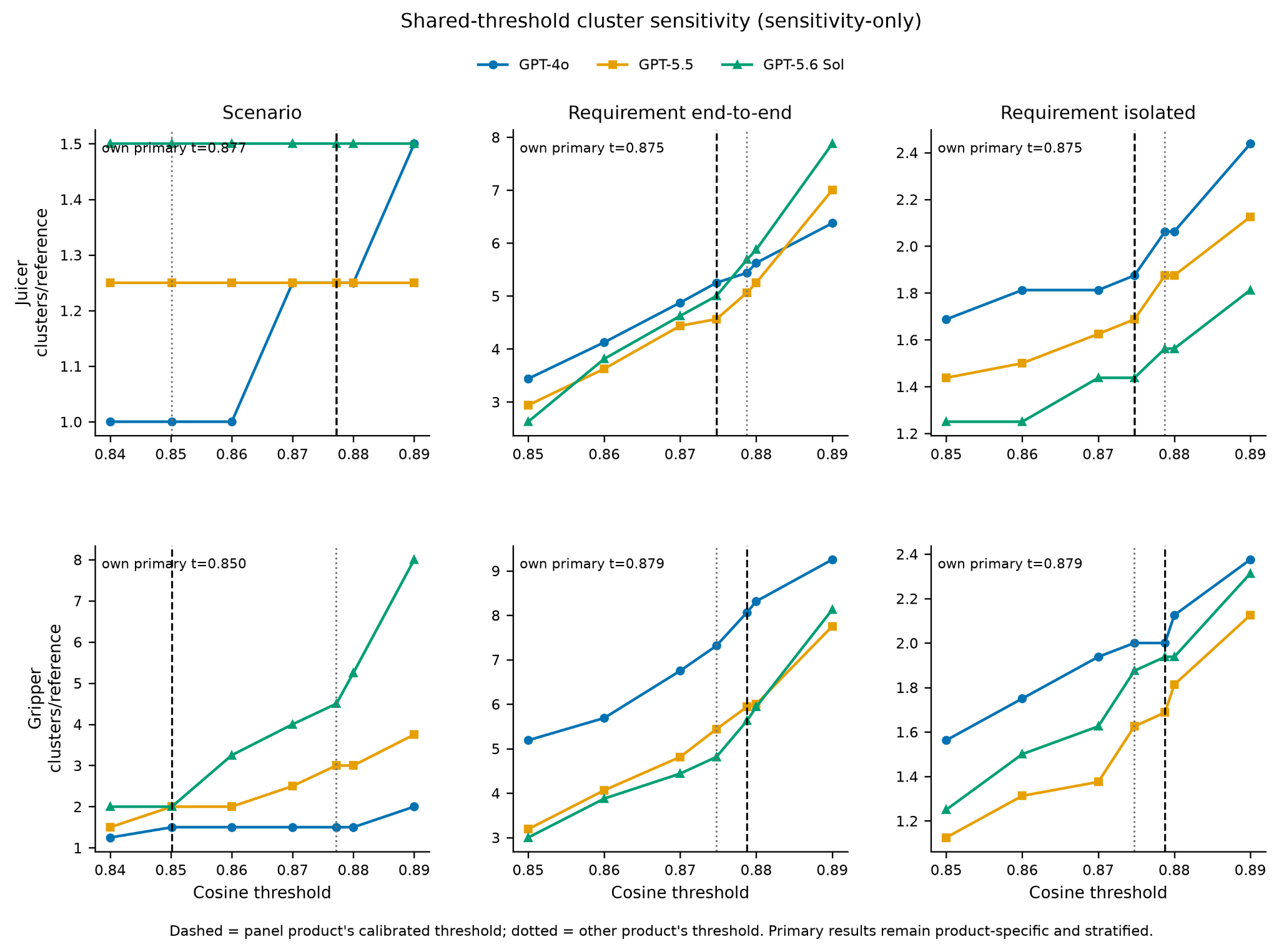}
\caption{Automatic-clustering threshold sensitivity by product and workflow stage. Curves report cluster count relative to reference count, $K/K_{\mathrm{ref}}$; Fig.~A2 instead uses $(K - K_{\mathrm{ref}})/K_{\mathrm{ref}}$. Dashed lines mark each product's calibrated threshold and dotted lines the other product's threshold.}
\label{fig:Fig9}
\end{figure}

The interpretation must also survive changes in numerical grouping. Automatic juicer cluster counts and some model orderings changed markedly with the threshold (48--61 average-linkage clusters at a threshold value of 0.855, versus 106--149 at a threshold value of 0.895, across the three workflow models; Fig.~\ref{fig:Fig9}). Linkage choice produced further differences (Appendix~A.2; Fig.~A1). Thus, a cluster count is sensitive to the similarity geometry and grouping rule. Reviewed families provide an interpretable description of the events and demands, while reference correspondence and engineering ratings answer separate questions.

\subsection{Architecture and retrieval redistribute engineering attention}\label{sec:4-3}

The matched juicer experiment asked what the individual and combined contributions are of processing each scenario separately and of supplying retrieved evidence. For that purpose, four configurations were selected, with fifty paired trials and sixteen requirements per trial, all using GPT-5.6-Sol at xhigh (see Table~\ref{tab:juicer-factorial-protocol} in Section~\ref{sec:juicer-factorial-design}). The clearest result was a change in which concerns were emphasised, not a uniform advantage across measures. L1Rx configurations retained a somewhat broader pooled reviewed-family inventory than L0Rx generations (29 and 30 families versus 26 and 27; Table~\ref{tab:Table8}). The lifecycle distributions show why that modest count difference is of importance and why it is insufficient to select an architecture on its own.

\begin{figure}[H]
\centering
\includegraphics[width=\linewidth,height=0.64\textheight,keepaspectratio]{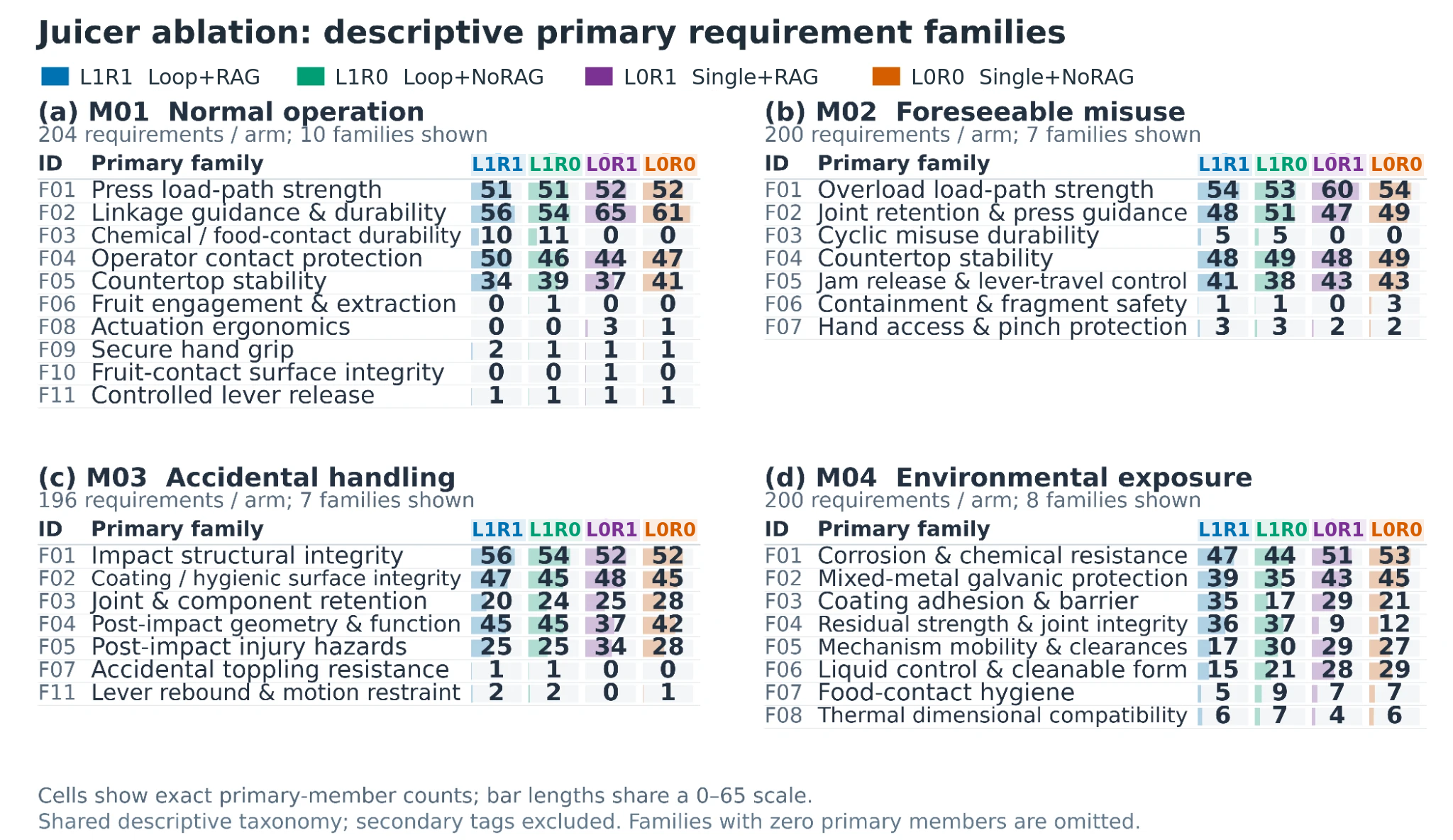}
\caption{Juicer requirement-family membership in the four-configuration ablation. Panels (a)--(d) represent lifecycle categories M01--M04. Rows count requirements assigned to each reviewed family in each configuration, with a common 0--65 bar scale: A, per-scenario with RAG; B, per-scenario without RAG; C1, joint with RAG; D, joint without RAG. In the figure legend, ``Loop'' denotes per-scenario calls and ``Single'' the joint call, not the single-call comparison of Section~\ref{sec:4-4}. Each configuration contains 204, 200, 196 and 200 requirements in M01--M04, respectively: 800 overall, generated at xhigh effort.}
\label{fig:Fig10}
\end{figure}

During normal operation, the central press load-path concern remained nearly invariant, but L1Rx generations preserved mentions on chemical/food-contact durability that were absent from the L0Rx assignments (10 and 11 assignments in the L1R1/0 configurations, versus zero in both L0Rx configurations; Fig.~\ref{fig:Fig10}a). For planning, this changes whether continued exposure of product-contact materials is mentioned alongside mechanical performance. 

Foreseeable misuse was dominated by similar acute concerns across configurations, but L1Rx generations also retained a small repeated-misuse durability component (overload strength, joint retention, stability and jam release: 95.50--99.00\% of assignments; cyclic-misuse durability: five assignments in each L1Rx configuration and none in either L0Rx configuration; Fig.~\ref{fig:Fig10}b). This shifts the review question from only surviving an exceptional overload toward also considering cumulative damage from repeated misuse.

Accidental handling exposed a different trade-off. L1Rx generations foregrounded post-impact geometry and retained function, while L0Rx generations gave more attention to component retention and injury hazards (Fig.~\ref{fig:Fig10}c). These lead to different downstream checks: whether the product still works, and whether damaged components remain contained. There was no shift in the function and injury counts in L1R1, but shifted their balance in L0R1 (five fewer function assignments and six more injury-hazard assignments). There is therefore no basis for interpreting retrieval as uniformly increasing impact-related coverage.

Environmental exposure gives the clearest example of equal breadth concealing different emphasis. Every configuration occupied the same eight families, yet L1Rx generations gave emphasis to the structural consequences of degradation much more often than L0Rx generations (residual strength and joint integrity: 18.25\% versus 5.25\% of assignments; Fig.~\ref{fig:Fig10}d). L0Rx generations instead emphasised corrosion/galvanic protection, mobility and liquid management. Retrieval increased coating/barrier assignments in both structures but changed mobility assignments in opposite directions (coating/barrier: +18 L1Rx and +8 joint; mobility: $-$13 and +2). These descriptive shifts change the balance between degradation mechanisms, protection and retained function that an engineer would inspect when choosing analyses.

Together, the four lifecycle categories show an allocation trade-off within a finite output budget: more requirements devoted to one concern leave fewer for others. Architecture should therefore be assessed against the engineering questions that must be preserved, rather than the number of families alone.

\begingroup
\small
\setlength{\tabcolsep}{3pt}
\setlength{\LTcapwidth}{\textwidth}
\renewcommand{\arraystretch}{1.15}
\begin{longtable}[]{@{}>{\raggedright\arraybackslash}p{(\columnwidth - 8\tabcolsep) * \real{0.1692}}>{\raggedright\arraybackslash}p{(\columnwidth - 8\tabcolsep) * \real{0.1846}}>{\raggedright\arraybackslash}p{(\columnwidth - 8\tabcolsep) * \real{0.2000}}>{\raggedright\arraybackslash}p{(\columnwidth - 8\tabcolsep) * \real{0.2231}}>{\raggedright\arraybackslash}p{(\columnwidth - 8\tabcolsep) * \real{0.2231}}@{}}
\caption{Juicer factorial outcomes by configuration. Reviewed families: distinct families across all 800 requirements. Entity alignment: share of the 800 requirements matching at least one reference. One-to-one coverage: matched references out of sixteen, averaged over fifty trials. Full-score ratings: share of the 4,800 rubric ratings (six criteria × 800 requirements) that scored 2. Table D3 gives each criterion and the combined-query configuration.}\label{tab:Table8}\\
\toprule\noalign{}
\begin{minipage}[b]{\linewidth}\raggedright
\textbf{Configuration}
\end{minipage} & \begin{minipage}[b]{\linewidth}\raggedright
\textbf{Reviewed families}
\end{minipage} & \begin{minipage}[b]{\linewidth}\raggedright
\textbf{Entity alignment}
\end{minipage} & \begin{minipage}[b]{\linewidth}\raggedright
\textbf{One-to-one coverage}
\end{minipage} & \begin{minipage}[b]{\linewidth}\raggedright
\textbf{Requirement full-score ratings}
\end{minipage} \\
\midrule\noalign{}
\endhead
\bottomrule\noalign{}
\endlastfoot
L1R1 & 29 & 44.50\% & 44.13\% & 89.83\% \\
L1R0 & 30 & 48.38\% & 48.25\% & 90.56\% \\
L0R1 & 26 & 48.13\% & 48.00\% & 90.10\% \\
L0R0 & 27 & 49.00\% & 49.00\% & 89.54\% \\
\end{longtable}
\endgroup

\begin{figure}[H]
\centering
\includegraphics[width=\linewidth,height=0.64\textheight,keepaspectratio]{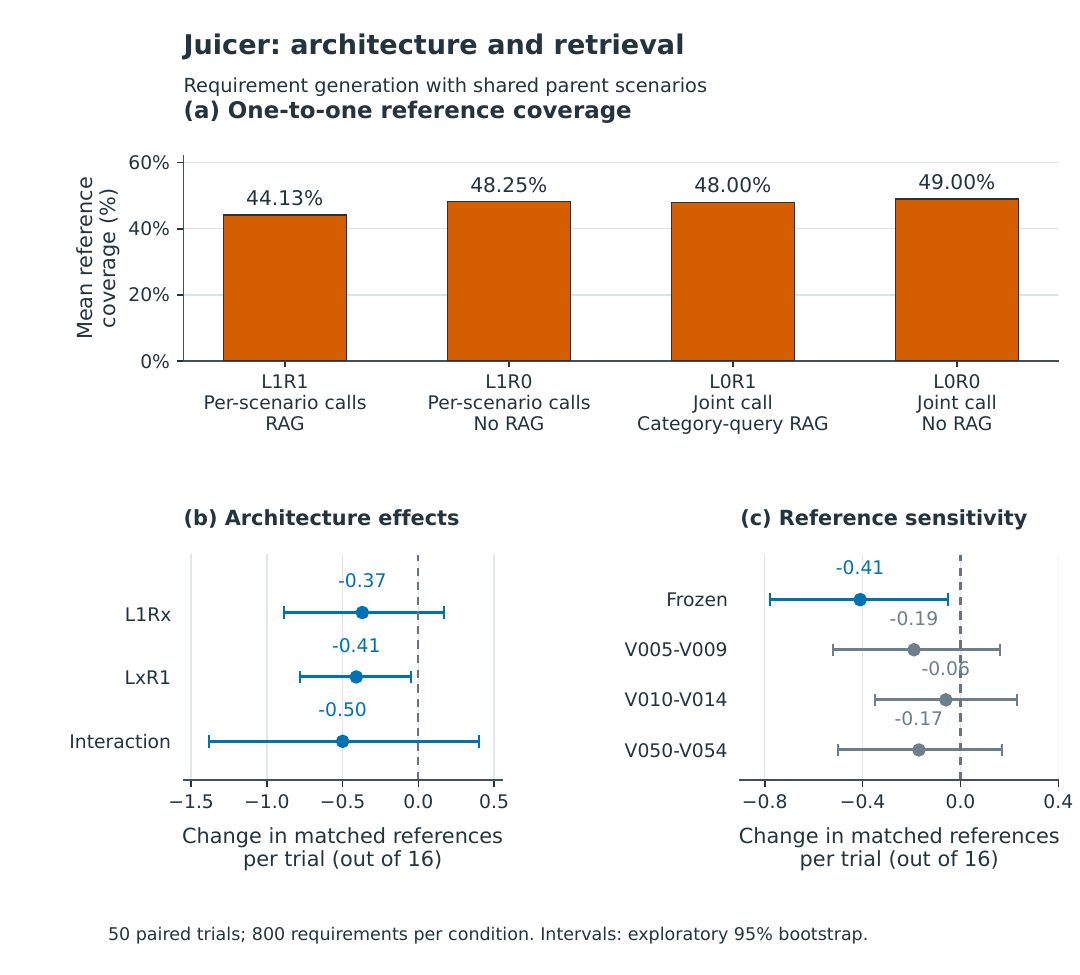}
\caption{Juicer factorial reference results across fifty paired trials. (a) One-to-one coverage for each configuration, with sixteen generated requirements and sixteen references per trial. (b) Call-structure, RAG and interaction effects on one-to-one matched-reference counts; the figure labels the call-structure effect ``L1Rx'' and RAG effects ``LxR1''. (c) The RAG effect under frozen and alternative reference inventories. Error bars are empirical 95\% intervals from 10{,}000 paired-block bootstrap draws. The threshold is fixed at 0.875. These correspondence measures are separate from engineering accuracy.}
\label{fig:Fig11}
\end{figure}

Reference matching does not resolve that trade-off. Neither the L1Rx nor interaction interval excluded zero, while RAG produced a small negative contrast against the frozen inventory ($-$0.41 matched references per trial, out of sixteen; 95\% interval $-$0.78 to $-$0.05; unadjusted sign-flip p = 0.038; Fig.~\ref{fig:Fig11}). That contrast was not robust to the comparison inventory: every interval from the three alternative reference sets included zero. It identifies sensitivity in correspondence with selected pilot concepts, rather than demonstrated deterioration in engineering quality. The configuration summaries and detailed sensitivity results remain in Table~\ref{tab:Table8} and Appendix~A.2.

The retrieval audit establishes what evidence was supplied, rather than whether every generated claim was supported. The median retrieved similarity lay within the medium-similarity band (0.487 for both products; 217 juicer and 212 gripper chunks; maxima 0.696 and 0.620). At the scenario stage, a separate audit of the candidate passages returned by the retrieval queries found that 37 of 50 juicer and 31 of 50 gripper candidates fell within the enabled similarity bands; these counts describe retrieval events, not generation trials. 

\subsection{Assessor ratings support technical plausibility and expose an analysis-planning gap}\label{sec:4-4}

Semantic breadth and reference correspondence do not establish engineering correctness, so we examined the outputs using a separate engineering rubric. The evidence comes from two distinct comparisons: a paired study comparing the agentic framework outputs and equivalent single-call outputs, and the requirement-stage factorial (per-scenario versus joint calls, with and without retrieval) with its supplementary combined-query configuration (retrieval queries generated from combined information rather than per-scenario information relevance). Their score summaries answer different questions and should not be pooled into one architectural effect.

The SME cross-check also shows that the automated assessor supports some judgements more strongly than others. Agreement was highest for failure-mode plausibility and lowest for simulatability (exact agreement 90.57\% and 58.49\%, respectively; 53 requirements, five criteria; Table D2). Within-one-category agreement, given adjacent scores, was high but permits a partial-versus-full discrepancy (96.23--100.00\%). Disagreement was directional, and the assessor assigned no score 0 on any agreement criterion although the SME did on several.

\begin{figure}[H]
\centering
\includegraphics[width=\linewidth,height=0.64\textheight,keepaspectratio]{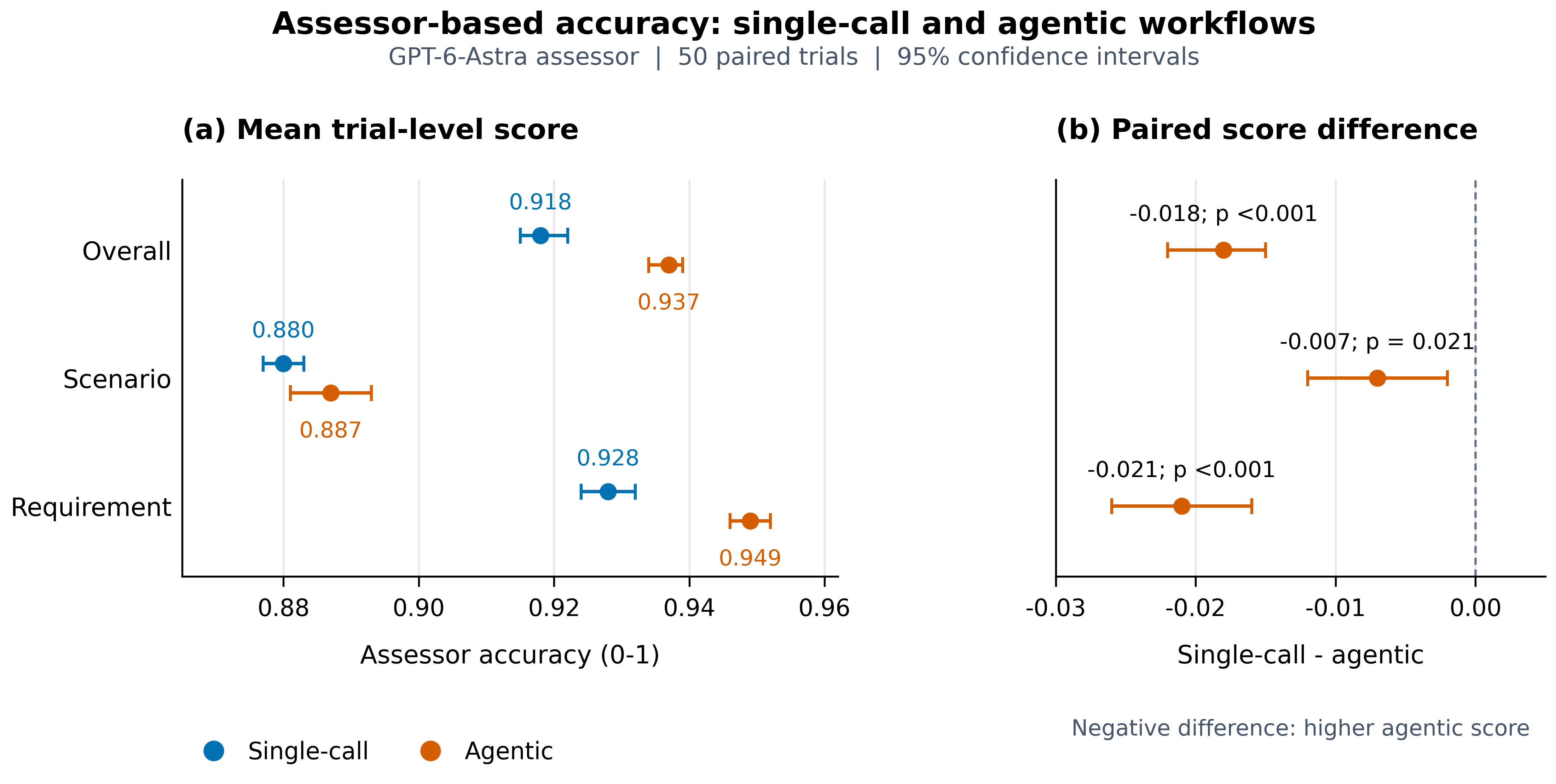}
\caption{Automated-assessor comparison over 50 paired trials, P005--P054. (a) Mean normalised trial scores with 95\% bootstrap intervals. (b) Single-call minus agentic paired differences, with 95\% bootstrap intervals and Wilcoxon p-values. Negative differences favour agentic outputs. Subtracting rounded configuration means can differ from the paired estimate by 0.001. Ratings are by GPT-6-ASTRA-max; SME agreement is reported separately in Table D2.}
\label{fig:Fig12}
\end{figure}

Within the separate paired study, agentic outputs received higher overall ratings, with a larger difference for requirements than for scenarios (normalised overall means 93.70\% versus 91.80\%; requirement means 94.90\% versus 92.80\%; scenario means 88.70\% versus 88.00\%; Table~\ref{tab:Table9} and Fig.~\ref{fig:Fig12}). The paired overall contrast favoured the agentic configuration  (single-call minus agentic: $-$1.80 percentage points, 95\% interval $-$2.20 to $-$1.50; Wilcoxon p \textless{} 0.001). This supports the assessed upstream output quality of that configuration under the tested conditions.

\begingroup
\small
\setlength{\tabcolsep}{3pt}
\setlength{\LTcapwidth}{\textwidth}
\renewcommand{\arraystretch}{1.15}
\begin{longtable}[]{@{}>{\raggedright\arraybackslash}p{0.15\textwidth}>{\raggedright\arraybackslash}p{0.24\textwidth}>{\raggedright\arraybackslash}p{0.24\textwidth}>{\raggedright\arraybackslash}p{0.13\textwidth}>{\raggedright\arraybackslash}p{0.16\textwidth}>{\raggedright\arraybackslash}p{0.08\textwidth}@{}}
\caption{Automated-assessor trial scores for the single-call and agentic comparison. Each trial score is the rubric total divided by the maximum possible total, shown as a percentage; differences are single-call minus agentic, in percentage points (pp). All intervals are the stored 95\% bootstrap intervals for 50 paired trials. }\label{tab:Table9}\\
\toprule\noalign{}
\textbf{Metric} & \shortstack{\textbf{Single-call} \\ \textbf{mean, \% {[}95\% CI{]}}} & \shortstack{\textbf{Agentic} \\ \textbf{mean, \% {[}95\% CI{]}}} & \shortstack{\textbf{Paired} \\ \textbf{dif., pp}} & \shortstack{\textbf{Difference} \\ \textbf{95\% CI, pp}} & \shortstack{\textbf{Wilcoxon} \\ \textbf{p}} \\
\midrule\noalign{}
\endhead
\bottomrule\noalign{}
\endlastfoot
Overall & 91.80 {[}91.50, 92.20{]} & 93.70 {[}93.40, 93.90{]} & $-$1.80 & {[}$-$2.20, $-$1.50{]} & \textless{}0.001 \\
Scenario & 88.00 {[}87.70, 88.30{]} & 88.70 {[}88.10, 89.30{]} & $-$0.70 & {[}$-$1.20, $-$0.20{]} & 0.021 \\
Requirement & 92.80 {[}92.40, 93.20{]} & 94.90 {[}94.60, 95.20{]} & $-$2.10 & {[}$-$2.60, $-$1.60{]} & \textless{}0.001 \\
\end{longtable}
\endgroup

\begin{figure}[H]
\centering
\includegraphics[width=\linewidth,height=0.64\textheight,keepaspectratio]{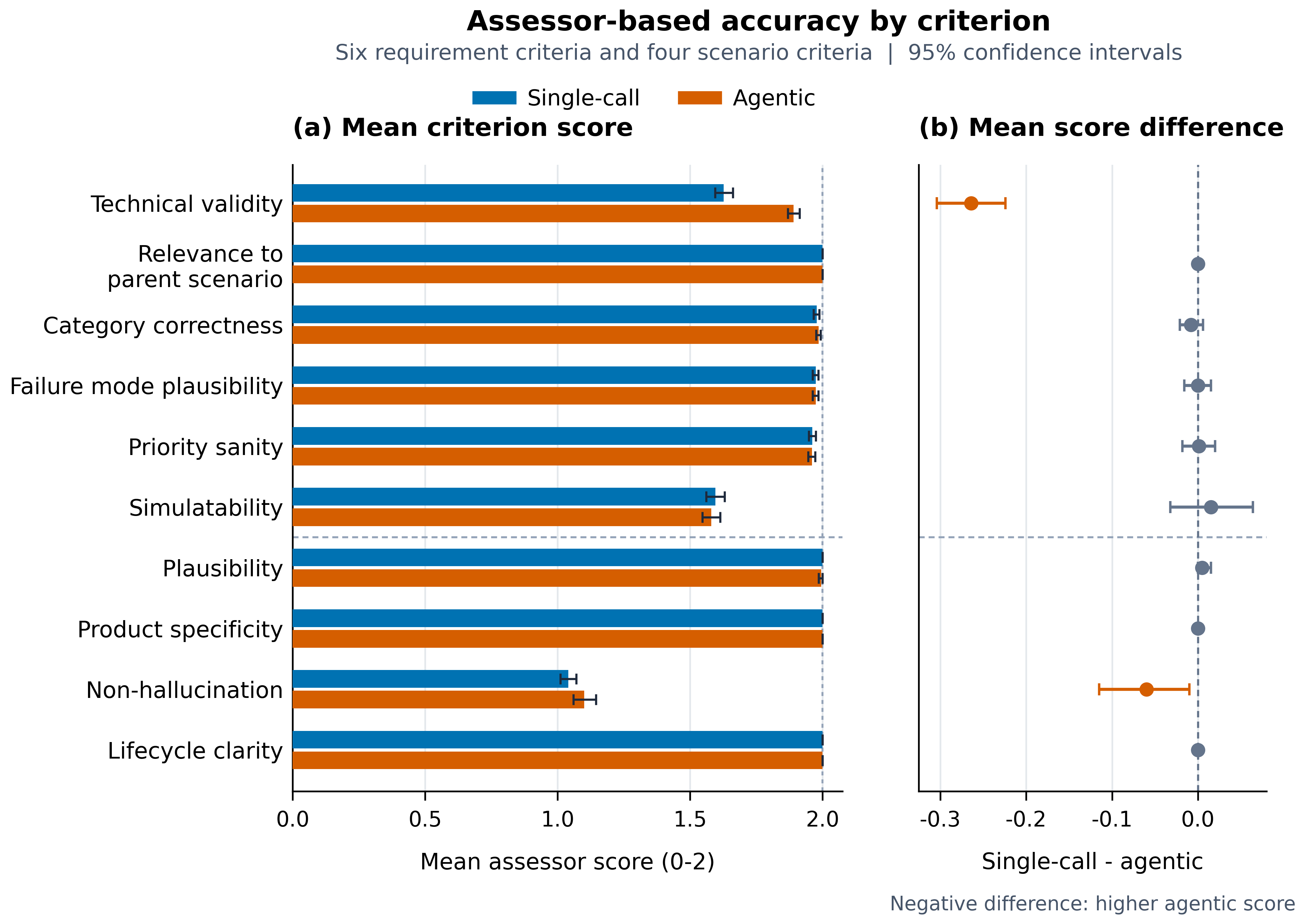}
\caption{Automated-assessor criterion scores for the single-call and agentic comparison. (a) Mean scores on the 0--2 scale with stored 95\% intervals: six requirement criteria above four scenario criteria. (b) Single-call minus agentic differences with 95\% intervals. Orange intervals lie wholly below zero; grey intervals include zero.}
\label{fig:Fig13}
\end{figure}

The criterion results locate the main observed advantage in the formulation of technically plausible requirements (technical-validity means 1.891 agentic versus 1.627 single-call on the 0–2 scale; Fig.~\ref{fig:Fig13}). The other five requirement-criterion difference intervals included zero. Agentic scenarios received slightly higher non-hallucination ratings than single-call scenarios, but both mean scores remained well below the maximum of 2, indicating that neither configuration consistently satisfied this criterion fully (1.100 versus 1.040).

The second assessment rated the requirements from the four factorial configurations and the combined-query configuration (Section~\ref{sec:juicer-factorial-design}, Table~\ref{tab:juicer-factorial-protocol}), reporting for each criterion the percentage of the 800 requirements per configuration that received the full score of 2 (Section~\ref{sec:accuracy-evidence-statistical-comparison}; Table D3, Appendix D.5.1). Four of the six criteria were fully satisfied for at least 95.5\% of requirements in every configuration, and the pooled full-score rates in Table~\ref{tab:Table8} varied by only about one percentage point. Technical validity separated the configurations most clearly. Without RAG, 90.88\% of per-scenario requirements received full technical-validity ratings, compared with 85.63\% under joint generation (727 versus 685 of 800); with RAG, both call structures reached 89.13\% (713 of 800). Simulatability was the clear exception: only 57.25--58.25\% of requirements were rated fully simulatable in any configuration, and the remainder received partial ratings. A partial rating means the requirement was not yet fully translated into an analysis output or acceptance check; it does not indicate missing solver support (Section~\ref{sec:accuracy-evidence-statistical-comparison}). The combined-query configuration had the lowest failure-mode plausibility (95.50\%, versus 97.00\% for joint generation with RAG), a descriptive difference that Section~\ref{sec:discussion-5-2} discusses.

%% file: Manuscript-Sections/Manuscript-Section-5.tex
\section{Discussion}\label{sec:discussion}

\subsection{What semantic variability reveals}\label{sec:discussion-5-1}

Fixing parent scenarios reduced off-reference requirement fractions, increased one-to-one reference coverage and reduced reviewed family counts in all six product–model combinations (Figures \ref{fig:Fig3} and \ref{fig:Fig7}). These patterns associate downstream variation with the scenarios supplied to requirement generation. They do not isolate a causal effect: parent content and perturbation families differ between the scopes, and a few parent scenarios were assigned to their nearest reference scenario rather than by category label (Appendix D.2.1). For workflow design, the useful implication is to retain scenario review so an engineer can examine changes in the event or failure mechanism separately from changes in wording. Variation persisted with fixed scenarios, so requirement-level review remains necessary.

Model choice also depends on the stage, product and outcome of interest. GPT-5.5 had the highest end-to-end reference alignment for both products, but the reviewed family counts gave a different ordering. GPT-5.5 and GPT-5.6-Sol tied for the juicer, while GPT-5.6-Sol had the fewest gripper families. Fixing the gripper scenarios reversed the end-to-end ordering of family counts. A smaller inventory may indicate consistency or omitted breadth; an off-reference requirement may represent an error or a valid additional concern.

Choosing a model from its end-to-end score alone could rule it out for a task it can perform once an earlier engineering decision has been made. In this workflow, an engineer could confirm the intended event and failure mechanism at the scenario review stage, then pass the approved scenario to GPT-4o to draft the requirements. The practical question is whether this produces technically sound requirements in less time than using a model at xhigh reasoning effort.

The complementary measures help distinguish these possibilities. Entity alignment counts requirements that resemble a reference, while one-to-one coverage asks how many reference concepts can be represented by distinct generated requirements. Repeatedly matching the same concept can produce high alignment without broad coverage. Reviewed families describe the concerns present in the outputs, including those outside the pilot inventory. None of these measures establishes that a requirement is correct or that the inventory is complete. In practice, they can direct attention to repetition, possible omissions and unfamiliar concerns; engineering review must then determine their relevance and defensibility.

The automatic partitions also contained infrequent groups. Chao1 estimated 15–61 additional automatic classes in end-to-end outputs, compared with 0–8 under isolated generation, while end-to-end Good–Turing unseen-mass estimates ranged from 2.6\% to 6.4\%. These exploratory results are consistent with a smaller tail of rare groups under isolated generation for several product–model combinations. They concern the original HAC grouping rule, rather than missing engineering requirements or the reviewed-family taxonomy. Their practical value is to motivate inspection of infrequent outputs, not to declare the observed inventory exhaustive.

\subsection{Architectural implications}\label{sec:discussion-5-2}

The matched juicer factorial shows why requirement content matters alongside the number of families. Per-scenario calls occupied 29 and 30 reviewed families, compared with 26 and 27 under joint generation, within the same sixteen-requirement budget. Figure \ref{fig:Fig10} shows that similar family counts can conceal different emphasis. Environmental exposure occupied all eight families in every configuration, yet residual strength and joint integrity accounted for 18.25\% of assignments under per-scenario execution and 5.25\% under joint generation. In the other lifecycle categories,, the balance shifted between durability, retained function, component retention and injury concerns. These distributions identify what an engineer should inspect when choosing a call structure; they do not demonstrate that one distribution is more complete or accurate.

Reference correspondence gives a different view of the same configurations. Retrieval reduced one-to-one coverage by 0.41 matched references per trial against the frozen inventory, but the intervals for all three alternative inventories included zero (Figure \ref{fig:Fig11}). This sensitivity does not establish that retrieval systematically removes important requirements. Retrieval may change which concerns are foregrounded or how they are expressed relative to a particular reference set. The family distributions, reference measures and engineering-criterion ratings should therefore be interpreted together when deciding how to provide context to an agent.

Retrieval also makes the supplied passages inspectable, but similarity alone cannot establish their applicability or support for a generated claim. Corpus composition, query context, truncation and similarity buckets determine what reaches the agent. The evaluated workflow supplies one product-level snapshot for scenario generation and one frozen bundle per lifecycle category for requirement generation. Holding these bundles fixed controls evidence variation within comparisons; it does not show that every passage is appropriate for every requirement or that each agent uses it correctly. Source inspection should therefore remain part of requirement review and downstream planning.

The ablation concerns requirement-stage call structure and retrieval. Its shared parent scenarios provide no between-configuration evidence about scenario-generation accuracy, and omitting RAG removes requirement-stage retrieval rather than necessarily removing evidence from the earlier scenario history. The supplementary combined-query RAG configuration changes query context and may also change the retrieved content. Its lower descriptive failure-mode-plausibility proportion motivates inspecting the particular hazards and requirements affected, but does not isolate evidence pooling as the cause or establish a general disadvantage of combined queries.

\subsection{Engineering use and future evaluation}\label{sec:discussion-5-3}
The separate two-arm assessment rated agentic outputs higher overall and on requirements, with technical validity giving the largest criterion contrast. The matched requirement-stage study provides a more specific comparison: without RAG, full technical-validity satisfaction was 90.88\% under per-scenario generation and 85.63\% under joint generation. With RAG, both structures produced 713 full ratings out of 800. These observed counts motivate examining call structure and evidence provision by criterion; they do not imply that agentic execution or retrieval is uniformly beneficial. More focused generation under each scenario is a possible explanation for the no-RAG contrast, but that mechanism was not tested.

Most requirement criteria received high full-score proportions, but simulatability remained at 57.25–58.25\% across the five configurations. The remaining 41.75–42.75\% received partial ratings. This persistent difference identifies a transition that deserves attention: a plausible and relevant qualitative requirement still needs to be translated into a response quantity, physical representation, analysis type and acceptance check. The generation interventions changed these ratings little. Missing numerical loads or boundary values alone should not be treated as a generation defect, because qualitative requirements intentionally precede condition resolution.

The next step is to diagnose the reason before choosing a route. A requirement with an unclear response or acceptance check should return for clarification. A sufficiently defined requirement may proceed to direct analysis after its numerical inputs are resolved. Separately, the Simulation Classifier distinguishes whether the demand is credibly representable from whether the available solver supports the required analysis. Eligible demands lacking tool support pass to the Alternative Analysis Planner, which can propose sequential analyses, reduced physics, equivalent loads or conservative bounds with explicit assumptions and verification steps. A fully simulatable requirement can still need an alternative when its solver is unavailable; a partial simulatability rating alone does not establish that need.

These findings motivate evaluating classification, clarification and alternative planning as distinct downstream tasks. A prospective evaluation should record why each requirement is clarified, analysed directly, assigned an alternative or rejected, and compare these decisions with independent engineering review. For proposed alternatives, evaluation should test whether the engineering question is preserved, assumptions and validity limits are defensible, and the predicted response agrees with an appropriate reference analysis or experiment where available. Review effort and execution cost could then be measured alongside engineering validity. The current ratings do not quantify routing frequencies, planner workload, recovery or effectiveness.

These product-dependent results motivate making the intended application explicit when configuring the workflow. For the gripper, specifying the handling task, target objects, installation, operating environment and expected human interactions could help distinguish relevant scenarios from plausible but out-of-scope alternatives. The optional product and application description (Section~\ref{subsubsec:workflow-scenarios}) provides an existing mechanism for supplying this context. Greater specificity may focus generation and make scenario review more targeted.  This could be tested in a controlled comparison that uses the same assembly with broader and more specific application descriptions and assesses relevance, retained engineering breadth, consistency and review effort.

\subsection{Limitations}\label{sec:discussion-5-4}
The evaluation covers two fixed assemblies, three model configurations and registered meaning-preserving perturbations. Rankings and cross-product correlations describe these cases, and replication depends on the recorded model versions, inference settings and API behaviour. The experiments use serialised assembly graphs and fixed summaries, without evaluating live CAD extraction or interactive use. HITL review was disabled, so the results do not quantify the benefit of the proposed review gates.
The pilot medoids are fixed comparison anchors rather than independently validated engineering ground truth. Their construction imposed four lifecycle categories and four requirement clusters per category. Matching those concepts or reproducing their count does not establish engineering completeness. Alternative juicer inventories changed the estimated RAG effect on one-to-one coverage (Fig.~\ref{fig:Fig11}c; Appendix~A.2), demonstrating reference dependence. In the reported end-to-end results, parent scenarios were also assigned to the nearest reference scenario rather than by category label. The two rules differ for one of 600 juicer and five of 600 gripper scenarios, whose requirements were therefore compared with the references of a different lifecycle category (Appendix~D.2.1). 

Threshold calibration used finite SME-labelled pair sets. The reported precision, recall, F1 and accuracy use the labels that selected the operating point, rather than an independent held-out set. Embeddings may merge physically different demands or separate equivalent formulations, and threshold and linkage choices alter automatic partitions and some rankings. Average linkage does not require every pair within a cluster to meet the similarity threshold. Reviewed families were coded by a single SME without independent second coding, so coding reliability was not measured. Family counts therefore remain conditional on the codebook and on that coder's primary assignments.
PCA visualises centred raw scenario embeddings, whereas matching and clustering use unit-normalised cosine geometry. The first two components retain 56.49\% of juicer variance and 43.38\% of gripper variance, and their axes are not comparable across products. Visual proximity cannot establish semantic equivalence. Chao1 and Good–Turing describe automatic-cluster frequencies under exploratory category-sampling assumptions. Nested outputs, fixed generation budgets and data-derived categories limit their interpretation; they do not estimate missing engineering requirements or reviewed-family richness.

Requirements are nested within calls and trials. Paired block resampling retains within-trial dependence but assumes independent, exchangeable trial blocks. The deterministic perturbations cover the registered inputs without isolating model randomness or establishing population-level generalisation. Intervals condition on the realised outputs, fixed references and reviewed family assignments, excluding calibration, embedding, reference-selection and taxonomy uncertainty.

The matched factorial compares four per-scenario calls with one joint call without equalising total reasoning or output budgets. Its call-structure contrast therefore reflects both the number of calls and how reasoning and output budgets are allocated across them. The end-to-end versus isolated comparison likewise changes parent content and perturbation families, so neither comparison isolates every proposed architectural mechanism.

Automated ratings do not establish engineering correctness. Several criteria approach the score ceiling, and no requirement in the five-configuration assessment received score 0. This does not show that deficient outputs would be reliably detected. In the available agreement sample, the assessor used no score 0 on the five criteria, although the SME did for parent relevance, category correctness and simulatability. Without workflow-arm labels, the sample cannot determine whether these discrepancies affect the two arms equally. Simulatability had the lowest exact agreement, 58.49\%, and the largest mean absolute error, warranting caution about its absolute full-score proportion.

The retrieval audit does not quantify source-location correctness, claim entailment or claim-level support coverage. A store cannot guarantee appropriate evidence for every product or jurisdiction. Partial simulatability ratings do not distinguish all causes or estimate the number of requirements needing an alternative. Downstream routing, alternative-analysis recovery and engineering validity, extracted numerical conditions, constitutive-model suitability, deployment performance and cost–latency trade-offs remain outside the completed evaluation.

%% file: Manuscript-Sections/Manuscript-Section-6.tex
\section{Conclusions}\label{conclusions}

The Simulation Preparation Workflow connects assembly context to scenarios, qualitative requirements, simulation classification, alternative planning and input preparation. Its contribution is an integrated, inspectable information-flow architecture: specialised agents receive task-conditioned context, intermediate records retain parent and source identifiers, and simulation eligibility is distinguished from available-solver support. The quantitative evaluation concerns scenario and requirement generation, rather than the complete downstream workflow.

For the two studied products, fixing parent scenarios reduced reviewed family counts, lowered off-reference fractions and increased one-to-one reference coverage across all six product–model combinations. Variation remained, and model ordering depended on the product, generation scope and metric. The juicer factorial also redistributed engineering concerns within a fixed output budget. Retrieval’s negative frozen-reference contrast depended on the chosen inventory. These results support examining semantic consistency, breadth and reference correspondence together when configuring and reviewing the workflow.

In the separate paired assessment, mean normalised overall rubric accuracy scores were 91.80\% for single-call and 93.70\% for agentic outputs. In the requirement-stage ablation without RAG, full technical-validity proportions were 90.88\% for per-scenario and 85.63\% for joint generation. Full simulatability remained at 57.25–58.25\% across configurations. These assessor-based findings identify a need to examine the transition from a plausible qualitative requirement to a defined analysis, while retaining independent engineering review.
Future work should diagnose clarification needs, evaluate eligibility and solver-support decisions, and test alternatives for eligible demands that available tools cannot address directly. Evaluation should establish whether each alternative preserves the engineering question and produces defensible results under its stated assumptions. The current partial simulatability share does not estimate planner workload, and the study does not establish downstream planner effectiveness or engineering correctness.

%% file: Manuscript-Sections/Manuscript-Declarations.tex

\section*{Funding}
\label{sec:funding}
This research did not receive any specific grant from funding agencies in the public, commercial, or not-for-profit sectors.

\section*{Data availability}
\label{sec:data-availability}
The appendices provide the reference scenarios and requirements used in the evaluation, additional results, and representative workflow outputs. The full set of generated records and the workflow source code are not included with this version of the preprint. 

\section*{Declaration of generative AI and AI-assisted technologies in the manuscript preparation process}
\label{sec:genai-declaration}
During the preparation of this work the authors used \textit{Grok Build} to assist with drafting and editing the text. After using this tool/service, the authors reviewed and edited the content as needed and take full responsibility for the content of the published article. This use is separate from the large language models evaluated in the study, which are described in Section~\ref{sec:evaluation-methods}.

%
%
%

%% file: Manuscript-Sections/Manuscript-Appendices.tex
%

\begingroup
\makeatletter

\renewcommand\documentclass[2][]{ }
\renewcommand\usepackage[2][]{ }
\providecommand\hypersetup[1]{}

\def\document{}%
\def\enddocument{ }

\makeatother


\input{Manuscript-Sections/Appendices-body-only}

\endgroup

%% file: Manuscript-Sections/Appendices-body-only.tex
\clearpage
\hypertarget{appendix-a-additional-product-and-sensitivity-results}{%
\Needspace{12\baselineskip}
\section*{Appendix A Additional product and sensitivity results}\label{appendix-a-additional-product-and-sensitivity-results}}

The figures and supplementary tables report baseline automatic-clustering sensitivity, cluster counts relative to the reference inventory and cross-product model rankings. Figure~\ref{fig:Fig3} reports reviewed scenario and requirement families. The automatic partitions use a different grouping rule from the semantic-family codebook.

\begin{figure}[H]
\centering
\includegraphics[width=\linewidth,height=0.64\textheight,keepaspectratio]{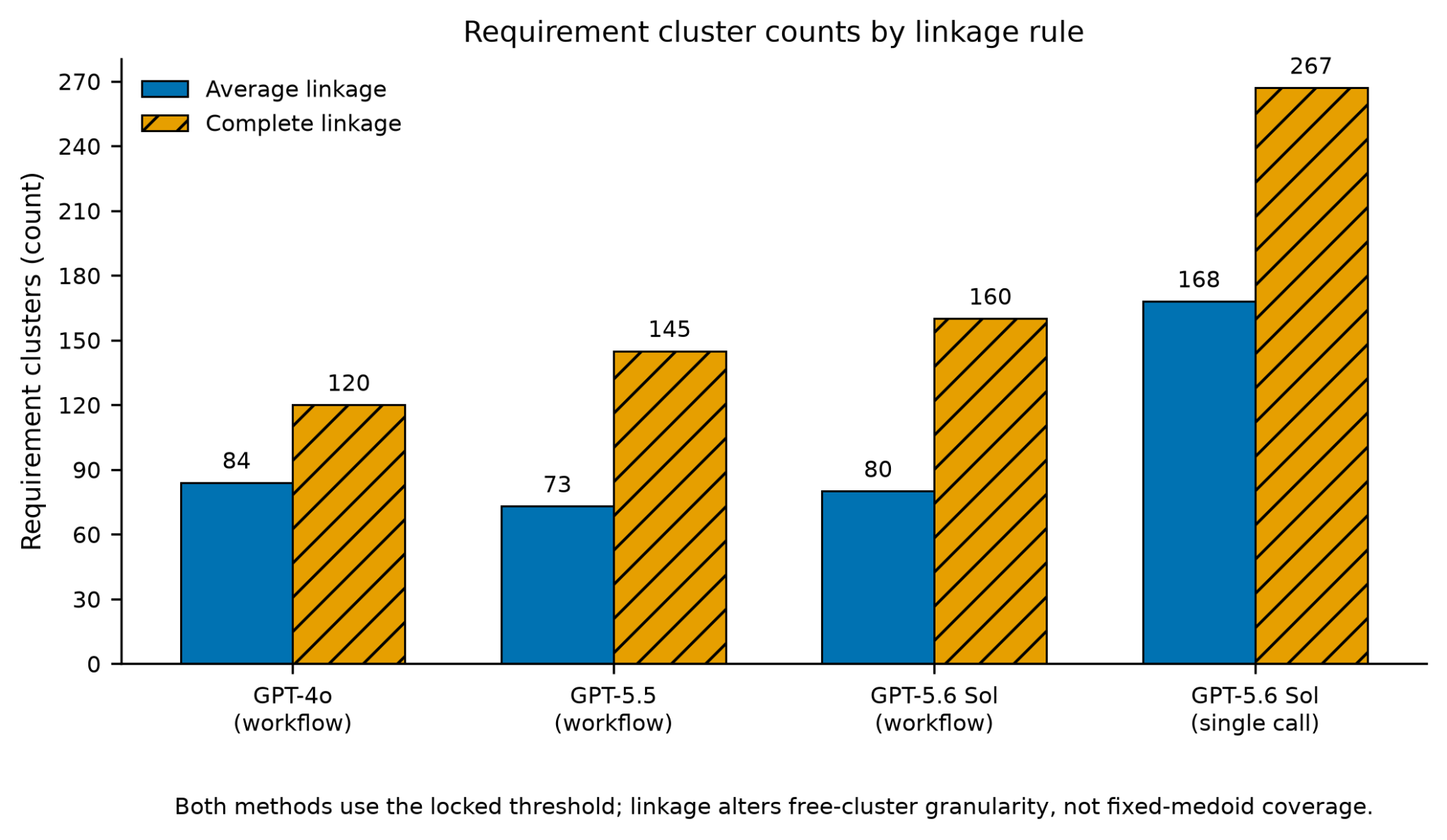}
\caption*{Fig. A1. Baseline automatic juicer requirement cluster counts under average and complete linkage at the locked threshold. Linkage changes the partition and some model rankings, but not the separately calculated reference-coverage metrics. The fourth case, the single-call comparator, confounds architecture with reasoning effort.}
\label{fig:FigA1}
\end{figure}

\begin{figure}[H]
\centering
\includegraphics[width=\linewidth,height=0.64\textheight,keepaspectratio]{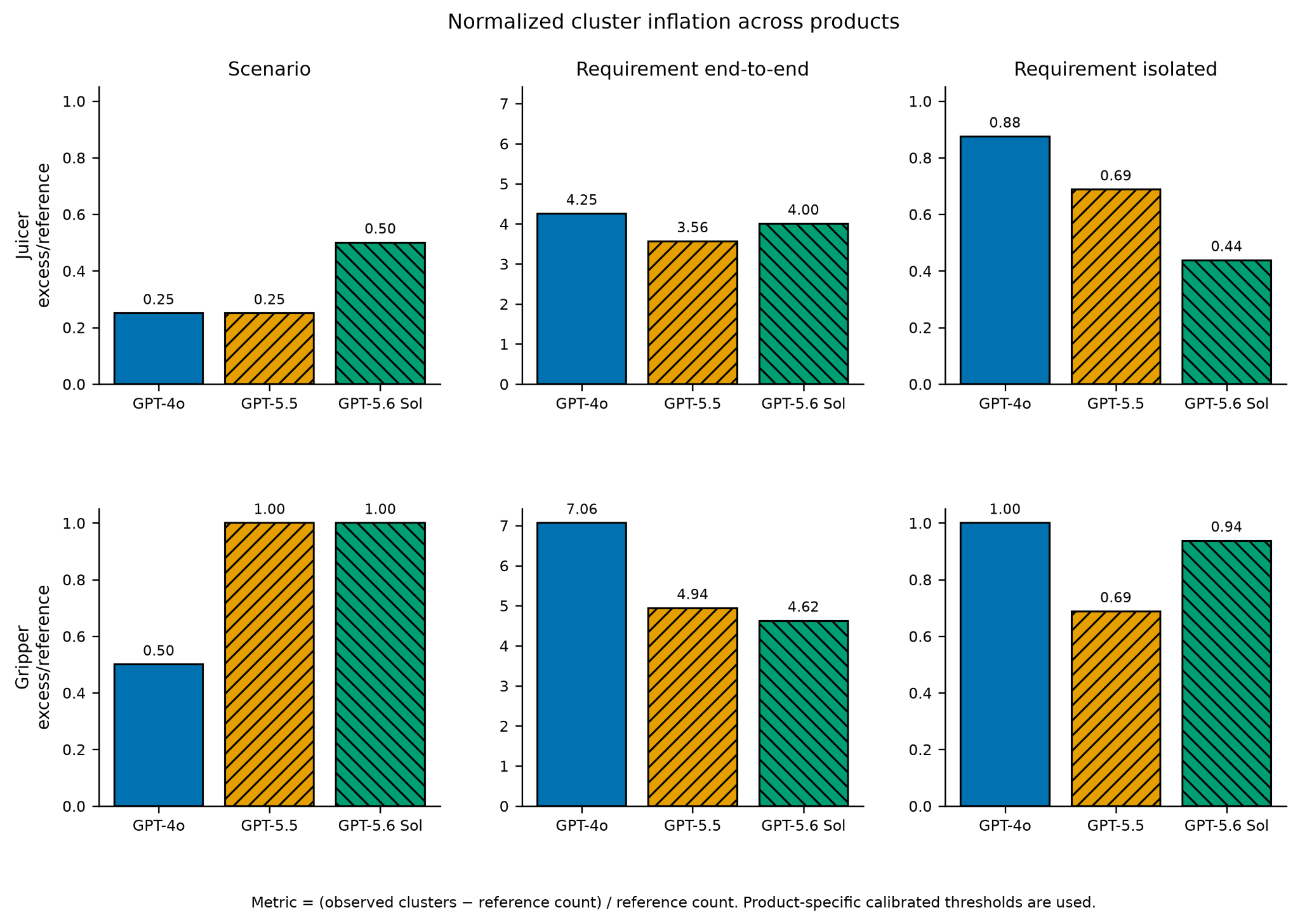}
\caption*{Fig. A2. Baseline automatic-cluster excess count relative to the reference inventory, (K \ensuremath{-} Kref)/Kref. Zero means equal counts, without implying concept correspondence or engineering completeness. This quantity equals K/Kref in Fig.~\ref{fig:Fig9} minus one.}
\label{fig:FigA2}
\end{figure}

\begin{figure}[H]
\centering
\includegraphics[width=\linewidth,height=0.64\textheight,keepaspectratio]{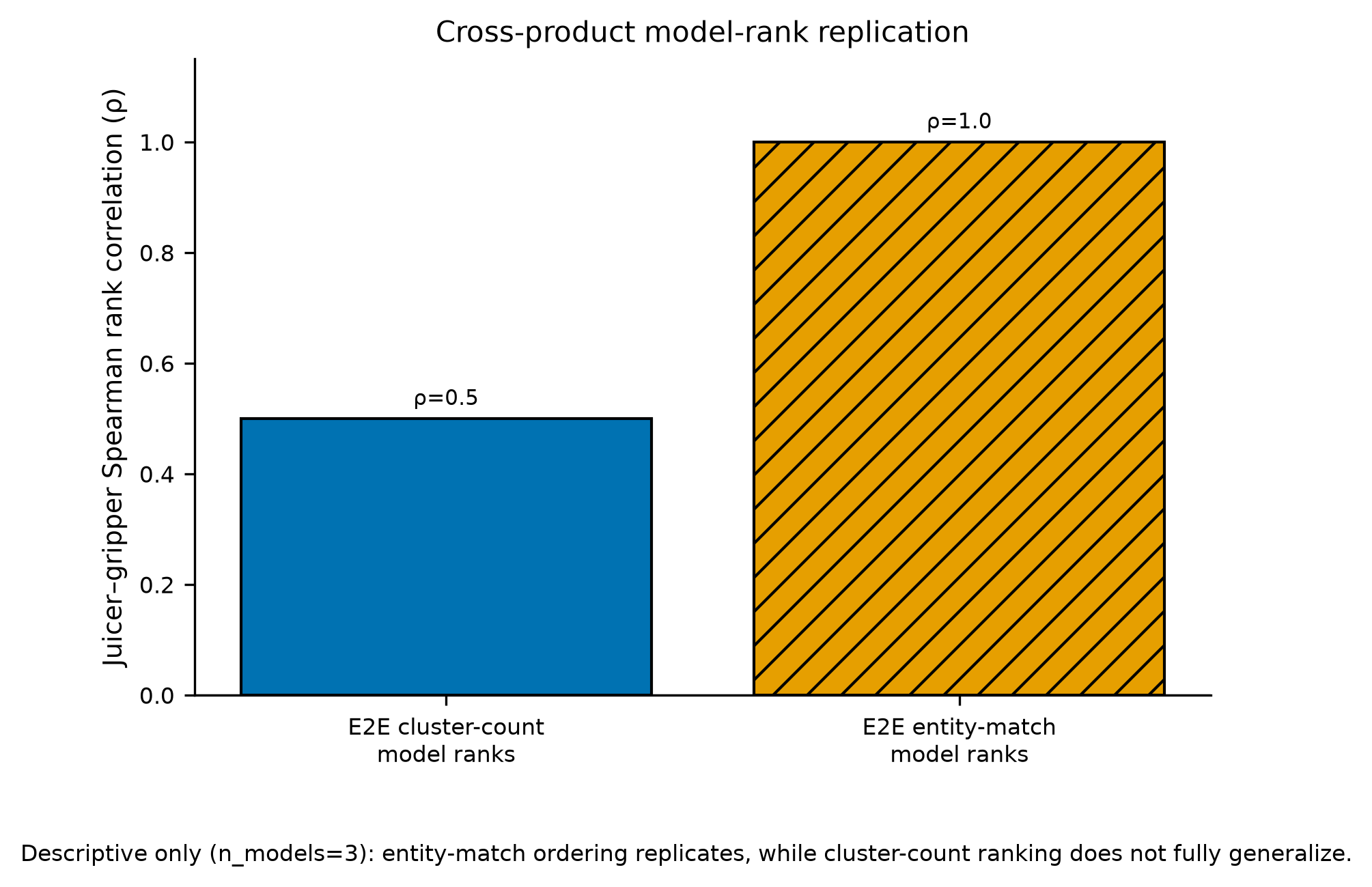}
\caption*{Fig. A3. Cross-product Spearman correlations of the original automatic-clustering and reference-metric rankings across three models. These are descriptive comparisons; they do not establish generalisation to other products or models. Reviewed-family counts and ties are reported in the main text.}
\label{fig:FigA3}
\end{figure}

\subsection*{A.1 Detailed scenario reference comparisons}

Tables A1 and A2 retain the model-specific scenario summaries and paired tests supporting Section~\ref{sec:4-1}. Each product--model combination contains fifty trials and 200 scenario records. Reviewed families describe event content; the other outcomes concern the four frozen scenario references.

\Needspace{7\baselineskip}
Table A1. Scenario family inventories and frozen-reference trial outcomes. Off-reference trials contain at least one scenario without an admissible reference match; exact coverage requires four distinct nearest-reference assignments.

\begingroup
\small
\setlength{\tabcolsep}{3pt}
\renewcommand{\arraystretch}{1.12}
\begin{longtable}[]{@{}
  >{\raggedright\arraybackslash}p{0.16\linewidth}
  >{\raggedright\arraybackslash}p{0.18\linewidth}
  >{\centering\arraybackslash}p{0.18\linewidth}
  >{\centering\arraybackslash}p{0.22\linewidth}
  >{\centering\arraybackslash}p{0.22\linewidth}@{}}
\toprule\noalign{}
\textbf{Product} & \textbf{Model} & \textbf{Reviewed scenario families} & \textbf{Off-reference trials (\%)} & \textbf{Exact four-reference coverage (\%)} \\
\midrule\noalign{}
\endhead
\bottomrule\noalign{}
\endlastfoot
Juicer & GPT-4o & 6 & 98.00 & 2.00 \\
Juicer & GPT-5.5 & 5 & 8.00 & 92.00 \\
Juicer & GPT-5.6-Sol & 6 & 4.00 & 96.00 \\
Gripper & GPT-4o & 10 & 98.00 & 2.00 \\
Gripper & GPT-5.5 & 8 & 42.00 & 58.00 \\
Gripper & GPT-5.6-Sol & 9 & 84.00 & 16.00 \\
\end{longtable}
\endgroup

Cochran\textquotesingle s $Q$ established an overall difference in off-reference trial outcomes across the three models for each product (juicer: $Q = 88.29$, $\mathrm{df} = 2$, $p = 6.73 \times 10^{-20}$; gripper: $Q = 38.61$, $\mathrm{df} = 2$, $p = 4.14 \times 10^{-9}$). Exact two-sided McNemar comparisons use Holm adjustment across the three model pairs within each product.

\Needspace{7\baselineskip}
Table A2. Paired model comparisons of scenario off-reference trial outcomes. These tests concern reference correspondence rather than engineering accuracy. Holm-adjusted p values greater than 0.05 indicate the hypothesis that the compared models are the same can not be rejected.

\begingroup
\small
\setlength{\tabcolsep}{6pt}
\renewcommand{\arraystretch}{1.12}
\begin{longtable}[]{@{}lll@{}}
\toprule\noalign{}
\textbf{Product} & \textbf{Model comparison} & \textbf{Holm-adjusted $p$} \\
\midrule\noalign{}
\endhead
\bottomrule\noalign{}
\endlastfoot
Juicer & GPT-4o versus GPT-5.5 & $1.14 \times 10^{-13}$ \\
Juicer & GPT-4o versus GPT-5.6-Sol & $4.26 \times 10^{-14}$ \\
Juicer & GPT-5.5 versus GPT-5.6-Sol & $6.25 \times 10^{-1}$ \\
Gripper & GPT-4o versus GPT-5.5 & $1.73 \times 10^{-7}$ \\
Gripper & GPT-4o versus GPT-5.6-Sol & $3.91 \times 10^{-2}$ \\
Gripper & GPT-5.5 versus GPT-5.6-Sol & $9.85 \times 10^{-5}$ \\
\end{longtable}
\endgroup

\subsection*{A.2 Additional sensitivity and sampling results}

The following details retain the numerical comparisons supporting Sections 4.2 and 4.3. Sampling estimates refer to automatic HAC partitions; reference outcomes remain conditional on their comparison inventories and retained context assignments.

Frozen-reference scoring also showed lower entity-level off-reference fractions under isolated generation (Fig.~\ref{fig:Fig7}). For the juicer, fractions fell from 57.38\%, 43.00\% and 55.50\% to 32.75\%, 30.50\% and 25.88\% for GPT-4o, GPT-5.5 and GPT-5.6-Sol, respectively. The isolated aligned counts were 538/800, 556/800 and 593/800. For the gripper, fractions fell from 91.13\%, 50.50\% and 51.63\% to 41.75\%, 27.88\% and 30.50\%, with 466/800, 577/800 and 556/800 aligned isolated records. These before-and-after percentages describe absolute changes in off-reference share, separately from the relative family-count reductions above.

Isolated one-to-one reference coverage averaged 10.70, 11.08 and 11.40 out of sixteen references for the juicer, with descriptive 95\% trial-bootstrap intervals of 10.42--10.98, 10.86--11.30 and 11.08--11.70, in GPT-4o, GPT-5.5 and GPT-5.6-Sol order. Gripper means were 9.04, 11.16 and 11.02, with intervals of 8.74--9.34, 10.96--11.36 and 10.76--11.28 (Fig.~\ref{fig:Fig7}). Relative to end-to-end generation, these means increased by 3.90, 1.96 and 4.34 references for the juicer and 7.62, 3.32 and 3.40 for the gripper. The closer model outcomes under fixed scenarios motivate scenario review, but this descriptive comparison does not measure the causal benefit of an interactive review gate.

Automatic HAC counts changed substantially with the similarity threshold. For juicer end-to-end requirements, threshold 0.855 gave 61, 54 and 48 clusters for GPT-4o, GPT-5.5 and GPT-5.6-Sol. At the locked threshold, these counts were 84, 73 and 80; at 0.895, they were 106, 131 and 149. The historical single-call comparator had 168 clusters at the locked threshold and 293 at 0.895. It used max effort, whereas the workflow GPT-5.6-Sol arm used xhigh, so it is not an equal-effort architectural contrast. Figure~\ref{fig:Fig9} shows the product-stratified profiles. These are sensitivity results for automatic HAC, rather than for the reviewed-family taxonomy.

At the locked juicer threshold, complete linkage gave 120, 145, 160 and 267 clusters, versus 84, 73, 80 and 168 under average linkage, in GPT-4o, GPT-5.5, GPT-5.6-Sol and historical single-call order. Similarity-graph connected components gave 22, 18, 15 and 30. The range from 15--30 connected components to 120--267 complete-linkage clusters shows that numerical fragmentation depends strongly on whether similarity chains or the most dissimilar pair determine a group. A calibrated cosine threshold alone therefore does not define every engineering distinction; semantic review provides a separate interpretation of the automatic groups.

Sampling estimates were calculated for the original automatic HAC partitions, rather than the reviewed families. For requirements, every product--model combination and generation scope contained more than sixteen automatic clusters. End-to-end bias-corrected Chao1 estimates were 119.77, 88.00 and 105.00 for the juicer and 189.71, 136.63 and 144.08 for the gripper, in GPT-4o, GPT-5.5 and GPT-5.6-Sol order. GPT-5.5 had the lowest estimated total automatic-cluster richness in both products. These estimates concern this grouping rule and do not establish a general ranking of engineering breadth or model quality.

Good--Turing unseen masses were 0.039, 0.026 and 0.033 for the juicer and 0.064, 0.046 and 0.048 for the gripper. Isolated Chao1 estimates were 30.00, 34.50 and 26.00 for the juicer and 32.60, 28.00 and 32.50 for the gripper, in the same model order. Table~\ref{tab:Table6} summarises observed HAC clusters, Chao1 totals and estimated additional classes. These exploratory estimates concern unobserved classes under the automatic partition rule. Separately, Fig.~\ref{fig:Fig7} reports reference-outcome intervals calculated from 10,000 trial-block bootstrap resamples, using the central 95\% of each bootstrap distribution.

Frozen-reference entity alignment was 44.50\%, 48.38\%, 48.13\% and 49.00\% in the per-scenario RAG, per-scenario no-RAG, joint RAG and joint no-RAG configurations; one-to-one coverage was 44.13\%, 48.25\%, 48.00\% and 49.00\% (Table~\ref{tab:Table8}; Fig.~\ref{fig:Fig11}). Paired one-to-one effects were $-0.37$ matched references per trial for call structure (per-scenario minus joint; 95\% interval $-0.89$ to 0.17), $-0.41$ for RAG ($-0.78$ to $-0.05$), and $-0.50$ for their interaction ($-1.38$ to 0.40), out of sixteen possible matches. The unadjusted two-sided sign-flip $p$-values were 0.193, 0.038 and 0.300. With the three alternative reference inventories, RAG effects were $-0.19$ ($-0.52$ to 0.16), $-0.06$ ($-0.35$ to 0.23) and $-0.17$ ($-0.50$ to 0.17). Every alternative interval includes zero. The negative frozen-reference contrast is therefore sensitive to reference choice and does not establish reduced engineering accuracy.

\clearpage
\hypertarget{appendix-b.-frozen-rag-evidence}{%
\Needspace{12\baselineskip}
\section*{Appendix B. Frozen RAG evidence}\label{appendix-b.-frozen-rag-evidence}}

The model-comparison and isolated-generation analyses use four frozen retrieval-evidence snapshots, one per product and generation stage, captured before generation and held fixed within each comparison. The requirement-stage snapshots also supply the RAG factorial configurations; combined-query generation uses the separate retrieval configuration described in Section~\ref{sec:juicer-factorial-design}. Table B1 summarizes them.

\Needspace{7\baselineskip}
Table B1.~Frozen retrieval-evidence snapshots.

\begingroup
\small
\setlength{\tabcolsep}{3pt}
\renewcommand{\arraystretch}{1.12}
\begin{longtable}[]{@{}
  >{\raggedright\arraybackslash}p{(\columnwidth - 4\tabcolsep) * \real{0.3052}}
  >{\raggedright\arraybackslash}p{(\columnwidth - 4\tabcolsep) * \real{0.4062}}
  >{\raggedright\arraybackslash}p{(\columnwidth - 4\tabcolsep) * \real{0.2885}}@{}}
\toprule\noalign{}
\begin{minipage}[b]{\linewidth}\raggedright
\textbf{Product}
\end{minipage} & \begin{minipage}[b]{\linewidth}\raggedright
\textbf{Stage}
\end{minipage} & \begin{minipage}[b]{\linewidth}\raggedright
\textbf{Chunks}
\end{minipage} \\
\midrule\noalign{}
\endhead
\bottomrule\noalign{}
\endlastfoot
Juicer & Scenario & 37 \\
Juicer & Requirement & 180 \\
Gripper & Scenario & 31 \\
Gripper & Requirement & 181 \\
\end{longtable}
\endgroup

Retrieval is frozen at two levels. Scenario-stage retrieval is frozen at the product level: a single snapshot is shared across the product and is fixed before any scenarios exist. Requirement-stage retrieval is frozen at the lifecycle-category level: each generated scenario selects one of four category bundles, and all four requirements under that scenario receive that same bundle, so a requirement\textquotesingle s own text does not trigger additional retrieval. The generation agent consumes the authoritative requirement bundle. The combined-query configuration is a separate retrieval-design comparison and is not assumed to consume the union of these four bundles.

\clearpage
\hypertarget{appendix-c-frozen-scenario-and-requirement-reference-medoids}{%
\Needspace{12\baselineskip}
\section*{Appendix C Frozen scenario and requirement reference medoids}\label{appendix-c-frozen-scenario-and-requirement-reference-medoids}}

This appendix reproduces four frozen scenario references and sixteen frozen requirement references per product from the product-specific pilot\_requirement\_medoids.json exports. Scenario names and descriptions come from the embedded parent-scenario fields, which agree across all four requirement references within each lifecycle category. Wording and identifiers are unchanged.

Scenario candidate counts refer to the 15-member category-constrained pilot pools in Section~\ref{sec:semantic-consistency-reference-correspondence}, not hierarchical cluster sizes. For requirements, n is the reported pilot cluster size; the pool contains 60 requirements per lifecycle category and 240 per product. The editorial assessments describe conceptual relevance and overlap. They do not validate parameter ranges, medoid centrality, standards conformance or inventory completeness, and do not change the references or results.

\hypertarget{c.1-juicer}{%
\Needspace{12\baselineskip}
\subsection*{C.1 Juicer}\label{c.1-juicer}}

\Needspace{7\baselineskip}
Table C1. Frozen juicer reference scenarios.

\begingroup
\small
\setlength{\tabcolsep}{3pt}
\renewcommand{\arraystretch}{1.12}
\begin{longtable}[]{@{}
  >{\raggedright\arraybackslash}p{(\columnwidth - 4\tabcolsep) * \real{0.1692}}
  >{\raggedright\arraybackslash}p{(\columnwidth - 4\tabcolsep) * \real{0.6231}}
  >{\raggedright\arraybackslash}p{(\columnwidth - 4\tabcolsep) * \real{0.2077}}@{}}
\toprule\noalign{}
\begin{minipage}[b]{\linewidth}\raggedright
\textbf{Reference and pilot candidate count}
\end{minipage} & \begin{minipage}[b]{\linewidth}\raggedright
\textbf{Exact reference scenario}
\end{minipage} & \begin{minipage}[b]{\linewidth}\raggedright
\textbf{Assessment}
\end{minipage} \\
\midrule\noalign{}
\endhead
\bottomrule\noalign{}
\endlastfoot
\begin{minipage}[t]{\linewidth}\raggedright
M01\\
Pilot candidates: 15\strut
\end{minipage} & \begin{minipage}[t]{\linewidth}\raggedright
\textbf{User presses a halved orange with the lever during breakfast preparation}\\
\strut \\
An adult places a halved orange cut-side down in the polished aluminum funnel, grips the cast iron lever, and pushes it downward so the connector links drive the vertical rod and extractor into the fruit. Resulting conditions include hand\_force\_at\_handle: 40-120 N, estimated\_extractor\_force\_on\_fruit: 2*10\^{}2-8*10\^{}2 N depending on lever ratio, lever\_rotation\_event: one downward and one return motion per fruit half, cycle\_time: 5-10 s, ambient\_temperature: 20-25 \ensuremath{^\circ}C, contact\_media: acidic citrus juice and pulp. Simulation should evaluate the lever, TopHolder pivot, connector pivots, VertRod sliding guide, extractor-to-rod joint, funnel support, and base reactions during realistic repeated hand operation.\strut
\end{minipage} & Strong normal operation scenario \\
\begin{minipage}[t]{\linewidth}\raggedright
M02\\
Pilot candidates: 15\strut
\end{minipage} & \begin{minipage}[t]{\linewidth}\raggedright
\textbf{User leans hard on the lever to squeeze an oversized orange}\\
\strut \\
A user tries to extract more juice from an oversized, very firm, or poorly cut orange by pushing down with both hands and leaning body weight onto the lever instead of applying ordinary hand effort. This can happen when the fruit jams between the extractor and funnel or when the extractor reaches the end of travel while the user continues pressing. Consequence parameters for simulation: "estimated\_user\_force\_at\_handle": "150 N to 300 N", "force\_application\_style": "two hands plus partial body weight", "contact\_condition": "hard rind or jammed fruit under extractor", "critical\_components": "lever, top holder pivot, ConnectorL, ConnectorR, vertical rod, extractor joint, column-to-base joints", "safety\_concern": "sudden slip, pinching near pivots, permanent misalignment, or tipping of the heavy countertop product". The analysis should evaluate how the juicer responds when a foreseeable household user applies excessive force during a frustrating squeeze.\strut
\end{minipage} & Strong foreseeable misuse scenario \\
\begin{minipage}[t]{\linewidth}\raggedright
M03\\
Pilot candidates: 15\strut
\end{minipage} & \begin{minipage}[t]{\linewidth}\raggedright
\textbf{User accidentally knocks the juicer off a kitchen counter}\\
\strut \\
During cleaning or countertop rearrangement, a user catches the protruding Lever or bumps the Base, causing the heavy juicer to slide off a kitchen counter and strike a hard tile floor. Key operating consequences for simulation: drop\_height: 0.8-1.0 m; estimated\_product\_mass: 3-6 kg for a cast-iron and aluminum countertop juicer; estimated\_impact\_energy: 24-59 J; likely\_first\_contact\_points: Lever end, Base corner, Funnel rim, TopHolder, or Extractor; floor\_material: ceramic tile or stone; ambient\_temperature: 20-25\ensuremath{^\circ}C. Simulation should examine transient impact response, local contact damage, lever/pivot misalignment, cracking risk in cast-iron parts, bending of aluminum connectors or Funnel rim, and coating damage that could expose ferrous metal to later moisture.\strut
\end{minipage} & Strong accidental drop scenario \\
\begin{minipage}[t]{\linewidth}\raggedright
M04\\
Pilot candidates: 15\strut
\end{minipage} & \begin{minipage}[t]{\linewidth}\raggedright
\textbf{Juicer remains wet with citrus juice and tap water after cleaning}\\
\strut \\
After squeezing oranges, the owner rinses the funnel, extractor, and cup holder under running tap water but leaves the juicer assembled beside the sink with citrus juice, water, and dish-soap residue trapped around the funnel-to-holder joint, extractor-to-rod connection, pivot pins, column joints, and crevices between aluminum and powder-coated cast iron. Consequence parameters for simulation: "ambient\_temperature": "23\ensuremath{^\circ}C", "relative\_humidity\_near\_sink": "50\% to 95\%", "liquid\_film\_duration": "8 h to 24 h", "juice\_acidity": "pH 2 to pH 4", "materials\_exposed": "polished aluminum, powder-coated cast iron, possible fasteners", "exposure\_locations": "pivots, threaded or welded extractor joint, funnel basin, holder, base coating edges, hollow aluminum column interiors if liquid enters". The analysis should evaluate corrosion-prone wet crevices, galvanic effects where aluminum contacts cast iron or fasteners, coating edge degradation, and whether liquid retention changes fit or motion at the lever and vertical rod over repeated cleaning cycles.\strut
\end{minipage} & Relevant exposure; geometry dependent \\
\end{longtable}
\endgroup

\Needspace{7\baselineskip}
Table C2. Frozen juicer reference requirements.

\begingroup
\small
\setlength{\tabcolsep}{3pt}
\renewcommand{\arraystretch}{1.12}
\begin{longtable}[]{@{}
  >{\raggedright\arraybackslash}p{(\columnwidth - 4\tabcolsep) * \real{0.1692}}
  >{\raggedright\arraybackslash}p{(\columnwidth - 4\tabcolsep) * \real{0.6231}}
  >{\raggedright\arraybackslash}p{(\columnwidth - 4\tabcolsep) * \real{0.2077}}@{}}
\toprule\noalign{}
\begin{minipage}[b]{\linewidth}\raggedright
\textbf{Reference and pilot cluster size}
\end{minipage} & \begin{minipage}[b]{\linewidth}\raggedright
\textbf{Exact reference requirement}
\end{minipage} & \begin{minipage}[b]{\linewidth}\raggedright
\textbf{Assessment}
\end{minipage} \\
\midrule\noalign{}
\endhead
\bottomrule\noalign{}
\endlastfoot
\begin{minipage}[t]{\linewidth}\raggedright
M01\_RM01\\
n = 15\strut
\end{minipage} & The lever, TopHolder pivot, connector links and pivots, VertRod, extractor-to-rod joint, funnel support and base shall withstand the bending, compression, shear and local bearing loads arising from repeated hand-powered pressing and return, without fracture, fatigue cracking, buckling, joint separation or deformation that impairs force transmission. & Strong scenario reference \\
\begin{minipage}[t]{\linewidth}\raggedright
M01\_RM02\\
n = 15\strut
\end{minipage} & Maintain reliable pivot and sliding-guide motion coupling during repeated lever strokes, including connector-pivot rotation and vertical rod guidance, while resisting wear, fretting, loosening, binding, backlash growth, and loss of alignment. & Strong interface reference \\
\begin{minipage}[t]{\linewidth}\raggedright
M01\_RM03\\
n = 15\strut
\end{minipage} & Resist corrosion and material degradation from prolonged exposure to acidic citrus juice and pulp during normal use. & Relevant exposure; duration qualified \\
\begin{minipage}[t]{\linewidth}\raggedright
M01\_RM04\\
n = 15\strut
\end{minipage} & Satisfy safe and ergonomic user interaction during lever actuation and return by preventing hazardous access to pinch, crush, shear, snap-back, sharp-edge, and stressful actuation hazards around the handle, pivots, linkages, extractor, and funnel. & Strong safety reference \\
\begin{minipage}[t]{\linewidth}\raggedright
M02\_RM01\\
n = 35\strut
\end{minipage} & Withstand foreseeable excessive downward loading applied through the handle during jammed-fruit or end-of-travel conditions without fracture, gross yielding, or safety-impairing permanent deformation of the lever, pivots, connector links, vertical rod, extractor joint, and column-to-base load path. & Strong scenario reference \\
\begin{minipage}[t]{\linewidth}\raggedright
M02\_RM02\\
n = 15\strut
\end{minipage} & The juicer shall maintain stable countertop support without tip-over or hazardous sliding under the overturning moments and lateral forces generated by off-centre, body-weight-assisted lever pressing and sudden unloading, including foreseeable reduction of base-to-countertop friction from spilled juice. & Strong stability reference \\
\begin{minipage}[t]{\linewidth}\raggedright
M02\_RM03\\
n = 5\strut
\end{minipage} & Ensure all pivot and joint interfaces resist wear and maintain alignment under high loads and repeated misuse. & Relevant mechanism; duration qualified \\
\begin{minipage}[t]{\linewidth}\raggedright
M02\_RM04\\
n = 5\strut
\end{minipage} & Use materials capable of resisting fatigue and fracture under repeated high-force applications to critical components such as the lever and joints. & Relevant mechanism; partly redundant \\
\begin{minipage}[t]{\linewidth}\raggedright
M03\_RM01\\
n = 20\strut
\end{minipage} & Withstand impact forces from a fall onto a hard surface without structural failure of critical components such as the Base, Lever, or Funnel rim. & Relevant impact; survival qualified \\
\begin{minipage}[t]{\linewidth}\raggedright
M03\_RM02\\
n = 15\strut
\end{minipage} & Maintain pivot, fastener, connector, and alignment interfaces so the Lever, TopHolder, Extractor, and Funnel remain mechanically constrained and able to move without binding or excessive looseness after impact. & Relevant interface; survival qualified \\
\begin{minipage}[t]{\linewidth}\raggedright
M03\_RM03\\
n = 15\strut
\end{minipage} & Preserve coating and exposed surface integrity on food-zone and splash-zone parts after impact so surfaces remain smooth, cleanable, and corrosion-resistant, without chipped coating exposing ferrous substrate to moisture. & Relevant coating; scope qualified \\
\begin{minipage}[t]{\linewidth}\raggedright
M03\_RM04\\
n = 10\strut
\end{minipage} & Ensure no sharp edges or hazardous debris are created upon impact that could pose a safety risk to users. & Strong safety reference \\
\begin{minipage}[t]{\linewidth}\raggedright
M04\_RM01\\
n = 30\strut
\end{minipage} & Resist corrosion and material degradation from prolonged exposure to acidic citrus juice and water residues in crevices and joints. & Strong scenario reference \\
\begin{minipage}[t]{\linewidth}\raggedright
M04\_RM02\\
n = 15\strut
\end{minipage} & Prevent galvanic corrosion at interfaces where aluminum contacts cast iron or fasteners in the presence of moisture and acidic residues. & Relevant mechanism; partly nested \\
\begin{minipage}[t]{\linewidth}\raggedright
M04\_RM03\\
n = 11\strut
\end{minipage} & Maintain functional clearances, alignment, and smooth motion at pivot pins, threaded or welded extractor joints, the lever path, and the vertical rod despite corrosion products, residue buildup, and moisture retained after cleaning. & Strong functional reference \\
\begin{minipage}[t]{\linewidth}\raggedright
M04\_RM04\\
n = 4\strut
\end{minipage} & Prevent liquid ingress into hollow sections and threaded or welded joints to avoid internal corrosion and structural weakening. & Relevant mechanism; design qualified \\
\end{longtable}
\endgroup

\hypertarget{c.2-gripper}{%
\Needspace{12\baselineskip}
\subsection*{C.2 Gripper}\label{c.2-gripper}}

\Needspace{7\baselineskip}
Table C3. Frozen gripper reference scenarios.

\begingroup
\small
\setlength{\tabcolsep}{3pt}
\renewcommand{\arraystretch}{1.12}
\begin{longtable}[]{@{}
  >{\raggedright\arraybackslash}p{(\columnwidth - 4\tabcolsep) * \real{0.1692}}
  >{\raggedright\arraybackslash}p{(\columnwidth - 4\tabcolsep) * \real{0.6231}}
  >{\raggedright\arraybackslash}p{(\columnwidth - 4\tabcolsep) * \real{0.2077}}@{}}
\toprule\noalign{}
\begin{minipage}[b]{\linewidth}\raggedright
\textbf{Reference and pilot candidate count}
\end{minipage} & \begin{minipage}[b]{\linewidth}\raggedright
\textbf{Exact reference scenario}
\end{minipage} & \begin{minipage}[b]{\linewidth}\raggedright
\textbf{Assessment}
\end{minipage} \\
\midrule\noalign{}
\endhead
\bottomrule\noalign{}
\endlastfoot
\begin{minipage}[t]{\linewidth}\raggedright
M01\\
Pilot candidates: 15\strut
\end{minipage} & \begin{minipage}[t]{\linewidth}\raggedright
\textbf{Operator uses the gripper to move circuit boards on an assembly line}\\
\strut \\
An operator runs the 4-bar motorized robotic gripper as an end effector on a small assembly robot in an electronics production cell. The gripper repeatedly closes its left and right aluminum fingers around printed circuit boards, connector housings, or small electronic subassemblies, lifts them from a tray, transfers them, and releases them into a fixture while the operator supervises and adjusts the job as needed. Consequence operating conditions include: ambient\_temperature: 23\ensuremath{^\circ}C to 35\ensuremath{^\circ}C; handled\_part\_mass: 0.01 kg to 0.5 kg; grip\_force\_per\_finger: 5 N to 40 N; cycle\_rate: 10 to 30 picks/min; shift\_cycles: 4.8*10\^{}3 to 1.4*10\^{}4 cycles per 8 h shift; motion\_features: repeated acceleration, deceleration, opening, closing, and holding; main\_simulation\_focus: servo torque and heating, 4-bar link motion, pin-joint contact, aluminum finger deflection, force-sensor response, and copper harness flexing during repeated pick-and-place work.\strut
\end{minipage} & Strong repeated operation scenario \\
\begin{minipage}[t]{\linewidth}\raggedright
M02\\
Pilot candidates: 15\strut
\end{minipage} & \begin{minipage}[t]{\linewidth}\raggedright
\textbf{Operator reaches between the fingers to clear a jam while the gripper is powered}\\
\strut \\
During setup or production, a small component becomes wedged between the gripper fingers or caught near a 4-bar link. Instead of isolating power, the operator pauses the robot and reaches into the finger area to pull or twist the part free while the servo and control system remain energized. A jog command, restart command, sensor error, or unintended control actuation can cause the fingers or linkage to move while the operator\textquotesingle s hand or tool is in the hazard zone. Resulting operating conditions include: obstruction\_thickness: 5-15 mm; grip\_force: 10-60 N; servo\_torque: 0.5-2 N\ensuremath{\cdot}m; manual\_pull\_force: 50-150 N; ambient\_temperature: 20-35 \ensuremath{^\circ}C. Simulation should evaluate pinch forces at the fingers, link motion near fixed base features, pin joint reactions during a jam, force sensor response delay, and whether torque limiting prevents injurious motion.\strut
\end{minipage} & Strong powered intervention scenario \\
\begin{minipage}[t]{\linewidth}\raggedright
M03\\
Pilot candidates: 15\strut
\end{minipage} & \begin{minipage}[t]{\linewidth}\raggedright
\textbf{Technician drops the gripper while carrying it to a robot cell}\\
\strut \\
During installation, replacement, or maintenance, a technician carries the gripper assembly from a workbench or cart to the robot cell while holding the base frame, end effector connector, or motor mount area. The gripper slips from the technician\textquotesingle s hand and lands on a concrete floor or steel machine table, possibly finger-first or on a base-frame corner. Resulting operating conditions include: drop\_height: 0.8-1.2 m; estimated\_mass: 0.5-2 kg; impact\_energy: 4-24 J; impact\_surface\_temperature: 15-30 \ensuremath{^\circ}C; impact\_duration: 2-10 ms; possible\_deceleration: 50-300 g. Simulation should evaluate impact damage risk to aluminum fingers and links, pin joint misalignment, servo motor and bracket shock, force sensor calibration shift, end effector connector distortion, and strain in the copper control wire harness.\strut
\end{minipage} & Strong accidental handling scenario \\
\begin{minipage}[t]{\linewidth}\raggedright
M04\\
Pilot candidates: 15\strut
\end{minipage} & \begin{minipage}[t]{\linewidth}\raggedright
\textbf{The gripper sits in warm humid air near a soldering line overnight}\\
\strut \\
After an electronics production shift, the robotic cell remains idle near a soldering, rework, or board-handling area. The gripper stays mounted on the robot while HVAC is reduced overnight. Warm humid air, flux mist, fine solder or board dust, and cleaning vapors settle on the aluminum links, steel pin joints, copper harness, force sensor, and servo motor casing. Condensation can form on cooler metal surfaces when the plant temperature changes before the next shift. Consequence operating conditions include: ambient\_temperature\_cycle: 18\ensuremath{^\circ}C to 45\ensuremath{^\circ}C; relative\_humidity: 70\% to 95\%; idle\_exposure\_duration: 8 h to 72 h; contaminants: flux aerosol, dust, cleaning vapor, and light moisture film; standby\_voltage\_range: 5 V to 24 V if control electronics remain powered; main\_simulation\_focus: corrosion risk at aluminum-steel-copper interfaces, increased joint friction after residue buildup, moisture effects on connector insulation, force-sensor drift, servo heat dissipation in warm air, and changes in gripping repeatability after environmental exposure.\strut
\end{minipage} & Relevant exposure; powered state dependent \\
\end{longtable}
\endgroup

\Needspace{7\baselineskip}
Table C4. Frozen gripper reference requirements.

\begingroup
\small
\setlength{\tabcolsep}{3pt}
\renewcommand{\arraystretch}{1.12}
\begin{longtable}[]{@{}
  >{\raggedright\arraybackslash}p{(\columnwidth - 4\tabcolsep) * \real{0.1692}}
  >{\raggedright\arraybackslash}p{(\columnwidth - 4\tabcolsep) * \real{0.6231}}
  >{\raggedright\arraybackslash}p{(\columnwidth - 4\tabcolsep) * \real{0.2077}}@{}}
\toprule\noalign{}
\begin{minipage}[b]{\linewidth}\raggedright
\textbf{Reference and pilot cluster size}
\end{minipage} & \begin{minipage}[b]{\linewidth}\raggedright
\textbf{Exact reference requirement}
\end{minipage} & \begin{minipage}[b]{\linewidth}\raggedright
\textbf{Assessment}
\end{minipage} \\
\midrule\noalign{}
\endhead
\bottomrule\noalign{}
\endlastfoot
\begin{minipage}[t]{\linewidth}\raggedright
M01\_RM01\\
n = 15\strut
\end{minipage} & The aluminum fingers and links, steel pins, servo mount and robot attachment shall withstand combined gripping reactions, servo torque, workpiece weight and motion-induced inertial loads during repeated pick-and-place without yielding, fatigue cracking or joint loosening, while resisting elastic deflection and pin-joint wear that would impair finger alignment and placement repeatability. & Strong structural reference \\
\begin{minipage}[t]{\linewidth}\raggedright
M01\_RM02\\
n = 15\strut
\end{minipage} & Dissipate heat generated by the servo, force sensor, and associated electronics during repeated actuation and holding while maintaining actuator torque capability, sensor stability, harness insulation integrity, and linkage freedom of motion in the production-cell ambient environment. & Strong thermal reference \\
\begin{minipage}[t]{\linewidth}\raggedright
M01\_RM03\\
n = 15\strut
\end{minipage} & Maintain controlled contact conditions at the fingers, pin joints, and robot mounting interfaces during repeated four-bar motion so workpieces are gripped without slip or local damage and mechanism clearances remain free from harmful wear, fretting, binding, or backlash. & Relevant contact and wear reference \\
\begin{minipage}[t]{\linewidth}\raggedright
M01\_RM04\\
n = 15\strut
\end{minipage} & The gripper, as integrated into the robot cell, shall prevent operator exposure to hazardous finger and linkage motion during supervision and job adjustment, including motion before a protective stop is complete, and prevent unexpected restart while access is permitted; the protective response shall not create a hazardous release or ejection of the held workpiece. & Strong safety reference; integration dependent \\
\begin{minipage}[t]{\linewidth}\raggedright
M02\_RM01\\
n = 35\strut
\end{minipage} & Prevent hazardous motion of gripper fingers or linkage during unintended control actuation or sensor errors while an operator is in the hazard zone. & Strong motion safety reference \\
\begin{minipage}[t]{\linewidth}\raggedright
M02\_RM02\\
n = 17\strut
\end{minipage} & Maintain structural integrity, alignment, and intended degrees of freedom of the fingers, 4-bar links, pin joints, fasteners, and base mounts under combined actuator loading, jam reaction loading, and manual pulling or twisting during powered jam clearing. & Strong structural reference \\
\begin{minipage}[t]{\linewidth}\raggedright
M02\_RM03\\
n = 3\strut
\end{minipage} & Detect and halt unintended motion caused by control system faults or sensor delays during jam-clearing operations. & Relevant control mechanism; partly nested \\
\begin{minipage}[t]{\linewidth}\raggedright
M02\_RM04\\
n = 5\strut
\end{minipage} & The gripper shall dissipate or safely restrain mechanical energy stored by servo loading and manual pulling or twisting during a jam, so that protective stopping or sudden obstruction release does not produce hazardous snapback, uncontrolled finger or linkage travel, or hazardous ejection of the component or clearing tool. & Strong stored energy safety reference \\
\begin{minipage}[t]{\linewidth}\raggedright
M03\_RM01\\
n = 46\strut
\end{minipage} & The steel pin joints, servo motor and bracket, and end effector connector shall withstand impact-transmitted shock and relative component motion while preserving component retention, functional alignment, and motion transmission, so that finger articulation, servo actuation, and secure robot-interface mating remain functional after the drop. & Relevant impact; survival qualified \\
\begin{minipage}[t]{\linewidth}\raggedright
M03\_RM02\\
n = 7\strut
\end{minipage} & The copper control-wire harness and its terminations shall withstand impact-induced tension, bending, pinching and relative component displacement while preserving conductor continuity, insulation integrity and termination retention, preventing damaged wiring from causing unreliable control signals or unintended actuation upon reconnection. & Strong harness safety reference \\
\begin{minipage}[t]{\linewidth}\raggedright
M03\_RM03\\
n = 6\strut
\end{minipage} & Ensure post-drop damage does not create hazardous sharp edges, loose fragments, uncontrolled moving parts, or hidden unsafe states, and that damage affecting safe operation is inspectable before the gripper is returned to service. & Relevant safety outcome; partly overlapping \\
\begin{minipage}[t]{\linewidth}\raggedright
M03\_RM04\\
n = 1\strut
\end{minipage} & Resist surface damage such as scratches, dents, or cracks on aluminum components when dropped onto hard surfaces. & Relevant damage; scope qualified \\
\begin{minipage}[t]{\linewidth}\raggedright
M04\_RM01\\
n = 15\strut
\end{minipage} & Resist atmospheric and galvanic corrosion at aluminum, steel, and copper interfaces when exposed to warm humid contaminated air, flux aerosol, cleaning vapors, fine particulate residue, and condensation. & Strong environmental reference \\
\begin{minipage}[t]{\linewidth}\raggedright
M04\_RM02\\
n = 15\strut
\end{minipage} & Maintain pin-joint mobility, intended friction behavior, mechanical clearance, and gripping repeatability after exposure to moisture films, flux residue, solder or board dust, cleaning-vapor deposits, and corrosion products on moving interfaces. & Strong functional reference \\
\begin{minipage}[t]{\linewidth}\raggedright
M04\_RM03\\
n = 15\strut
\end{minipage} & Maintain servo motor and control-electronics heat dissipation and thermal stability in warm, humid, reduced-airflow idle conditions, including when surface contamination alters convection or traps moisture. & Relevant thermal objective; standby dependent \\
\begin{minipage}[t]{\linewidth}\raggedright
M04\_RM04\\
n = 15\strut
\end{minipage} & Maintain electrical insulation, connector sealing, grounding integrity, and signal integrity of the powered harness, force sensor, servo, and control interfaces when exposed to humid air, condensation, conductive or ionic residues, dust, and cleaning vapors. & Relevant electrical objective; design dependent \\
\end{longtable}
\endgroup

\clearpage
\hypertarget{appendix-d-mathematical-formulations-of-evaluation-methods}{%
\Needspace{12\baselineskip}\section*{Appendix D Mathematical formulations of evaluation methods}\label{appendix-d-mathematical-formulations-of-evaluation-methods}}

Appendix D defines the semantic measurements used in Section~\ref{sec:semantic-consistency-reference-correspondence}, the architectural contrasts in Section~\ref{sec:upstream-variation-architectural-choices}, and the accuracy summaries and statistical comparisons in Section~\ref{sec:accuracy-evidence-statistical-comparison}. Methodological limitations are collected in Section~\ref{sec:discussion-5-4}.

\hypertarget{d.1-semantic-representation-reference-construction-and-calibration}{}
\subsection*{D.1 Semantic representation, reference construction and calibration}
\label{d.1-semantic-representation-reference-construction-and-calibration}

Generated and reference texts use \texttt{text-embedding-3-large} embeddings with 3{,}072 dimensions. Nonzero vectors are normalised to unit length, allowing cosine similarity to be calculated by their dot product. Appendix~D.2.1 defines this comparison. The pilot inputs used for reference selection and threshold calibration are separate from the main evaluation inputs. Scenario PCA plots use the raw cached embeddings.

Each product's scenario pilot pool contains sixty records, with fifteen in each lifecycle category. Within each category, the medoid is the record with the highest mean cosine similarity to the candidate group, including itself. Approximately tied means are resolved by the lowest entity index, with identifiers ordered lexicographically by the embedding loader. M01--M04 denote normal operation, misuse, accidental handling and environmental exposure, respectively. Tables~C1 and C3 list the selected scenario statements.

Requirement references come from isolated pilot outputs generated from the frozen scenario medoids. Each lifecycle category contains sixty requirements: three models, five pilot variants and four requirements per variant, giving 240 requirements per product. Average-linkage clustering is applied separately within each category. At each step, the pair of clusters with the greatest mean inter-cluster cosine similarity is merged; ties are resolved by the lowest cluster-pair index. Merging stops at four clusters per category. Their medoids form the sixteen requirement references listed, with pilot cluster sizes, in Tables~C2 and C4.

Threshold calibration uses pilot text pairs labelled by the SMEs. For each candidate threshold, a pair is classified as expressing the same concept when its cosine similarity is at or above that threshold. Candidate thresholds are the midpoints between adjacent distinct sorted similarities, together with $-1$ and $+1$ to cover the score range.

We select the candidate with the highest F1 score, treating ``same concept'' as the positive class. F1 combines correct same-concept decisions with the two types of matching error:
\[
F_1=\frac{2TP}{2TP+FP+FN}.
\]
Here, $TP$ counts pairs that both the SME and the matching rule classify as the same concept; $FP$ counts pairs classified as the same concept only by the rule; and $FN$ counts pairs classified as the same concept only by the SME.

If several candidates have the same F1 score, we prefer the threshold whose predicted same-concept pairs have the highest proportion confirmed by the SME. Any remaining tie is resolved by choosing the higher threshold.

Table~\ref{tab:locked-semantic-thresholds} reports the selected thresholds and calibration F1 scores. Appendix~E retains the underlying confusion-matrix counts. These scores describe performance on the pairs used to select the threshold; they are not an independent validation of the matching rule or an assessment of engineering correctness.

\hypertarget{d.2-reference-alignment-and-coverage}{%
\Needspace{12\baselineskip}
\subsection*{\texorpdfstring{D.2 Reference alignment and coverage }{D.2 Reference alignment and coverage }}\label{d.2-reference-alignment-and-coverage}}

\hypertarget{d.2.1-entity-records-admissibility-and-alignment}{%
\Needspace{12\baselineskip}
\subsubsection*{D.2.1 Entity records, admissibility and alignment}\label{d.2.1-entity-records-admissibility-and-alignment}}

For trial \(k\), let \(G_{k} = \left( g_{k1},\ldots,g_{kn_{k}} \right)\) contain \(n_{k}\) generated records, retain repeated text as separate records, and let \(R = \{ r_{1},\ldots,r_{m}\}\) be the reference set, with \(m > 0\). Entity \(g_{ki}\) can match references in \(R_{ki} \subseteq R\), as defined by the compatibility rules. Denominator \(m\) counts the full reference inventory for the evaluation scope.

Compatibility is a restriction on eligible generated--reference pairs, applied before the similarity threshold. It specifies the reference subset for each entity; it does not establish semantic equivalence or engineering correctness.

For scenarios, the generated category label is canonicalized by ordered substring matching to one of four lifecycle categories: normal operation, misuse, accidental, or environmental exposure. The four frozen scenario medoids' category labels are canonicalized in the same way, and compatibility requires equality of those keys. Because there is one frozen medoid per category, the four canonical categories correspond one-to-one to M01--M04. Each generated scenario must map to exactly one reference. This is a bijection between category keys and reference labels; it does not require every trial to contain four different generated categories. Embeddings do not determine this category assignment. Cosine similarity subsequently determines whether the compatible pair meets the admissibility threshold.

For end-to-end requirements, the comparison pool is inherited from the parent scenario. The parent identifier links the requirement to its scenario, whose assigned lifecycle category determines the eligible frozen requirement references. In isolated generation, the supplied frozen scenario directly supplies that category. Each category contains four frozen requirement references. Every generated requirement--reference pair within the same category is compatible; pairs belonging to different categories are excluded. The compatibility mask is therefore all ones within each category block and zero across blocks. Missing parent-category assignments are treated as errors rather than inferred from the requirement text.

A requirement's own category field does not select the reference pool. That field contributes to the canonical text used for embedding and to the assessor's category-correctness criterion. Consequently, it can affect the within-pool similarity score or rubric assessment without changing the requirement's inherited pool. These four lifecycle categories are distinct from the reviewed primary requirement families used to describe engineering obligations.

For a scenario, the compatible subset contains one reference; for a requirement, it contains the four references in the inherited family. Reference-coverage fractions nevertheless use the complete frozen inventory for their scope: four scenario medoids or sixteen requirement medoids. Compatibility and threshold admissibility remain separate tests, as expressed in Eq. (D.2).

Result provenance. The retained end-to-end tables and figures were calculated from archived exports that assigned requirement pools using the parent's highest-cosine scenario medoid. These stored assignments differ from the category-based mapping for one of 600 juicer scenarios and five of 600 gripper scenarios. The juicer discrepancy explains the P042 allocation in Fig.~\ref{fig:Fig10}. The archived requirement matrices include only the original family blocks, so they cannot reconstruct scores against the newly eligible references. Reported end-to-end reference metrics and requirement-family counts therefore remain conditional on their archived parent assignments; they are not recalculated category-based outcomes.

Let \(\mathbf{x}_{ki} = \phi\left( g_{ki} \right)\) and \(\mathbf{v}_{j} = \phi\left( r_{j} \right)\) be the embeddings of entity \(g_{ki}\) and reference \(r_{j},\) respectively. The shared function \(\phi( \cdot )\) produces real column vectors of the same dimension. For nonzero vectors, Eq. (D.1) defines cosine similarity:

\begin{equation}
\tag{D.1}
\fitmath{s_{kij} = \frac{\left( \mathbf{x}_{ki} \right)^{T}\mathbf{v}_{j}}{\parallel \mathbf{x}_{ki} \parallel_{2}\, \parallel \mathbf{v}_{j} \parallel_{2}}.}
\end{equation}

Here, \(T\) denotes transpose and \(\parallel \cdot \parallel_{2}\) the Euclidean norm; \(k\), \(i\) and \(j\) index the trial, generated record and reference.

A generated--reference pair is admissible when the reference is compatible with the entity and their similarity meets the threshold \(\tau\), fixed before evaluation as specified in Table~\ref{tab:locked-semantic-thresholds} (Eq. (D.2)):

\begin{equation}
\tag{D.2}
\fitmath{e_{kij} = \mathbf{1}\left\{ r_{j} \in R_{ki}\ \text{and}\ s_{kij} \geq \tau \right\}.}
\end{equation}

Here, \(\mathbf{1}\{ \cdot \}\) equals one when the stated condition holds and zero otherwise. An entity is reference-aligned if it has at least one admissible reference match (Eq. (D.3)):

\begin{equation}
\tag{D.3}
\fitmath{a_{ki} = \mathbf{1}\left\{ \sum_{j = 1}^{m}e_{kij} > 0 \right\},\quad\quad S_{k} = \sum_{i = 1}^{n_{k}}a_{ki}.}
\end{equation}

For \(n_{k} > 0\), entity alignment and its complement, the \emph{off-reference fraction}, are defined in Eq. (D.4):

\begin{equation}
\tag{D.4}
\fitmath{A_{k} = \frac{S_{k}}{n_{k}},\quad\quad Q_{k} = 1 - A_{k}.}
\end{equation}

Several generated entities can match the same reference. High entity alignment therefore need not imply broad reference coverage.

\hypertarget{d.2.2-reference-coverage-and-one-to-one-matching}{%
\Needspace{12\baselineskip}
\subsubsection*{D.2.2 Reference coverage and one-to-one matching}\label{d.2.2-reference-coverage-and-one-to-one-matching}}

All coverage measures use the same admissible pairs. Nearest-medoid occupancy counts references selected by nearest assignment; threshold-graph reach counts references with at least one admissible edge. Table D1 summarizes their denominators.

\Needspace{7\baselineskip}
Table D1. Mathematical definitions of reference-based metrics and denominators (summary of the measures in Table~\ref{tab:reference-based-metrics}).

\begingroup
\small
\setlength{\tabcolsep}{3pt}
\renewcommand{\arraystretch}{1.12}
\begin{longtable}[]{@{}
  >{\raggedright\arraybackslash}p{(\columnwidth - 6\tabcolsep) * \real{0.1663}}
  >{\raggedright\arraybackslash}p{(\columnwidth - 6\tabcolsep) * \real{0.3058}}
  >{\raggedright\arraybackslash}p{(\columnwidth - 6\tabcolsep) * \real{0.1810}}
  >{\raggedright\arraybackslash}p{(\columnwidth - 6\tabcolsep) * \real{0.3469}}@{}}
\toprule\noalign{}
\begin{minipage}[b]{\linewidth}\raggedright
\textbf{Measure}
\end{minipage} & \begin{minipage}[b]{\linewidth}\raggedright
\textbf{Counting rule within trial} \(k\)
\end{minipage} & \begin{minipage}[b]{\linewidth}\raggedright
\textbf{Reported fraction}
\end{minipage} & \begin{minipage}[b]{\linewidth}\raggedright
\textbf{Interpretation}
\end{minipage} \\
\midrule\noalign{}
\endhead
\bottomrule\noalign{}
\endlastfoot
Entity alignment & \(S_{k}\): generated entities with at least one admissible reference match. & \(A_{k} = S_{k}/n_{k}\)

Eq. (D.4) & Proportion of generated output aligned with the references \\
Off-reference fraction & \(n_{k} - S_{k}\) : generated entities without an admissible reference match. & \(Q_{k} = \frac{n_{k} - S_{k}}{n_{k}}\)

Eq. (D.4) & Proportion of generated output outside the reference-matching criterion. \\
Nearest-medoid occupancy & \(O_{k}\): distinct references selected as highest-similarity compatible matches (similarity \ensuremath{\geq} \ensuremath{\tau}) & \(C_{O,k\ } = \frac{O_{k}}{m}\)

Eq. (D.5) & Reference coverage under nearest assignment \\
Threshold-graph reach & \(H_{k}:\) distinct references with at least one compatible generated entity at similarity \ensuremath{\geq} \ensuremath{\tau} & \(C_{H,k} = \frac{H_{k}}{m}\)

Eq. (D.5) & Breadth of potential reference correspondence \\
One-to-one reference coverage & \(M_{k}\): largest number of admissible pairs with no repeated entity or reference & \(C_{M,k} = \frac{M_{k}}{m}\)

Eq. (D.5) & Reference concepts that can be represented simultaneously by distinct generated entities \\
\end{longtable}
\endgroup

The corresponding trial-level reference-coverage fractions are defined as:

\begin{equation}
\tag{D.5}
\fitmath{C_{O,k\ } = \frac{O_{k}}{m}, C_{M,k} = \frac{M_{k}}{m}, C_{H,k} = \frac{H_{k}}{m}}
\end{equation}

Nearest assignment selects each entity's highest-similarity compatible reference when similarity is \(\geq \tau\); occupancy counts the distinct selections. Graph reach counts all references with at least one compatible entity at similarity \(\geq \tau\). One entity can contribute to several reached references, but selects only one nearest reference.

One-to-one reference coverage uses maximum-cardinality bipartite matching. With binary assignment variables \(z_{kij}\), its primary objective is given by Eq. (D.6),

\begin{equation}
\tag{D.6}
\fitmath{M_{k} = \max_{\{ z_{kij}\}}\sum_{i = 1}^{n_{k}}{\sum_{j = 1}^{m}z_{kij}},}
\end{equation}

subject to the admissibility and endpoint constraints in Eq. (D.7):

\begin{equation}
\tag{D.7}
\fitmath{\begin{matrix}
z_{kij} \in \{ 0,1\},\quad z_{kij} \leq e_{kij} & \quad\quad\text{for all }i = 1,\ldots,n_{k},\ j = 1,\ldots,m, \\
\sum_{j = 1}^{m}z_{kij} \leq 1 & \quad\quad\text{for all }i = 1,\ldots,n_{k}, \\
\sum_{i = 1}^{n_{k}}z_{kij} \leq 1 & \quad\quad\text{for all }j = 1,\ldots,m.
\end{matrix}}
\end{equation}

Where:

\begin{itemize}
\item
  \emph{k} indexes trials;
\item
  \emph{n\textsubscript{k}} counts generated entities;
\item
  \emph{S\textsubscript{k}} counts aligned entities;
\item
  \emph{m} is the reference inventory size.
\end{itemize}

The constraints permit only admissible pairs and prevent endpoint reuse. The primary objective maximises the number of pairs. Total similarity can break ties between maximum-cardinality solutions without changing \(M_{k}\).

For counts computed on the same admissibility graph, the bounds in Eq. (D.8) hold:

\begin{equation}
\tag{D.8}
\fitmath{0 \leq O_{k} \leq M_{k} \leq H_{k} \leq m,\ \ \ \ \ \ \ M_{k} \leq S_{k} \leq n_{k}.}
\end{equation}

Accordingly, the fraction bounds in Eq. (D.9) hold:

\begin{equation}
\tag{D.9}
\fitmath{0 \leq C_{O,k} \leq C_{M,k} \leq C_{H,k} \leq 1.}
\end{equation}

All three coverage fractions use denominator \(m\). Entity alignment uses \(n_{k}\), so the additional bound, valid for \(n_{k} > 0\), is given in Eq. (D.10):

\begin{equation}
\tag{D.10}
\fitmath{C_{M,k} \leq \frac{n_{k}}{m}A_{k}.}
\end{equation}

When \(n_{k} = m\), this reduces to \(C_{M,k} \leq A_{k}\). Even then, there is no universal ordering between \(A_{k}\) and \(C_{H,k}\).

Maximising total similarity before rejecting below-threshold pairs can retain fewer admissible pairs than maximum-cardinality matching. Where reported, this earlier assignment rule is identified as a historical measure.

\hypertarget{d.2.3-scenario-coverage-and-off-reference-trial-outcomes}{%
\Needspace{12\baselineskip}
\subsubsection*{D.2.3 Scenario coverage and off-reference trial outcomes}\label{d.2.3-scenario-coverage-and-off-reference-trial-outcomes}}

The scenario outcome reported as exact nearest coverage requires \(n_{k} = m = O_{k} = 4\): four generated scenarios must select four distinct admissible reference medoids, with no repeated reference selection or off-reference scenario. This trial outcome uses nearest assignment, whereas maximum-cardinality one-to-one coverage is reported separately.

For a nonempty trial, the binary indicator in Eq. (D.11) records whether at least one generated entity has no admissible reference match:

\begin{equation}
\tag{D.11}
\fitmath{V_{k} = 1\left\{ S_{k} < n_{k} \right\}.}
\end{equation}

The indicator records whether off-reference output is present, rather than its count or engineering severity. Empty-output trials are excluded from the reported analysis.

\hypertarget{d.2.4-trial-and-entity-aggregation}{%
\Needspace{12\baselineskip}
\subsubsection*{D.2.4 Trial and entity aggregation}\label{d.2.4-trial-and-entity-aggregation}}

For \(T \geq 1\) included trials indexed by \(k = 1,\ldots,T\), coverage is calculated against the same reference inventory within each trial and averaged using Eq. (D.12):

\begin{equation}
\tag{D.12}
\fitmath{\begin{matrix}
{\overline{C}}_{O} & = \frac{1}{T}\sum_{k = 1}^{T}\frac{O_{k}}{m}, \\
{\overline{C}}_{M} & = \frac{1}{T}\sum_{k = 1}^{T}\frac{M_{k}}{m}, \\
{\overline{C}}_{H} & = \frac{1}{T}\sum_{k = 1}^{T}\frac{H_{k}}{m}.
\end{matrix}}
\end{equation}

Provided \(\sum_{k = 1}^{T}n_{k} > 0\), the pooled entity-alignment fraction is given by Eq. (D.13):

\begin{equation}
\tag{D.13}
\fitmath{A_{pooled} = \frac{\sum_{k = 1}^{T}S_{k}}{\sum_{k = 1}^{T}n_{k}}.}
\end{equation}

When all trials have \(n_{k} > 0\), pooled alignment is the entity-count-weighted mean of trial alignments. It equals the unweighted mean \(T^{- 1}\sum_{k = 1}^{T}A_{k}\) for equal trial sizes. Fifty trials with sixteen requirements give a pooled denominator of 800. Coverage counts references separately within each trial; matching is not performed once over pooled outputs.

\hypertarget{d.3-automatic-clustering-and-richness-estimates}{%
\Needspace{12\baselineskip}
\subsection*{D.3 Automatic clustering and richness estimates}\label{d.3-automatic-clustering-and-richness-estimates}}

\hypertarget{d.3.1-average-link-clustering-and-threshold-cuts}{%
\Needspace{12\baselineskip}
\subsubsection*{D.3.1 Average-link clustering and threshold cuts}\label{d.3.1-average-link-clustering-and-threshold-cuts}}

Automatic clustering groups generated concepts without using the reference inventory. Average-linkage hierarchical agglomerative clustering with cosine distance runs separately by product, entity type, model and generation scope \parencite{scipy2026linkage}. For clusters \(A\) and \(B\), Eq. (D.14) defines their average-link distance:

\begin{equation}
\tag{D.14}
\fitmath{d(A,B) = \frac{1}{|A|\,|B|}\sum_{u \in A}^{}{\sum_{v \in B}^{}\left( 1 - s(u,v) \right)},}
\end{equation}

Here, \(s(u,v)\) is entity-to-entity cosine similarity. The cut distance is \(1 - \tau_{cl}\), where \(\tau_{cl}\) is the calibrated clustering threshold. This threshold and the generated--reference threshold \(\tau\) have distinct roles; the baseline analysis uses the product-specific calibrated values for both. The pairwise-equivalence limitation of an average-link cut is discussed in Section~\ref{sec:discussion-5-4}.

\hypertarget{d.3.2-cluster-frequencies-chao1-and-goodturing-estimates}{%
\Needspace{12\baselineskip}
\subsubsection*{D.3.2 Cluster frequencies, Chao1 and Good--Turing estimates}\label{d.3.2-cluster-frequencies-chao1-and-goodturing-estimates}}

For a given evaluation stratum, let \(S_{obs}\) be the number of observed clusters, \(c_{h}\) the number of entities in cluster \(h\), and \(N = \sum_{h = 1}^{S_{obs}}c_{h}\) the total entity count. Define the frequency counts as:

\begin{equation}
\tag{D.15}
\fitmath{f_{a} = \sum_{h = 1}^{S_{obs}}\mathbf{1}\{ c_{h} = a\},}
\end{equation}

Here, \(f_{1}\) and \(f_{2}\) count singleton and doubleton clusters. These frequency counts and the richness estimates below concern the historical automatic HAC partitions, not the reviewed primary-family taxonomy.

The following equation gives the simplified bias-corrected Chao1 definition \parencite{pan2009sharedspecies}:

\begin{equation}
\tag{D.16}
\fitmath{{\widehat{S}}_{Chao1} = S_{obs} + \frac{f_{1}\left( f_{1} - 1 \right)}{2\left( f_{2} + 1 \right)}.}
\end{equation}

Equation (D.16) is defined when \(f_{2} = 0\) and omits the finite-sample multiplier \((N - 1)/N\) in Pan et al. \parencite{pan2009sharedspecies}. The supplied statistics.richness implementation uses this simplified bias-corrected convention for the reported automatic-HAC estimates. Equation (D.17) gives the Good--Turing unseen-mass estimate \parencite{good1953populationfrequencies}:

\begin{equation}
\tag{D.17}
\fitmath{{\widehat{p}}_{0} = \frac{f_{1}}{N},\quad\quad N > 0.}
\end{equation}

Equation (D.17) estimates unseen probability mass under the category-sampling model. Its interpretation and the assumptions of both abundance estimators are discussed in Section~\ref{sec:discussion-5-4}.

\hypertarget{d.4-architectural-factorial-contrasts}{%
\Needspace{12\baselineskip}
\subsection*{\texorpdfstring{D.4 Architectural factorial contrasts }{D.4 Architectural factorial contrasts }}\label{d.4-architectural-factorial-contrasts}}

The \(2 \times 2\) experiment crosses call structure (per-scenario versus joint) with retrieval (RAG). Per-scenario configurations make four calls requesting four requirements each; joint configurations request sixteen requirements from all four scenarios in one call. All configurations request sixteen requirements per trial. Call structure concerns how requirement generation is divided into calls, not iterative refinement, the return route in Fig.~\ref{fig:workflow-overview} or HITL review.

Let \(Y_{k,lr}\) be a trial-level outcome for paired trial \(k\), with call-structure state \(l \in \{ 0,1\}\) (\(l = 1\) per-scenario, \(l = 0\) joint) and retrieval state \(r \in \{ 0,1\}\). For \(T\) included complete paired trials, the \emph{configuration mean} is defined by:

\begin{equation}
\tag{D.18}
\fitmath{{\widehat{\mu}}_{lr} = \frac{1}{T}\sum_{k = 1}^{T}Y_{k,lr}.}
\end{equation}

The estimated average call-structure effect, average retrieval effect and interaction are given by Eqs. (D.19), (D.20) and (D.21), respectively:

\begin{equation}
\tag{D.19}
\fitmath{{\widehat{\Delta}}_{L} = \frac{\left( {\widehat{\mu}}_{11} - {\widehat{\mu}}_{01} \right) + \left( {\widehat{\mu}}_{10} - {\widehat{\mu}}_{00} \right)}{2},}
\end{equation}

\begin{equation}
\tag{D.20}
\fitmath{{\widehat{\Delta}}_{R} = \frac{\left( {\widehat{\mu}}_{11} - {\widehat{\mu}}_{10} \right) + \left( {\widehat{\mu}}_{01} - {\widehat{\mu}}_{00} \right)}{2},}
\end{equation}

\begin{equation}
\tag{D.21}
\fitmath{{\widehat{\Delta}}_{LR} = \left( {\widehat{\mu}}_{11} - {\widehat{\mu}}_{10} \right) - \left( {\widehat{\mu}}_{01} - {\widehat{\mu}}_{00} \right).}
\end{equation}

The interaction measures the change in retrieval effect under per-scenario rather than joint calls. A positive coverage interaction means retrieval is more beneficial, or less detrimental, under per-scenario calls. The preferred sign depends on the outcome: higher coverage or rubric scores, but lower off-reference fractions under the reference-matching objective.

Effect estimates retain trial pairing. Section~\ref{sec:accuracy-evidence-statistical-comparison} describes uncertainty and multiplicity. One configuration-level corpus richness count is not a trial-level outcome; the reported trial-family contrasts use the retained family labels.

\hypertarget{d.5-rubric-summaries-paired-contrasts-and-rating-agreement}{%
\Needspace{12\baselineskip}
\subsection*{\texorpdfstring{D.5 Rubric summaries, paired contrasts and rating agreement }{D.5 Rubric summaries, paired contrasts and rating agreement }}\label{d.5-rubric-summaries-paired-contrasts-and-rating-agreement}}

Let \(A_t^{SC}\) and \(A_t^{AG}\) be the exported normalised trial scores for the single-call and agentic arms for an overall, scenario or requirement endpoint. Equation (D.22) defines the difference for each of N = 50 paired trials and its mean. The stored contrasts are reported directly because subtracting rounded arm means can give a different displayed value. Scores range from 0 to 1.

\begin{equation}
\tag{D.22}
\fitmath{\delta_{t}\  = \ A_{t}^{SC}\  - \ A_{t}^{AG}\ ,\ \ \ \ \ \overline{\delta}\  = \ \frac{1}{N}\sum_{t\  = \ 1}^{N}\delta_{t}}
\end{equation}

The agreement measures below compare paired human and assessor ratings; they do not quantify the workflow-score contrast.

For \(P > 0\) complete SME--assessor rating pairs on a criterion, let \(a_{q},b_{q} \in \{ 0,1,2\}\) denote the paired ratings for pair \(q\). Equation (D.23) defines exact agreement and agreement within one rubric category:

\begin{equation}
\tag{D.23}
\fitmath{E_{exact} = \frac{1}{P}\sum_{q = 1}^{P}\mathbf{1}\{ a_{q} = b_{q}\},\quad\quad E_{adjacent} = \frac{1}{P}\sum_{q = 1}^{P}\mathbf{1}\{\left| a_{q} - b_{q} \right| \leq 1\}.}
\end{equation}

Agreement within one category counts score differences of zero or one; on the 0--2 rubric, only a 0-versus-2 pair fails this condition.

Each criterion uses its own complete rating pairs, without imputing missing scores. Equations (D.23) and (D.24) define the reported agreement summaries and rating differences; Table D2 also gives the marginal counts at each rubric score.

For the signed diagnostics, \(a_{q}\) denotes the GPT-6-ASTRA-max score and \(b_{q}\) the SME score for complete pair q on a criterion. MAE and the signed mean difference are defined in Eq. (D.24):

\begin{equation}
\tag{D.24}
\fitmath{MAE = \frac{1}{P}\sum_{q = 1}^{P}\left| a_{q} - b_{q} \right|,\ \ \ \ \ Bias = \frac{1}{P}\sum_{q = 1}^{P}\left( a_{q} - b_{q} \right)}
\end{equation}

MAE and signed mean difference are expressed in 0--2 rubric points. MAE summarizes disagreement magnitude, while the signed mean indicates whether the assessor generally assigns higher or lower scores than the SME; positive values indicate higher assessor scores. Opposite signed differences can cancel, so the signed mean is interpreted alongside MAE and the score distributions.

Table D2 reports five requirement criteria, each with P = 53 complete pairs. Scores are 0 (fails), 1 (partly meets) or 2 (fully meets). Simulatability concerns translation into an analysis output or acceptance check, irrespective of solver availability. Priority sanity appears in the automated six-criterion assessment but not this agreement export.

\Needspace{7\baselineskip}
Table D2. Requirement-level agreement between the SME and GPT-6-ASTRA-max. Marginals list counts at scores 0 / 1 / 2. Agreement cells report count out of 53 and percentage; MAE and bias are in rubric points. Bias is assessor minus SME.

\begingroup
\footnotesize
\setlength{\tabcolsep}{3pt}
\renewcommand{\arraystretch}{1.12}
\begin{longtable}[]{@{}
  >{\raggedright\arraybackslash}p{(\columnwidth - 12\tabcolsep) * \real{0.2400}}
  >{\raggedright\arraybackslash}p{(\columnwidth - 12\tabcolsep) * \real{0.1277}}
  >{\raggedright\arraybackslash}p{(\columnwidth - 12\tabcolsep) * \real{0.1277}}
  >{\raggedright\arraybackslash}p{(\columnwidth - 12\tabcolsep) * \real{0.1400}}
  >{\raggedright\arraybackslash}p{(\columnwidth - 12\tabcolsep) * \real{0.1400}}
  >{\raggedright\arraybackslash}p{(\columnwidth - 12\tabcolsep) * \real{0.1046}}
  >{\raggedright\arraybackslash}p{(\columnwidth - 12\tabcolsep) * \real{0.1200}}@{}}
\toprule\noalign{}
\begin{minipage}[b]{\linewidth}\raggedright
\textbf{Criterion}
\end{minipage} & \begin{minipage}[b]{\linewidth}\raggedright
\textbf{Assessor\\
0 / 1 / 2}\strut
\end{minipage} & \begin{minipage}[b]{\linewidth}\raggedright
\textbf{SME\\
0 / 1 / 2}\strut
\end{minipage} & \begin{minipage}[b]{\linewidth}\raggedright
\textbf{Exact\\
n (\%)}\strut
\end{minipage} & \begin{minipage}[b]{\linewidth}\raggedright
\textbf{Within one\\
n (\%)}\strut
\end{minipage} & \begin{minipage}[b]{\linewidth}\raggedright
\textbf{MAE}
\end{minipage} & \begin{minipage}[b]{\linewidth}\raggedright
\textbf{Bias}
\end{minipage} \\
\midrule\noalign{}
\endhead
\bottomrule\noalign{}
\endlastfoot
Technical validity & 0 / 14 / 39 & 0 / 2 / 51 & 39 (73.6) & 53 (100.0) & 0.264 & \ensuremath{-}0.226 \\
Parent-scenario relevance & 0 / 0 / 53 & 2 / 5 / 46 & 46 (86.8) & 51 (96.2) & 0.170 & +0.170 \\
Category correctness & 0 / 2 / 51 & 2 / 14 / 37 & 38 (71.7) & 52 (98.1) & 0.302 & +0.302 \\
Failure-mode plausibility & 0 / 3 / 50 & 0 / 2 / 51 & 48 (90.6) & 53 (100.0) & 0.094 & \ensuremath{-}0.019 \\
Simulatability & 0 / 24 / 29 & 9 / 13 / 31 & 31 (58.5) & 52 (98.1) & 0.434 & +0.132 \\
\end{longtable}
\endgroup

Percentages are reconstructed from the unique integer counts consistent with the rounded source fractions; MAE and signed differences retain the three-decimal source values. The export was generated on 4 October 2026 from the stored September 2026 assessment. The five criteria describe the same 53 requirements.

\hypertarget{d.5.1-requirement-accuracy-in-factorial-and-combined-query-studies}{%
\Needspace{12\baselineskip}
\subsubsection*{D.5.1 Requirement accuracy in factorial and combined-query studies}\label{d.5.1-requirement-accuracy-in-factorial-and-combined-query-studies}}

Table D3 reports the percentage of requirements receiving score 2 (fully meets). Each criterion uses 800 requirements from 50 trials per configuration. The final row pools all six criteria, using 4,800 requirement--criterion ratings. It is not a percentage of requirements satisfying every criterion simultaneously. The underlying distributions contain no requirement score-0 ratings; remaining ratings are score 1 (partly meets). Percentage-point differences are based on the unrounded counts.

\Needspace{7\baselineskip}
Table D3. Fully satisfied requirement-criterion ratings in the juicer factorial and combined-query accuracy assessment. Generation labels state call structure and requirement-stage evidence provision; parent scenarios are shared. Percentages are rounded to two decimal places.

\begingroup
\footnotesize
\setlength{\tabcolsep}{3pt}
\renewcommand{\arraystretch}{1.12}
\begin{longtable}[]{@{}
  >{\raggedright\arraybackslash}p{(\columnwidth - 10\tabcolsep) * \real{0.2185}}
  >{\raggedright\arraybackslash}p{(\columnwidth - 10\tabcolsep) * \real{0.1538}}
  >{\raggedright\arraybackslash}p{(\columnwidth - 10\tabcolsep) * \real{0.1538}}
  >{\raggedright\arraybackslash}p{(\columnwidth - 10\tabcolsep) * \real{0.1692}}
  >{\raggedright\arraybackslash}p{(\columnwidth - 10\tabcolsep) * \real{0.1354}}
  >{\raggedright\arraybackslash}p{(\columnwidth - 10\tabcolsep) * \real{0.1692}}@{}}
\toprule\noalign{}
\begin{minipage}[b]{\linewidth}\raggedright
\textbf{Requirement criterion}
\end{minipage} & \begin{minipage}[b]{\linewidth}\raggedright
\textbf{Per-scenario calls\\
with RAG (L1R1)}\strut
\end{minipage} & \begin{minipage}[b]{\linewidth}\raggedright
\textbf{Per-scenario calls\\
without RAG (L1R0)}\strut
\end{minipage} & \begin{minipage}[b]{\linewidth}\raggedright
\textbf{Joint call with RAG\\
(L0R1)}\strut
\end{minipage} & \begin{minipage}[b]{\linewidth}\raggedright
\textbf{Joint call\\
without RAG (L0R0)}\strut
\end{minipage} & \begin{minipage}[b]{\linewidth}\raggedright
\textbf{Joint call with\\
combined-query RAG}\strut
\end{minipage} \\
\midrule\noalign{}
\endhead
\bottomrule\noalign{}
\endlastfoot
Technical validity & 89.13\% & 90.88\% & 89.13\% & 85.63\% & 88.50\% \\
Parent relevance & 100.00\% & 99.75\% & 100.00\% & 100.00\% & 100.00\% \\
Category correctness & 98.50\% & 99.25\% & 99.25\% & 99.25\% & 99.38\% \\
Failure-mode plausibility & 97.38\% & 97.63\% & 97.00\% & 97.00\% & 95.50\% \\
Priority sanity & 96.00\% & 97.63\% & 97.13\% & 98.13\% & 97.38\% \\
Simulatability & 58.00\% & 58.25\% & 58.13\% & 57.25\% & 58.00\% \\
\textbf{Across all six criteria} & \textbf{89.83\%} & \textbf{90.56\%} & \textbf{90.10\%} & \textbf{89.54\%} & \textbf{89.79\%} \\
\end{longtable}
\endgroup

The combined-query column is supplementary to the four-configuration factorial. Shared scenario ratings are excluded from this requirement-only table and from interpretation of requirement-generation effects. Table D3 reports full criterion satisfaction; its complementary percentage represents partial satisfaction because no score-0 ratings occur in these distributions.

\hypertarget{d.6-statistical-comparisons-resampling-and-sensitivity}{%
\Needspace{12\baselineskip}
\subsection*{D.6 Statistical comparisons, resampling and sensitivity}\label{d.6-statistical-comparisons-resampling-and-sensitivity}}

Comparisons are performed separately for each product, retaining the same trial identifier across models. Binary scenario outcomes use the any-off-reference indicator and exact nearest four-reference coverage defined in Appendix D.2. Cochran's Q compares the binary off-reference trial outcomes across the three models \parencite{cochran1950matched}. Reconstructed pairwise scenario comparisons use exact two-sided binomial McNemar tests, with Holm adjustment across the three model pairs within each product \parencite{mcnemar1947sampling, holm1979sequential}. Where there are no within-trial differences across models, counts and paired differences are reported instead of an undefined Cochran statistic.

Bootstrap comparisons resample complete trial-index blocks with replacement and apply the same selected indices to every group in a comparison, retaining all generated entities within each block. The end-to-end versus isolated comparison in Fig.~\ref{fig:Fig7} uses 10,000 percentile-bootstrap resamples of fifty blocks and pointwise 95\% intervals; common indices within each product retain all six model--scope combinations. The exploratory juicer factorial analysis of reviewed families uses 100,000 percentile-bootstrap resamples of fifty paired blocks, and pointwise 95\% intervals, with the four configurations retained together. The retained family labels are used to calculate richness for each sampled block; a single corpus-level family count per configuration is not treated as fifty replicate observations.

Factorial reference effects are calculated from the paired trial contrasts defined in Appendix D.4. Empirical 95\% intervals use 10,000 bootstrap draws of complete perturbation blocks. Two-sided sign-flip tests enumerate all sign assignments when at most twenty trial contrasts are nonzero; otherwise they use 100,000 Monte Carlo assignments with add-one p-values. These factorial intervals and p-values are unadjusted. The original single-call versus agentic accuracy comparison reproduces the stored normalized trial means, paired single-call-minus-agentic differences, 95\% bootstrap intervals and Wilcoxon p-values, while criterion-level means and contrasts are reported on the ordinal 0--2 scale. The additional five-configuration requirement assessment reports criterion score distributions and the equally weighted pooled full-score fraction; the reported paired-analysis finding is identified separately from those independently checked marginal counts.

Automatic-cluster sensitivity varies the locked cosine threshold by \ensuremath{\pm}0.01 and \ensuremath{\pm}0.02, compares average and complete linkage, and counts connected components of the entity-to-entity similarity graph. Edges connect generated entities whose cosine similarity meets the clustering threshold; complete linkage uses the largest within-cluster distance, whereas connected components permit chains of qualifying pairs. These comparisons use the same generated records and report cluster counts. Cross-product Spearman correlations summarize the rankings of the three model configurations for the reported automatic-clustering and reference outcomes.

Reference-set sensitivity compares the frozen sixteen juicer requirement medoids with three alternative inventories at the same full-precision threshold, 0.874759345. Each inventory is extracted from five isolated variants across the three models, giving 240 requirements, with average linkage producing four medoids within each of the four lifecycle categories.

\clearpage
\hypertarget{appendix-e-threshold-calibration-confusion-matrices}{%
\Needspace{12\baselineskip}
\section*{Appendix E Threshold calibration confusion matrices}\label{appendix-e-threshold-calibration-confusion-matrices}}

Rows show the SME classification; columns show the prediction at the locked product-specific cosine threshold. ``Same concept'' is the positive class. Similarity at or above the threshold predicts the same concept. These are calibration pairs used to derive Table~\ref{tab:locked-semantic-thresholds}.

\Needspace{7\baselineskip}
Table E1. Juicer scenario threshold-calibration confusion matrix (cosine threshold 0.877; 66 SME-labelled pairs).

\begingroup
\small
\setlength{\tabcolsep}{3pt}
\renewcommand{\arraystretch}{1.12}
\begin{longtable}[]{@{}
  >{\raggedright\arraybackslash}p{(\columnwidth - 6\tabcolsep) * \real{0.3077}}
  >{\raggedright\arraybackslash}p{(\columnwidth - 6\tabcolsep) * \real{0.2769}}
  >{\raggedright\arraybackslash}p{(\columnwidth - 6\tabcolsep) * \real{0.2769}}
  >{\raggedright\arraybackslash}p{(\columnwidth - 6\tabcolsep) * \real{0.1385}}@{}}
\toprule\noalign{}
\begin{minipage}[b]{\linewidth}\raggedright
\textbf{SME classification}
\end{minipage} & \begin{minipage}[b]{\linewidth}\raggedright
\textbf{Predicted same concept}
\end{minipage} & \begin{minipage}[b]{\linewidth}\raggedright
\textbf{Predicted different concepts}
\end{minipage} & \begin{minipage}[b]{\linewidth}\raggedright
\textbf{Total}
\end{minipage} \\
\midrule\noalign{}
\endhead
\bottomrule\noalign{}
\endlastfoot
Same concept & 20 & 4 & 24 \\
Different concepts & 2 & 40 & 42 \\
\textbf{Total} & \textbf{22} & \textbf{44} & \textbf{66} \\
\end{longtable}
\endgroup

\Needspace{7\baselineskip}
Table E2. Juicer requirement threshold-calibration confusion matrix (cosine threshold 0.875; 60 SME-labelled pairs).

\begingroup
\small
\setlength{\tabcolsep}{3pt}
\renewcommand{\arraystretch}{1.12}
\begin{longtable}[]{@{}
  >{\raggedright\arraybackslash}p{(\columnwidth - 6\tabcolsep) * \real{0.3077}}
  >{\raggedright\arraybackslash}p{(\columnwidth - 6\tabcolsep) * \real{0.2769}}
  >{\raggedright\arraybackslash}p{(\columnwidth - 6\tabcolsep) * \real{0.2769}}
  >{\raggedright\arraybackslash}p{(\columnwidth - 6\tabcolsep) * \real{0.1385}}@{}}
\toprule\noalign{}
\begin{minipage}[b]{\linewidth}\raggedright
\textbf{SME classification}
\end{minipage} & \begin{minipage}[b]{\linewidth}\raggedright
\textbf{Predicted same concept}
\end{minipage} & \begin{minipage}[b]{\linewidth}\raggedright
\textbf{Predicted different concepts}
\end{minipage} & \begin{minipage}[b]{\linewidth}\raggedright
\textbf{Total}
\end{minipage} \\
\midrule\noalign{}
\endhead
\bottomrule\noalign{}
\endlastfoot
Same concept & 21 & 3 & 24 \\
Different concepts & 2 & 34 & 36 \\
\textbf{Total} & \textbf{23} & \textbf{37} & \textbf{60} \\
\end{longtable}
\endgroup

\Needspace{7\baselineskip}
Table E3. Gripper scenario threshold-calibration confusion matrix (cosine threshold 0.850; 116 SME-labelled pairs).

\begingroup
\small
\setlength{\tabcolsep}{3pt}
\renewcommand{\arraystretch}{1.12}
\begin{longtable}[]{@{}
  >{\raggedright\arraybackslash}p{(\columnwidth - 6\tabcolsep) * \real{0.3077}}
  >{\raggedright\arraybackslash}p{(\columnwidth - 6\tabcolsep) * \real{0.2769}}
  >{\raggedright\arraybackslash}p{(\columnwidth - 6\tabcolsep) * \real{0.2769}}
  >{\raggedright\arraybackslash}p{(\columnwidth - 6\tabcolsep) * \real{0.1385}}@{}}
\toprule\noalign{}
\begin{minipage}[b]{\linewidth}\raggedright
\textbf{SME classification}
\end{minipage} & \begin{minipage}[b]{\linewidth}\raggedright
\textbf{Predicted same concept}
\end{minipage} & \begin{minipage}[b]{\linewidth}\raggedright
\textbf{Predicted different concepts}
\end{minipage} & \begin{minipage}[b]{\linewidth}\raggedright
\textbf{Total}
\end{minipage} \\
\midrule\noalign{}
\endhead
\bottomrule\noalign{}
\endlastfoot
Same concept & 25 & 6 & 31 \\
Different concepts & 1 & 84 & 85 \\
\textbf{Total} & \textbf{26} & \textbf{90} & \textbf{116} \\
\end{longtable}
\endgroup

\Needspace{7\baselineskip}
Table E4. Gripper requirement threshold-calibration confusion matrix (cosine threshold 0.879; 120 SME-labelled pairs).

\begingroup
\small
\setlength{\tabcolsep}{3pt}
\renewcommand{\arraystretch}{1.12}
\begin{longtable}[]{@{}
  >{\raggedright\arraybackslash}p{(\columnwidth - 6\tabcolsep) * \real{0.3077}}
  >{\raggedright\arraybackslash}p{(\columnwidth - 6\tabcolsep) * \real{0.2769}}
  >{\raggedright\arraybackslash}p{(\columnwidth - 6\tabcolsep) * \real{0.2769}}
  >{\raggedright\arraybackslash}p{(\columnwidth - 6\tabcolsep) * \real{0.1385}}@{}}
\toprule\noalign{}
\begin{minipage}[b]{\linewidth}\raggedright
\textbf{SME classification}
\end{minipage} & \begin{minipage}[b]{\linewidth}\raggedright
\textbf{Predicted same concept}
\end{minipage} & \begin{minipage}[b]{\linewidth}\raggedright
\textbf{Predicted different concepts}
\end{minipage} & \begin{minipage}[b]{\linewidth}\raggedright
\textbf{Total}
\end{minipage} \\
\midrule\noalign{}
\endhead
\bottomrule\noalign{}
\endlastfoot
Same concept & 23 & 3 & 26 \\
Different concepts & 0 & 94 & 94 \\
\textbf{Total} & \textbf{23} & \textbf{97} & \textbf{120} \\
\end{longtable}
\endgroup

\clearpage
\hypertarget{appendix-f-fusion-prototype-interface}{%
\Needspace{12\baselineskip}
\section*{Appendix F Fusion prototype interface}\label{appendix-f-fusion-prototype-interface}}

Figure F1 illustrates the implemented add-in within Autodesk Fusion. The CAD viewport and workflow panel remain visible together; an enlarged extract shows assembly synchronisation, session acceptance and parsed generation counts. The capture documents workflow initialisation for an industrial robot, rather than generated results or validation of the quantitative study cases.

\begin{figure}[H]
\centering
\includegraphics[width=\linewidth,height=0.64\textheight,keepaspectratio]{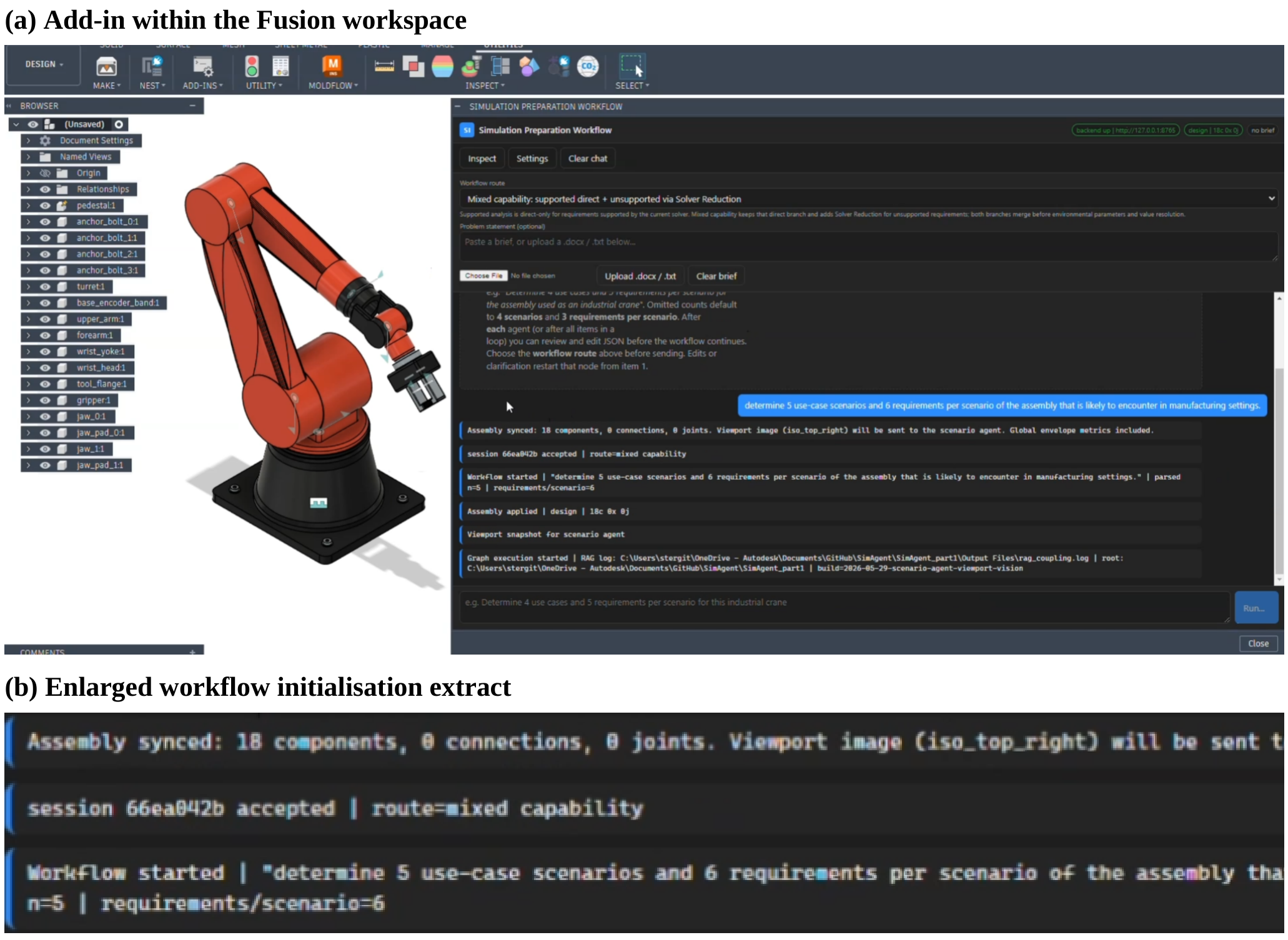}
\caption*{Fig. F1. Screen capture of the Fusion Simulation Preparation Workflow add-in. (a) Industrial-robot assembly beside the workflow route selector, task input and execution messages. (b) Enlarged initialisation log showing assembly synchronisation, an accepted session and the parsed request. This illustration requests five scenarios and six requirements per scenario; the controlled experiments use four scenarios and sixteen requirements per trial. The screenshot shows startup, not completed output or engineering validation.}
\label{Figures/FigF1.png}
\end{figure}

\clearpage
\hypertarget{appendix-g-workflow-agent-structure-and-outputs}{%
\Needspace{12\baselineskip}
\section*{Appendix G Workflow Agent Structure and Outputs}\label{appendix-g-workflow-agent-structure-and-outputs}}

This appendix describes the principal fields and nesting used to pass scenario, requirement, analysis-planning and simulation-input information between workflow stages. Representative excerpts show the emitted formats without reproducing complete outputs. They document the records and their hand-offs; they do not extend the performance evaluation reported in the main text.

Selected objects and lists are shortened; ... marks omitted content or shortened prose and is not an emitted field. The examples describe principal observed fields rather than an exhaustive schema. Braces denote objects, square brackets denote arrays, and quoted values denote strings.

\Needspace{8\baselineskip}
\begingroup
\renewcommand{\thetable}{G\arabic{table}}
\setcounter{table}{0}
\begin{table}[H]
    \centering
    \caption{Principal stages of the Simulation Preparation Workflow.}
    \label{tab:workflow-stages}
    \small
    \setlength{\tabcolsep}{4pt}
    \renewcommand{\arraystretch}{1.15}
    \begin{tabularx}{\linewidth}{@{}
        >{\raggedright\arraybackslash}p{0.20\linewidth}
        >{\raggedright\arraybackslash}p{0.29\linewidth}
        >{\raggedright\arraybackslash}X@{}}
        \toprule
        \textbf{Stage} & \textbf{Engineering question} & \textbf{Principal output} \\
        \midrule
        Use-case scenario identification
        & In what real-world situations can the product experience demands that are relevant to simulation?
        & Application-specific use-case scenarios describing the operating situation and its engineering relevance. \\

        \addlinespace
        Requirement identification
        & What must the product withstand, resist, maintain, or prevent in each scenario?
        & Qualitative simulation requirements linked to the corresponding use-case scenario, together with relevant failure modes and supporting sources where available. \\

        \addlinespace
        Simulation classification
        & Can the requirement be assessed through simulation, and what physics and analysis types are needed?
        & Simulation eligibility, relevant physical phenomena, candidate analysis types, solver-support status, and modelling assumptions where indirect representation is required. \\

        \addlinespace
        Simulation-condition identification
        & Which loads, boundary conditions, environmental quantities, or other inputs must be defined?
        & Requirement-specific simulation conditions, including parameter names, units, affected components, and descriptions. Numerical values remain unresolved at this stage. \\

        \addlinespace
        Simulation-condition value resolution
        & What value or range should be assigned to each identified condition?
        & Numerical values or ranges together with their rationale and source information where available. \\

        \addlinespace
        Constitutive-model definition
        & How should the relevant material behaviour be represented?
        & Material-behaviour and constitutive-model choices together with the material parameters required by the selected representation. \\
        \bottomrule
    \end{tabularx}
\end{table}
\endgroup

\subsection*{Record conventions}

scenario\_id identifies a scenario within its run, while req\_id identifies a requirement. Some downstream records carry only req\_id; they link to the scenario through the associated requirement record. Run, product and perturbation information must accompany these identifiers when records from different experiments are compared.

category has a stage-dependent meaning: a requirement category such as Structural, or a parameter group such as mechanical\_loads\_constraints. Requirement priority is an integer from 1 to 5, with 1 denoting the highest priority.

source\_nature reports the agent-assigned origin of information. Requirement records use standard, inferred or llm\_knowledge; resolved parameter records use exact, inferred or llm\_knowledge. Requirement source and parameter sources list documents, while source\_location records passage or chunk locators. These fields provide reported provenance, rather than independent confirmation that a source supports the engineering claim.

\subsection*{Stage 1 Product Classifier}

This stage emits headed text rather than a JSON object. The headings identify the assembly and industry, explain the interpretation and strategy, and delimit instructions for the downstream agent. Confidence is a self-reported value, not a measured accuracy estimate.

\paragraph{Demonstrator excerpt with narrative and instruction text shortened}
\begin{verbatim}
**Assembly Name** 4-Bar Motorized Robotic Gripper Assembly

**Industry** Electronics

**Analysis:** The request is to identify real-world use-case scenarios ...

**Strategy:** I will instruct the downstream agent to identify scenarios ...

---INSTRUCTION FOR simulation_expert_4---

Identify real-world use-case scenarios for the 4-Bar Motorized Robotic

Gripper Assembly. ...

---END INSTRUCTION---

**Confidence: 0.92**
\end{verbatim}

\subsection*{Stage 2 Use case Scenario Identifier}

A scenario record contains scenario\_id, a short scenario\_name, and a narrative scenario\_description. In the stored representation, requirements is an array of child objects populated by the requirement stage. Its presence in the combined record does not mean that the scenario stage alone generates the child requirements.

\paragraph{Frozen-study excerpt with one child requirement and a shortened narrative}
\begin{verbatim}
{

  "scenario_id": "SC_001",

  "scenario_name": "An operator uses the gripper to place circuit-board modules throughout a production shift",

  "scenario_description": "At an electronics assembly cell, an operator loads a tray of circuit-board modules ...",

  "requirements": [

    {

      "req_id": "SC_001_REQ_001",

      "category": "Structural",

      "priority": 2

    }

  ]

}

... Additional child requirements are omitted.
\end{verbatim}

\subsection*{Stage 3 Requirement Identifier}

Each child requirement is an object containing its identifier, category, qualitative demand, priority, failure modes and reported sources. The scenario\_id back-link preserves the association with its parent; some stored records also repeat the scenario name and description. applicable\_standards, where present, lists named standards separately from the supporting document and passage fields.

\paragraph{Frozen-study excerpt with one failure mode and one source location}
\begin{verbatim}
{

  "req_id": "SC_001_REQ_001",

  "category": "Structural",

  "requirement": "The gripper assembly shall withstand and transfer combined gripping reactions, payload inertia, and robot-motion loads ...",

  "priority": 2,

  "failure_modes": ["Yielding or fracture of a finger or linkage"],

  "source_nature": "inferred",

  "source": ["ISO-12100.pdf"],

  "source_location": ["ISO-12100.pdf Chunk #71, ISO 12100:2010 Annex B.3"],

  "scenario_id": "SC_001"

}

... Further failure modes, sources and contextual fields are omitted.
\end{verbatim}

\subsection*{Stage 4 Simulation Classifier}

is\_simulatable records eligibility as yes (directly representable), indirect (represented through stated assumptions or proxies), or no (not addressed under the stated simulation framing). physics\_types and analysis\_types identify the proposed physical and numerical analyses; supported\_analysis\_type separately records whether the available tool set supports them (yes, no or the string NaN). The distinction allows an eligible requirement to be passed to the alternative planner when the required analyses are unsupported. modeling\_assumption and justification explain the chosen framing.

The example is eligible (yes) but unsupported (no). Empty modeling\_assumption is an empty string. The documented format also permits the string NaN in place of an unavailable or inapplicable physics/analysis array; it should not be interpreted as a JSON numeric value.

\paragraph{Frozen-study classifier excerpt for SC\_001\_REQ\_001}
\begin{verbatim}
{

  "scenario_id": "SC_001",

  "req_id": "SC_001_REQ_001",

  "is_simulatable": "yes",

  "physics_types": ["kinematics", "statics", "structural_dynamics", "rigid_body_contacts"],

  "analysis_types": ["quasi-static", "implicit dynamics", "nonlinear contact", "rigid body contacts", "stress-based fatigue"],

  "supported_analysis_type": "no",

  "modeling_assumption": ""

}

... Requirement-summary and justification fields are omitted.
\end{verbatim}

\subsection*{Stage 5 Alternative Analysis Planner}

The planner returns a requirement-linked object containing an inferred\_decision\_quantity, capability\_gaps, a preferred\_option\_id, and nested recommended\_workflows. Each option identifies its selection conditions, combination or envelope strategy, required inputs and escalation checks. Additional documented fields describe fidelity, input dependence and external processing. These are candidate procedures and agent-assessed limitations, rather than demonstrated engineering equivalence.

The excerpt retains one capability gap and the preferred option W1. The reference to S3 names a step in the full option whose definition is omitted here.

\paragraph{Frozen-study planner excerpt from configuration A (per-scenario with RAG) with shortened descriptions}
\begin{verbatim}
{

  "req_id": "SC_001_REQ_001",

  "inferred_decision_quantity": "Pose- and cycle-resolved envelopes of fingertip pressure; pin, motor-mount, connector, force-sensor, and control-wire loads ...",

  "capability_gaps": [

    {

      "missing_capability": "structural_dynamics through implicit dynamics",

      "affected_output": "Time-domain dynamic amplification, transient stress and alignment peaks, and phase-resolved interface reactions."

    }

  ],

  "preferred_option_id": "W1",

  "recommended_workflows": [

    {

      "option_id": "W1",

      "choose_when": "Select when synchronized motion, force or pressure measurements and modal damping data can be obtained ...",

      "combination_or_envelope_strategy": "Use the synchronized cycle timing to combine grip, payload inertia, measured interface loads, and thermal state only when they are simultaneous. ...",

      "escalation_triggers": [

        {

          "condition": "The synchronized interface-load or pressure histories required by S3 are unavailable ...",

          "escalate_to": "W2"

        }

      ]

    }

  ]

}

... Further capability gaps, option steps, tools and lower-ranked alternatives are omitted.
\end{verbatim}

\subsection*{Stage 6 Simulation Condition Identifier}

This stage returns an array of requirement objects. Each contains an environmental\_parameters array naming the conditions, affected components, descriptions and units to be resolved. The excerpt shows one requirement object and one parameter. Its empty strings and arrays are intentional placeholders for the following value-resolution stage.

\paragraph{Demonstrator excerpt with one unresolved nodal-force parameter}
\begin{verbatim}
[

  {

    "req_id": "SC_001_REQ_001",

    "analysis_types": ["linear static", "modal"],

    "environmental_parameters": [

      {

        "req_id": "SC_001_REQ_001",

        "name": "nodal_force",

        "category": "mechanical_loads_constraints",

        "components_affected": ["Left Gripper Finger", "Right Gripper Finger"],

        "units": "N",

        "value": "",

        "source_nature": "",

        "inference_rationale": "",

        "sources": [],

        "source_location": []

      }

    ]

  }

]

... Other parameters and requirement objects are omitted.
\end{verbatim}

\subsection*{Stage 7 Simulation Condition Value Extractor}

The value resolver emits a flat array with one object per parameter, linked by req\_id and parameter name. Each object carries value, units, source\_nature, an inference\_rationale, and source information. Values are strings in these examples: "298" represents a scalar, "0.5 N" includes its unit, and "0.02 - 0.05" elsewhere represents a range. The output therefore requires interpretation and validation before numerical solver input is constructed.

The excerpts preserve an inferred value with a source locator and an llm\_knowledge value with empty source arrays. Neither the provenance label nor the presence of units establishes that the value is correct or applicable to the intended analysis.

\paragraph{Demonstrator excerpts with two resolved parameters}
\begin{verbatim}
[

  {

    "req_id": "SC_001_REQ_001",

    "name": "ambient_temperature",

    "value": "298",

    "units": "K",

    "source_nature": "inferred",

    "sources": ["IEC-62368-1.pdf"],

    "source_location": ["IEC-62368-1 chunk_171"]

  },

  {

    "req_id": "SC_001_REQ_001",

    "name": "nodal_force",

    "value": "0.5 N",

    "units": "N",

    "source_nature": "llm_knowledge",

    "sources": [],

    "source_location": []

  }

]

... Parameter descriptions, inference rationales and other resolved parameters are omitted.
\end{verbatim}

\subsection*{Stage 8 Constitutive Relation Identifier}

A requirement object contains a constitutive\_models array of component-level proposals. Each entry records component, material, behavior, model, parameters and a rationale. In the example, the relation is selected but the parameter values are unresolved: parameters is an object with named properties whose values are empty strings. This is a statement of material-data needs, rather than a populated material definition. The excerpt shows the parameter fields for the selected elastic model.

\paragraph{Demonstrator excerpt for one finger component under SC\_001\_REQ\_002}
\begin{verbatim}
{

  "req_id": "SC_001_REQ_002",

  "constitutive_models": [

    {

      "component": "Left Gripper Finger",

      "material": "Aluminum",

      "behavior": "elastic",

      "model": "linear isotropic elasticity",

      "parameters": {

        "E": "",

        "nu": "",

        "rho": "",

        "alpha": ""

      }

    }

  ]

}

... Further component proposals, contextual fields and rationales are omitted.
\end{verbatim}

\subsection*{Stage 9 Data aggregation}

The framework collects the requirement-linked classification, planning, parameter and material records for engineering review. This is a collection step rather than an additional model-generated engineering judgement. Requirement identifiers support the join, while the associated scenario and run information distinguish the parent context. The collection preserves unresolved fields and reported source locations so that the engineer can identify missing inputs and inspect the basis of a proposal.

The resulting collection supports review and traceability; it does not establish engineering correctness or constitute a completed numerical simulation.

%% file: references.bib
@article{chao1984nonparametric,
  author       = {Chao, Anne},
  title        = {Nonparametric Estimation of the Number of Classes in a Population},
  journaltitle  = {Scandinavian Journal of Statistics},
  year         = {1984},
  volume       = {11},
  number       = {4},
  pages        = {265--270},
  url          = {http://www.jstor.org/stable/4615964},
  urldate      = {2026-09-28},
  note         = {JSTOR}
}

@article{chen1988femod,
  author       = {Chen, J. L. and Hajela, P.},
  title        = {FEMOD: A Consultative Expert System for Finite Element Modeling},
  journaltitle  = {Computers \& Structures},
  year         = {1988},
  volume       = {29},
  number       = {1},
  pages        = {99--109},
  doi          = {10.1016/0045-7949(88)90175-7}
}

@article{dong2025finetuningcfd,
  author       = {Dong, Z. and Lu, Z. and Yang, Y.},
  title        = {Fine-Tuning a Large Language Model for Automating Computational Fluid Dynamics Simulations},
  journaltitle  = {Theoretical and Applied Mechanics Letters},
  year         = {2025},
  volume       = {15},
  number       = {3},
  pages        = {100594},
  doi          = {10.1016/j.taml.2025.100594}
}

@article{good1953populationfrequencies,
  author       = {Good, I. J.},
  title        = {The Population Frequencies of Species and the Estimation of Population Parameters},
  journaltitle  = {Biometrika},
  year         = {1953},
  volume       = {40},
  number       = {3-4},
  pages        = {237--264},
  doi          = {10.1093/biomet/40.3-4.237}
}

@article{guo2026llmcae,
  author       = {Guo, J. and Park, C. and Qian, D. and Hughes, T. J. R. and Liu, W. K.},
  title        = {Large Language Model-Empowered Next-Generation Computer-Aided Engineering},
  journaltitle  = {Computer Methods in Applied Mechanics and Engineering},
  year         = {2026},
  volume       = {450},
  pages        = {118591},
  doi          = {10.1016/j.cma.2025.118591}
}

@inproceedings{hou2025autofea,
  author       = {Hou, S. and Johnson, R. and Makhija, R. and Chen, L. and Ye, Y.},
  title        = {AutoFEA: Enhancing AI Copilot by Integrating Finite Element Analysis Using Large Language Models with Graph Neural Networks},
  booktitle    = {Proceedings of the AAAI Conference on Artificial Intelligence},
  year         = {2025},
  volume       = {39},
  number       = {22},
  pages        = {24078--24085},
  doi          = {10.1609/aaai.v39i22.34582}
}

@misc{jin2024mare,
  author       = {Jin, D. and Jin, Z. and Chen, X. and Wang, C.},
  title        = {MARE: Multi-Agents Collaboration Framework for Requirements Engineering},
  year         = {2024},
  eprint       = {2405.03256},
  eprinttype   = {arxiv},
  doi          = {10.48550/arXiv.2405.03256}
}

@misc{jin2025iredev,
  author       = {Jin, D. and Sun, W. and Huang, J. and Liang, P. and Xuan, J. and Liu, Y. and Jin, Z.},
  title        = {iReDev: A Knowledge-Driven Multi-Agent Framework for Intelligent Requirements Development},
  year         = {2025},
  eprint       = {2507.13081},
  eprinttype   = {arxiv},
  doi          = {10.48550/arXiv.2507.13081}
}

@article{larocca2012kbe,
  author       = {La Rocca, G.},
  title        = {Knowledge Based Engineering: Between AI and CAD. Review of a Language Based Technology to Support Engineering Design},
  journaltitle  = {Advanced Engineering Informatics},
  year         = {2012},
  volume       = {26},
  number       = {2},
  pages        = {159--179},
  doi          = {10.1016/j.aei.2012.02.002}
}

@inproceedings{lewis2020rag,
  author       = {Lewis, Patrick and Perez, Ethan and Piktus, Aleksandra and Petroni, Fabio and Karpukhin, Vladimir and Goyal, Naman and K{\"u}ttler, Heinrich and Lewis, Mike and Yih, Wen{-}tau and Rockt{\"a}schel, Tim and Riedel, Sebastian and Kiela, Douwe},
  title        = {Retrieval-Augmented Generation for Knowledge-Intensive NLP Tasks},
  booktitle    = {Advances in Neural Information Processing Systems},
  year         = {2020},
  volume       = {33},
  pages        = {9459--9474},
  url          = {https://proceedings.neurips.cc/paper/2020/file/6b493230205f780e1bc26945df7481e5-Paper.pdf}
}

@article{li2025mechrag,
  author       = {Li, S. and Corney, J.},
  title        = {MechRAG: A Multimodal Large Language Model for Mechanical Engineering},
  journaltitle  = {Communications Engineering},
  year         = {2025},
  volume       = {4},
  pages        = {187},
  doi          = {10.1038/s44172-025-00517-z}
}

@article{li2026manurag,
  author       = {Li, Y. and Dong, Z. and Ameri, F. and Zhang, J.},
  title        = {ManuRAG: Multi-Modal Retrieval Augmented Generation for Manufacturing Question Answering},
  journaltitle  = {Journal of Intelligent Manufacturing},
  year         = {2026},
  note         = {Advance online publication},
  doi          = {10.1007/s10845-026-02800-y}
}

@article{massoudi2026agentic,
  author       = {Massoudi, S. and Fuge, M.},
  title        = {Agentic Large Language Models for Conceptual Systems Engineering and Design},
  journaltitle  = {Journal of Mechanical Design},
  year         = {2026},
  volume       = {148},
  number       = {5},
  pages        = {051405},
  doi          = {10.1115/1.4070328}
}

@article{moeltner2026creation,
  author       = {M{\"o}ltner, T. and Manzl, P. and Pieber, M. and Gerstmayr, J.},
  title        = {Creation, Evaluation and Self-Validation of Simulation Models with Large Language Models},
  journaltitle  = {Neurocomputing},
  year         = {2026},
  volume       = {663},
  pages        = {132030},
  doi          = {10.1016/j.neucom.2025.132030}
}

@misc{mudur2025feabench,
  author       = {Mudur, N. and Cui, H. and Venugopalan, S. and Raccuglia, P. and Brenner, M. P. and Norgaard, P.},
  title        = {FEABench: Evaluating Language Models on Multiphysics Reasoning Ability},
  year         = {2025},
  eprint       = {2504.06260},
  eprinttype   = {arxiv},
  doi          = {10.48550/arXiv.2504.06260}
}

@techreport{nasa2024std7009b,
  author       = {{National Aeronautics and Space Administration}},
  title        = {Standard for Models and Simulations},
  year         = {2024},
  type         = {NASA Standard},
  number       = {NASA-STD-7009B},
  institution  = {National Aeronautics and Space Administration},
  note         = {Approved March 5, 2024},
  url          = {https://standards.nasa.gov/sites/default/files/standards/NASA/B/1/NASA-STD-7009B-Final-3-5-2024.pdf}
}

@article{ni2024mechagents,
  author       = {Ni, B. and Buehler, M. J.},
  title        = {MechAgents: Large Language Model Multi-Agent Collaborations Can Solve Mechanics Problems, Generate New Data, and Integrate Knowledge},
  journaltitle  = {Extreme Mechanics Letters},
  year         = {2024},
  volume       = {67},
  pages        = {102131},
  doi          = {10.1016/j.eml.2024.102131}
}

@misc{sarker2026multiaiagentfea,
  author       = {Sarker, T. R. and Zulqernine, M. J. and Yue, L. and Pan, S. and Wang, C. and Lin, S.},
  title        = {A Multi-AI-Agent Framework Enabling End-to-End Finite Element Analysis for Solid Mechanics Problems},
  year         = {2026},
  eprint       = {2606.00138},
  eprinttype   = {arxiv},
  doi          = {10.48550/arXiv.2606.00138}
}

@inproceedings{sclar2024spuriouspromptformatting,
  author       = {Sclar, Melanie and Choi, Yejin and Tsvetkov, Yulia and Suhr, Alane},
  title        = {Quantifying Language Models' Sensitivity to Spurious Features in Prompt Design or: How I Learned to Start Worrying About Prompt Formatting},
  booktitle    = {Proceedings of the 12th International Conference on Learning Representations (ICLR 2024)},
  year         = {2024},
  url          = {https://proceedings.iclr.cc/paper_files/paper/2024/hash/6c0e99d736da621403018ca7b32b1a4d-Abstract-Conference.html}
}

@article{yue2026foamagent,
  author       = {Yue, L. and Somasekharan, N. and Zhang, T. and Cao, Y. and Chen, Z. and Di, S. and Pan, S.},
  title        = {Foam-Agent: A Large Language Model-Based Multi-Agent Framework for Automating Computational Fluid Dynamics Workflows},
  journaltitle  = {Computer Methods in Applied Mechanics and Engineering},
  year         = {2026},
  volume       = {461},
  pages        = {119271},
  doi          = {10.1016/j.cma.2026.119271}
}

@misc{zhang2025mooseagent,
  author       = {Zhang, T. and Liu, Z. and Xin, Y. and Jiao, Y.},
  title        = {MooseAgent: A LLM Based Multi-Agent Framework for Automating Moose Simulation},
  year         = {2025},
  eprint       = {2504.08621},
  eprinttype   = {arxiv},
  doi          = {10.48550/arXiv.2504.08621}
}

@inproceedings{zheng2023mtbench,
  author       = {Zheng, L. and Chiang, W.-L. and Sheng, Y. and Zhuang, S. and Wu, Z. and Zhuang, Y. and Lin, Z. and Li, Z. and Li, D. and Xing, E. P. and Zhang, H. and Gonzalez, J. E. and Stoica, I.},
  title        = {Judging LLM-as-a-Judge with MT-Bench and Chatbot Arena},
  booktitle    = {Advances in Neural Information Processing Systems},
  year         = {2023},
  volume       = {36},
  pages        = {46595--46623},
  doi          = {10.52202/075280-2020},
  url          = {https://proceedings.neurips.cc/paper_files/paper/2023/hash/91f18a1287b398d378ef22505bf41832-Abstract-Datasets_and_Benchmarks.html}
}

@article{mustapha2025survey,
  author       = {Mustapha, K. B.},
  title        = {A Survey of Emerging Applications of Large Language Models for Problems in Mechanics, Product Design, and Manufacturing},
  journaltitle = {Advanced Engineering Informatics},
  year         = {2025},
  volume       = {64},
  pages        = {103066},
  doi          = {10.1016/j.aei.2024.103066}
}

@article{siddharth2024engineeringrag,
  author       = {Siddharth, L. and Luo, Jianxi},
  title        = {Retrieval Augmented Generation Using Engineering Design Knowledge},
  journaltitle = {Knowledge-Based Systems},
  year         = {2024},
  volume       = {303},
  pages        = {112410},
  doi          = {10.1016/j.knosys.2024.112410}
}

@inproceedings{asai2023taskaware,
  author       = {Asai, Akari and Schick, Timo and Lewis, Patrick and Chen, Xilun and Izacard, Gautier and Riedel, Sebastian and Hajishirzi, Hannaneh and Yih, Wen-tau},
  title        = {Task-Aware Retrieval with Instructions},
  booktitle    = {Findings of the Association for Computational Linguistics: ACL 2023},
  year         = {2023},
  pages        = {3650--3675},
  publisher    = {Association for Computational Linguistics},
  doi          = {10.18653/v1/2023.findings-acl.225},
  url          = {https://aclanthology.org/2023.findings-acl.225/}
}

@article{khan2026taskawarerag,
  author       = {Khan, Muhammad Shoaib and Khalid, Usama and Ninic, Jelena and Seo, Jongwon},
  title        = {LLM-Powered Natural Language Interaction for Voxel-Based Underground Digital Twin Using Task-Aware Retrieval and Prompt Engineering},
  journaltitle = {Automation in Construction},
  year         = {2026},
  volume       = {189},
  pages        = {107072},
  doi          = {10.1016/j.autcon.2026.107072}
}

@article{deotale2026allfem,
  author       = {Deotale, Rushikesh and Srinivasan, Adithya and Golestanian, Mahmoud and Tian, Yuan and Zhang, Tianyi and Vlachos, Pavlos and Gomez, Hector},
  title        = {ALL-FEM: Agentic Large Language Models Fine-Tuned for Finite Element Methods},
  journaltitle = {Computer Methods in Applied Mechanics and Engineering},
  year         = {2026},
  volume       = {457},
  pages        = {118985},
  doi          = {10.1016/j.cma.2026.118985}
}

@article{cohen1960kappa,
  author       = {Cohen, Jacob},
  title        = {A Coefficient of Agreement for Nominal Scales},
  journaltitle = {Educational and Psychological Measurement},
  year         = {1960},
  volume       = {20},
  number       = {1},
  pages        = {37--46},
  doi          = {10.1177/001316446002000104}
}

@article{cochran1950matched,
  author       = {Cochran, William G.},
  title        = {The Comparison of Percentages in Matched Samples},
  journaltitle = {Biometrika},
  year         = {1950},
  volume       = {37},
  number       = {3-4},
  pages        = {256--266},
  doi          = {10.1093/biomet/37.3-4.256}
}

@article{mcnemar1947sampling,
  author       = {McNemar, Quinn},
  title        = {Note on the Sampling Error of the Difference between Correlated Proportions or Percentages},
  journaltitle = {Psychometrika},
  year         = {1947},
  volume       = {12},
  number       = {2},
  pages        = {153--157},
  doi          = {10.1007/BF02295996}
}

@article{holm1979sequential,
  author       = {Holm, Sture},
  title        = {A Simple Sequentially Rejective Multiple Test Procedure},
  journaltitle = {Scandinavian Journal of Statistics},
  year         = {1979},
  volume       = {6},
  number       = {2},
  pages        = {65--70},
  url          = {https://www.jstor.org/stable/4615733}
}

@article{wilcoxon1945ranking,
  author       = {Wilcoxon, Frank},
  title        = {Individual Comparisons by Ranking Methods},
  journaltitle = {Biometrics Bulletin},
  year         = {1945},
  volume       = {1},
  number       = {6},
  pages        = {80--83},
  doi          = {10.2307/3001968}
}

@inproceedings{reimers2019sbert,
  author       = {Reimers, Nils and Gurevych, Iryna},
  title        = {Sentence-BERT: Sentence Embeddings Using Siamese BERT-Networks},
  booktitle    = {Proceedings of the 2019 Conference on Empirical Methods in Natural Language Processing and the 9th International Joint Conference on Natural Language Processing (EMNLP-IJCNLP)},
  year         = {2019},
  pages        = {3982--3992},
  publisher    = {Association for Computational Linguistics},
  doi          = {10.18653/v1/D19-1410}
}

@article{pan2009sharedspecies,
  author       = {Pan, Hui-Ying and Chao, Anne and Foissner, Wilhelm},
  title        = {A Nonparametric Lower Bound for the Number of Species Shared by Multiple Communities},
  journaltitle = {Journal of Agricultural, Biological, and Environmental Statistics},
  year         = {2009},
  volume       = {14},
  number       = {4},
  pages        = {452--468},
  doi          = {10.1198/jabes.2009.07113}
}

@online{scipy2026linkage,
  author       = {{SciPy developers}},
  title        = {scipy.cluster.hierarchy.linkage},
  organization = {SciPy reference documentation},
  url          = {https://docs.scipy.org/doc/scipy/reference/generated/scipy.cluster.hierarchy.linkage.html},
  urldate      = {2026-10-01}
}

@online{openai2024embeddings,
  author       = {{OpenAI}},
  title        = {Text Embeddings API (\texttt{text-embedding-3-large})},
  year         = {2024},
  organization = {OpenAI developer documentation},
  url          = {https://platform.openai.com/docs/guides/embeddings},
  urldate      = {2026-11-16}
}
